\documentclass[10pt]{article}
\usepackage{zevo}

\usepackage{amsmath,amsfonts,bm}

\def\eqref#1{equation~\ref{#1}}

\def\1{\bm{1}}

\DeclareMathAlphabet{\mathsfit}{\encodingdefault}{\sfdefault}{m}{sl}
\SetMathAlphabet{\mathsfit}{bold}{\encodingdefault}{\sfdefault}{bx}{n}

\usepackage{url}
\usepackage{fontawesome5}
\usepackage{graphicx}
\usepackage{subcaption}
\usepackage{booktabs}
\usepackage{longtable}
\usepackage{array}
\usepackage{tabularx}
\usepackage[longtable]{multirow}
\usepackage{nicematrix}
\usepackage{adjustbox}
\usepackage{tikz}
\usetikzlibrary{shapes.geometric}
\usepackage{placeins}

\usepackage{xspace}

\newcolumntype{R}[2]{%
  >{\adjustbox{angle=#1,lap=\width-(#2)}\bgroup}l<{\egroup}}

\begin{document}
\newcommand{\titleaccent}[1]{\texorpdfstring{{\sffamily\bfseries\upshape #1}}{#1}}
\title{From \titleaccent{Z}ero to \titleaccent{Evo}lved: Autonomous Model Development for Self-Improvement with \titleaccent{Zevo}}
\reportshorttitle{Zevo}
\newcommand{\coremark}{\raisebox{.35ex}{\fontsize{11}{11}\selectfont *}}
\author{\texorpdfstring{Haoyan Yang\coremark, Sai Akhil Kogilathota\coremark, Xiang Li, Solha Park, Tianming Sha, Jiawei Zhou\coremark}{Haoyan Yang, Sai Akhil Kogilathota, Xiang Li, Solha Park, Tianming Sha, Jiawei Zhou}}
\newcommand{\authoremail}[1]{\href{mailto:#1}{\texttt{#1}}}
\reportaffiliation{Zesearch NLP Lab, Stony Brook University\par
\vspace{3pt}{\footnotesize
\begin{tabular}{@{}l@{\hspace{1.5em}}l@{\hspace{1.5em}}l@{}}
\authoremail{haoyan.yang@stonybrook.edu} & \authoremail{saiakhilkogilathota@gmail.com} & \authoremail{xiang.li.13@stonybrook.edu} \\
\authoremail{solha.park@stonybrook.edu} & \authoremail{tianming.sha@stonybrook.edu} & \authoremail{jiawei.zhou.1@stonybrook.edu}
\end{tabular}}}
\reportlinks{%
\begin{tabular}{@{}l@{\hspace{2.3em}}l@{}}
\faGlobe\enspace Website: \href{https://zevoai.dev}{\nolinkurl{zevoai.dev}} & \makebox[1.4em][c]{\faGithub}\enspace\makebox[3.7em][l]{GitHub:}\href{https://github.com/Zesearch/Zevo}{\nolinkurl{github.com/Zesearch/Zevo}} \\[5pt]
\faDesktop\enspace Platform: \href{https://console.zevoai.dev}{\nolinkurl{console.zevoai.dev}} & \makebox[1.4em][c]{\raisebox{-0.2em}{\includegraphics[height=1.15em]{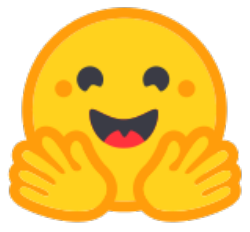}}}\enspace\makebox[3.7em][l]{Models:}\href{https://huggingface.co/collections/Zesearch/zevo}{\nolinkurl{huggingface.co/collections/Zesearch/zevo}}
\end{tabular}}
\reportnumber{}
\reportversion{}
\date{\today}

\maketitle
\begingroup
\renewcommand{\thefootnote}{*}
\footnotetext[0]{Core contributors}
\endgroup

\begin{abstract}
Despite growing progress in automating different aspects of language model development, such as model architecture, data composition, and training strategies, the broader process of model improvement remains largely driven by human researchers, who repeatedly interpret experimental outcomes and decide what to try next. Can this iterative process itself
be automated? We introduce \textbf{Zevo}, a self-improving multi-agent system that transforms
language model development into a continuous, feedback-driven process. Given a user-defined
objective, Zevo coordinates the full lifecycle of model improvement, adapting experimental
strategies across successive iterations based on validation feedback and accumulated execution
experience. Its modular and extensible design accommodates both specialized research and further innovations in individual components, such as data curation and training. To systematically study autonomous model improvement, we introduce four levels of training autonomy and ZevoBench, a benchmark framework with reference training configurations and separate validation and held-out test suites. We evaluate Zevo on general-purpose
instruction tuning of a 32B language model and domain-specific model improvement in math,
medicine, and law, without imposing preset per-run time or compute budgets to emulate realistic model development and explore the limits of autonomous experimentation. Across 14 runs
involving 7 starting models and 50 evaluation sets, Zevo completes 139 training
iterations using 3,224 GPU-hours. On independent held-out test sets, models evolved by Zevo and
selected based on validation performance outperform their corresponding starting models and
human-trained references by an average of 11.79 and 4.57 percentage points, respectively.
Importantly, successive experimentation yields further improvements over the first trained
checkpoint in all 14 runs, with an average gain of 5.12 percentage points on held-out tests.
These results demonstrate the potential of autonomous multi-agent systems to sustain
long-horizon experimentation and continuously improve language models beyond initial training.
We open-source Zevo and provide an interactive research platform with complete experimental
traces to facilitate accessible and reproducible autonomous language model development.
\end{abstract}

\section{Introduction}
\label{sec:introduction}
Language model development is fundamentally an iterative process of experimentation and
refinement. Improving a language model requires researchers not only to execute training
algorithms but also to make interdependent decisions about starting models, training data,
optimization strategies, and computational resources. These decisions are continually refined
based on experimental outcomes. For example, Llama 3 progressively adjusts data composition and
difficulty across post-training rounds, while OLMo 3 combines stage-specific data mixtures with
algorithmic and infrastructure improvements to advance model
performance~\citep{dubey2024llama3,olmo2025olmo3}. While advances in training algorithms and
computational infrastructure have increasingly automated the execution of individual training
runs, the broader process of model improvement, including interpreting experimental outcomes,
identifying limitations, and determining subsequent training strategies, remains largely driven
by human researchers. This raises a fundamental question: can the iterative process of language
model improvement itself be automated?

\begin{figure}[!t]
\centering
\includegraphics[width=\textwidth]{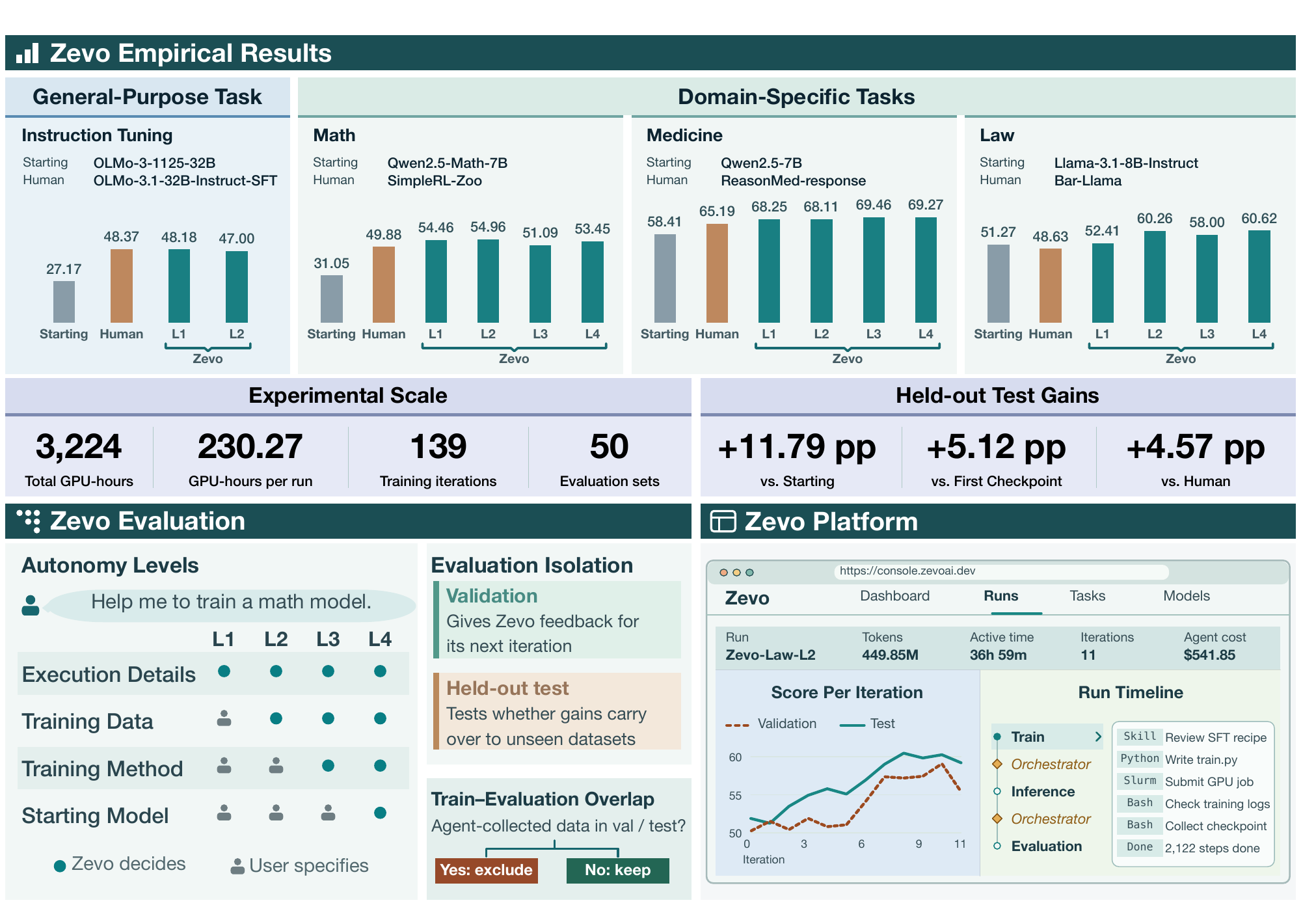}
\caption{\captionlead{Overview of Zevo's empirical results, evaluation framework, and research platform.}
The upper panels compare the held-out test performance of models evolved by Zevo with reference
starting models (\emph{Starting}) and human-trained references (\emph{Human}) across four
development settings. Experimental Scale summarizes computational resource usage, training
iterations, and evaluation coverage. Held-out Test Gains reports average performance improvements across
all 14 runs relative to the corresponding starting model (\emph{vs. Starting}), the checkpoint
produced in Iteration 1 (\emph{vs. First Checkpoint}), and the human-trained
reference (\emph{vs. Human}). At L4, Zevo may select alternative starting models. Gains over starting models are calculated
relative to the starting model of the selected checkpoint's lineage. The lower left panel illustrates the four levels of
training autonomy, the separation of validation feedback from held-out testing, and the exclusion
of training examples that overlap with evaluation data. The lower right panel presents a simplified
view of the Runs interface within the Zevo platform, using the law L2 run as an example to
illustrate experimental progress, model performance across iterations, and agent execution traces.}
\label{fig:zevo-performance-platform-evaluation}
\end{figure}

Recent advances in reasoning, code generation, and tool use have opened new opportunities for
automating language model development. Existing studies have demonstrated that language models
can generate their own learning signals, discover training strategies, and direct model training
experiments~\citep{zweiger2025seal,lee2026mass,rank2026posttrainbench}. These advances establish
important foundations for autonomous model development. However, sustaining autonomous model
improvement introduces challenges beyond automating individual training experiments.
Experimental decisions must remain coherent across successive iterations, knowledge acquired
from previous experiments must inform future strategies, and execution must remain reliable
despite resource constraints and failures. As experiments scale to larger models and extend from
hours to days or weeks, these requirements increasingly become challenges of system-level
coordination rather than individual agent capability alone. Understanding how to support and
evaluate sustained autonomous model improvement across diverse tasks, starting models,
experimental horizons, and degrees of human involvement therefore remains an important research
problem.

We introduce \textbf{Zevo}, a self-improving multi-agent system designed to drive the continuous
evolution of language models. Rather than treating model training as an isolated execution task,
Zevo organizes model improvement as a sequence of experiments in which the outcomes of previous
iterations inform subsequent decisions. Given a user-defined objective, Zevo coordinates the
full lifecycle of model improvement, using validation feedback and accumulated experimental
experience to identify limitations, refine experimental decisions, and adapt subsequent training
strategies. In this way, Zevo integrates experimental decision-making and training execution
into a unified process of continuous model improvement.
Figure~\ref{fig:zevo-performance-platform-evaluation} provides an overview of Zevo's empirical
results, evaluation framework, and interactive research platform.

As shown in Table~\ref{tab:intro-posttraining-scale}, existing studies investigate autonomous
language model improvement under different agent architectures, model scales, computational
budgets, and evaluation settings~\citep{lee2026mass,rank2026posttrainbench,shi2026aevolvetraining,zhou2026athanor,intology2026scaling,huang2026rsiarena}.
Zevo focuses on sustained autonomous experimentation, bringing together persistent agent
coordination, systematic evaluation of training autonomy, and large-scale empirical investigation
within a unified research platform.

\begin{table}[!t]
\caption{\captionlead{Comparison of representative studies on autonomous language model improvement.}
We compare existing approaches across five dimensions: agent architecture and communication mechanisms, model coverage and scale, computational budgets and resource usage, evaluation scope and protocols, and system accessibility. Held-out Test indicates whether the study reports a test evaluation whose results are withheld from the agents throughout model development. Autonomy levels indicate whether the study explicitly characterizes the delegation of decision-making responsibilities between humans and agents. Code indicates whether the study links to a public implementation of the framework. Platform indicates whether the study provides access to a hosted interface for running experiments. Computational budgets refer to preset per-run limits, while GPU-hours represent reported computational resource usage.}
\label{tab:intro-posttraining-scale}
\centering\papertablestyle
\fontsize{8}{10}\selectfont
\setlength{\tabcolsep}{1pt}
\renewcommand{\arraystretch}{1.19}
\newcommand{\studyhead}[1]{\begin{tabular}[c]{@{}c@{}}#1\end{tabular}}
\begin{tabular*}{\linewidth}{@{\extracolsep{\fill}}llcccccc@{}}
\toprule
 & & \studyhead{\textbf{PostTrain}\\\textbf{Bench}~\citep{rank2026posttrainbench}}
 & \studyhead{\textbf{A-Evolve-}\\\textbf{Training}~\citep{shi2026aevolvetraining}}
 & \studyhead{\textbf{Locus}~\citep{intology2026scaling}}
 & \studyhead{\textbf{MASS}~\citep{lee2026mass}}
 & \studyhead{\textbf{Athanor}~\citep{zhou2026athanor}}
 & \studyhead{\textbf{Zevo}\\\textbf{(ours)}} \\
\midrule
\textbf{System} & Agents & Single-agent & Multi-agent & NA & Multi-agent & Multi-agent & \textbf{Multi-agent} \\
 & Coordination & NA & Round-based & NA & Workflow-based & Shared records & \textbf{Ticket-based} \\
\midrule[0.25pt]
\multirow{2}{*}{\shortstack[l]{\textbf{Starting}\\\textbf{Models}}} & \# Models & 4 & 1 & 1 & 1 & 1 & \textbf{7} \\
 & Max. Size & 4B & 30B & 1.7B & 27B & 4B & \textbf{32B} \\
\midrule[0.25pt]
\textbf{Execution} & Preset Budget & 10 h\textsuperscript{a} & NA & 100 h & NA & NA & \textbf{No Cap} \\
 & GPU-hours & NA & NA & NA & NA & 3,086 & \textbf{3,224} \\
\midrule[0.25pt]
\textbf{Evaluation} & \# Sets & 7 & 2 & 7 & 8 & 12 & \textbf{50} \\
 & Held-out Test & $\times$ & $\times$ & $\times$ & $\checkmark$ & $\checkmark$ & $\boldsymbol{\checkmark}$ \\
 & Autonomy Levels & $\times$ & $\times$ & $\times$ & $\times$ & $\times$ & $\boldsymbol{\checkmark}$ \\
\midrule[0.25pt]
\textbf{Access} & Code & $\checkmark$ & $\checkmark$ & $\times$ & $\checkmark$ & $\times$ & $\boldsymbol{\checkmark}$ \\
 & Platform & $\times$ & $\times$ & $\times$ & $\times$ & $\times$ & $\boldsymbol{\checkmark}$ \\
\bottomrule
\end{tabular*}
\par\smallskip{\raggedright\footnotesize
\mbox{$\checkmark$ = Yes}\qquad\mbox{$\times$ = No}\qquad\mbox{NA = Unreported or not applicable}\par
\textsuperscript{a}PostTrainBench limits each run to 10 hours on one H100 GPU.\par}
\end{table}

To sustain continuous model improvement over extended experimental horizons, Zevo integrates a
hierarchical multi-agent architecture with a dedicated communication and coordination layer. An
orchestrator and specialist agents collaborate across interdependent stages of model
development, including experimental planning, data preparation, code implementation, compute
scheduling, training, and evaluation. Through persistent task records, explicit artifact
dependencies, and execution verification, Zevo preserves experimental state across agent
sessions, coordinates dependent workflows, and supports recovery from interruptions and
execution failures. These mechanisms enable agents to build upon previous experiments and
accumulated execution experience, providing the infrastructure necessary for sustained and
reliable autonomous experimentation.

Evaluating autonomous model improvement requires going beyond the final performance of a trained
model. It is also important to understand which decisions are made autonomously, how
improvements emerge across successive experiments, and whether these improvements generalize
beyond the feedback available to the system. To this end, we introduce four levels of autonomy
that progressively delegate execution details, training data selection, training method
selection, and starting-model selection to Zevo. These levels provide a systematic framework for
characterizing the division of decision-making responsibilities between humans and autonomous
systems, enabling the study of model improvement under varying degrees of human involvement.

We further introduce ZevoBench, a benchmark framework encompassing four model development
settings with reference training configurations, 21 validation sets, and 29 held-out
test sets across general-purpose instruction tuning, math, medicine, and law.
Our evaluation protocol separates the validation feedback used to guide iterative improvement
from the held-out measurements used to assess generalization. We additionally control inference
settings within model lineages and check training data for overlap with evaluation examples.
Complementary to evaluations conducted under fixed computational budgets, we study sustained
autonomous experimentation without imposing preset per-run time or compute budgets. This
setting allows us to investigate the potential of autonomous model improvement over extended
experimental horizons under practical computational constraints.

Our empirical study examines whether Zevo can sustain autonomous experimentation at substantial
training scales, produce model improvements that generalize, and benefit from successive
training iterations. Across 14 runs involving seven starting models of up to 32B parameters,
Zevo completes 139 training iterations using a total of 3,224 GPU-hours. Its longest run spans
10.9 days and involves three training iterations of full-parameter fine-tuning of a 32B language model. On
independent held-out test sets, Zevo's validation-selected checkpoints outperform their
corresponding starting models by an average of 11.79 percentage points. Importantly, successive
experimentation yields further improvements over the first trained checkpoint in all 14 runs,
with an average gain of 5.12 percentage points on held-out tests. The validation-selected
checkpoints also outperform their corresponding human-trained references by an average of
4.57 percentage points. These results demonstrate the feasibility of sustained autonomous
experimentation at substantial training scales and highlight the value of continued
experimental refinement beyond initial training.

Beyond investigating autonomous model improvement, we aim to make this development paradigm
accessible and reproducible. We release Zevo as an open-source research platform with both a
command-line interface and an interactive web-based interface, through which users can launch,
monitor, and steer model improvement workflows. We also release the complete experimental traces
of all 14 runs, enabling researchers to inspect the agent decisions, data, code, training
configurations, computational resource usage, and evaluation results underlying each reported
improvement.

Our contributions are summarized below:

\begin{itemize}
\item \listlead{A self-improving multi-agent system.} We introduce Zevo, which integrates
experimental decision-making and persistent execution to sustain autonomous language model improvement.

\item \listlead{A systematic evaluation framework.} We design four levels of training autonomy
and ZevoBench to characterize autonomous decision-making and evaluate generalizable model improvements.

\item \listlead{Large-scale empirical investigation.} We evaluate Zevo across 14 development runs
and analyze model improvement, successive experimentation, computational cost, autonomous training
decisions, and execution reliability.

\item \listlead{An open research platform.} We release Zevo, its interactive research platform,
and complete experimental traces to support accessible and reproducible autonomous model development.
\end{itemize}

\section{Related Work}
\label{sec:related-work}

\paragraph{Recursive Self-Improvement.}
Recursive self-improvement (RSI) studies how AI systems improve their capabilities and the
mechanisms that enable subsequent improvement. Existing research explores this idea at different
levels, including program evolution, agent workflow optimization, and model parameter updates.
STOP, ADAS, and the Darwin G\"odel Machine investigate recursive program improvement,
agent-design search, and the evolution of self-modifying coding agents,
respectively~\citep{zelikman2023stop,hu2024adas,zhang2025dgm}. More recent work extends this
direction to autonomous research agents. AIDE\textsuperscript{2} evaluates successive
modifications to its own implementation~\citep{srikanth2026aide2}, while Dream-RSI leverages
historical discovery trees to guide subsequent exploration~\citep{zheng2026dreamrsi}. These
approaches primarily investigate how AI systems can improve the programs, architectures, or
exploration strategies that govern their behavior.

A complementary line of research makes improvement persistent through model parameter updates.
STaR and Self-Rewarding Language Models leverage model-generated reasoning and preference
judgments as learning signals~\citep{zelikman2022star,yuan2024selfrewarding}, while SEAL learns
to generate data and update directives for model adaptation~\citep{zweiger2025seal}. Recent
approaches further integrate model parameter updates with agent workflows. MASS alternates
workflow optimization with fine-tuning on self-generated trajectories, using the updated model
in subsequent optimization and evaluation~\citep{lee2026mass}. Frontis-MA1 learns
program-evolution operators through execution-grounded supervision and reinforcement learning
and integrates them into machine-learning engineering workflows~\citep{yang2026frontisma1}.

Zevo builds upon these directions by connecting model improvement with the refinement of the
experimental process that produces it. Rather than focusing on a particular mechanism for
generating learning signals or optimizing agent implementations, Zevo studies how a multi-agent
system can continuously improve target language models through successive training experiments.
Model performance provides feedback for refining subsequent experimental decisions, while
accumulated execution experience informs how future experiments are planned and conducted. This
perspective places sustained model development, rather than an individual self-improvement
mechanism, at the center of the improvement process.

\paragraph{Autonomous Model Development.}
Recent advances in language model agents have enabled increasingly autonomous scientific
research and machine-learning engineering. MLAgentBench and the AI Scientist series establish
experimental settings for autonomous experimentation and scientific
discovery~\citep{huang2023mlagentbench,lu2024aiscientist,yamada2025aiscientistv2}. The AIBuildAI
family explores specialist agents, accumulated engineering knowledge, and resource-aware
search~\citep{zhang2026aibuildai,zhang2026aibuildai2,qin2026aibuildai25}, while
AIRA\textsubscript{2} integrates asynchronous multi-GPU experimentation with consistent
evaluation and interactive research agents~\citep{hambardzumyan2026aira2}. Collectively, these
studies investigate how agents can formulate research strategies, implement experiments,
interpret results, and allocate computational resources.

A growing body of research extends autonomous experimentation to language model training. As
summarized in Table~\ref{tab:intro-posttraining-scale}, existing systems differ in how agents
are organized and how experimental knowledge is exchanged. PostTrainBench evaluates individual
agents that independently discover and execute post-training
strategies~\citep{rank2026posttrainbench}. A-Evolve-Training organizes experimentation through a
meta-agent and homogeneous workers operating across successive
rounds~\citep{shi2026aevolvetraining}. MASS integrates workflow optimization with model
training~\citep{lee2026mass}, while Athanor enables multiple researcher agents to exchange
experimental findings through shared research records~\citep{zhou2026athanor}. RSI Arena
investigates autonomous model training and improvement from human feedback, with individual
agents operating under a common execution harness~\citep{huang2026rsiarena}.

These approaches reflect different organizational principles for autonomous model development,
ranging from independent research agents to collaborative experimental exploration. Zevo focuses
on the coordination of interdependent responsibilities throughout the model development
lifecycle. Its orchestrator and specialist agents assume distinct responsibilities and
collaborate through a ticket-based communication and coordination mechanism. This design
emphasizes not only the exchange of experimental findings but also the management of task
dependencies, artifact provenance, and persistent execution state. Such coordination is
particularly relevant to long-horizon model development, where multiple stages must remain
consistent across successive experiments, agent sessions, and execution interruptions.

\paragraph{Evaluation of Autonomous Model Improvement.}
Existing studies investigate autonomous model improvement under different experimental conditions.
PostTrainBench adopts standardized computational budgets to facilitate comparisons across agents
and starting models~\citep{rank2026posttrainbench}. A-Evolve-Training investigates successive
rounds of autonomous post-training at a larger model scale~\citep{shi2026aevolvetraining}, while
Athanor studies sustained experimentation with independent held-out evaluation~\citep{zhou2026athanor}.
RSI Arena examines model improvement driven by human preference feedback~\citep{huang2026rsiarena}.
As summarized in Table~\ref{tab:intro-posttraining-scale}, these studies differ in model coverage,
computational budgets, and evaluation protocols.

Zevo extends this line of research along three complementary dimensions. First, it explicitly
characterizes the scope of autonomous decision-making through four levels of training autonomy.
Second, rather than focusing on performance under standardized computational budgets, it
investigates sustained experimentation without preset per-run budgets under practical resource
constraints. Third, ZevoBench separates iterative validation feedback from independent held-out
testing to assess generalization beyond the optimization process. We formalize these evaluation
dimensions in Section~\ref{sec:evaluation-design}.

\begin{figure}[!t]
\centering
\includegraphics[width=\textwidth]{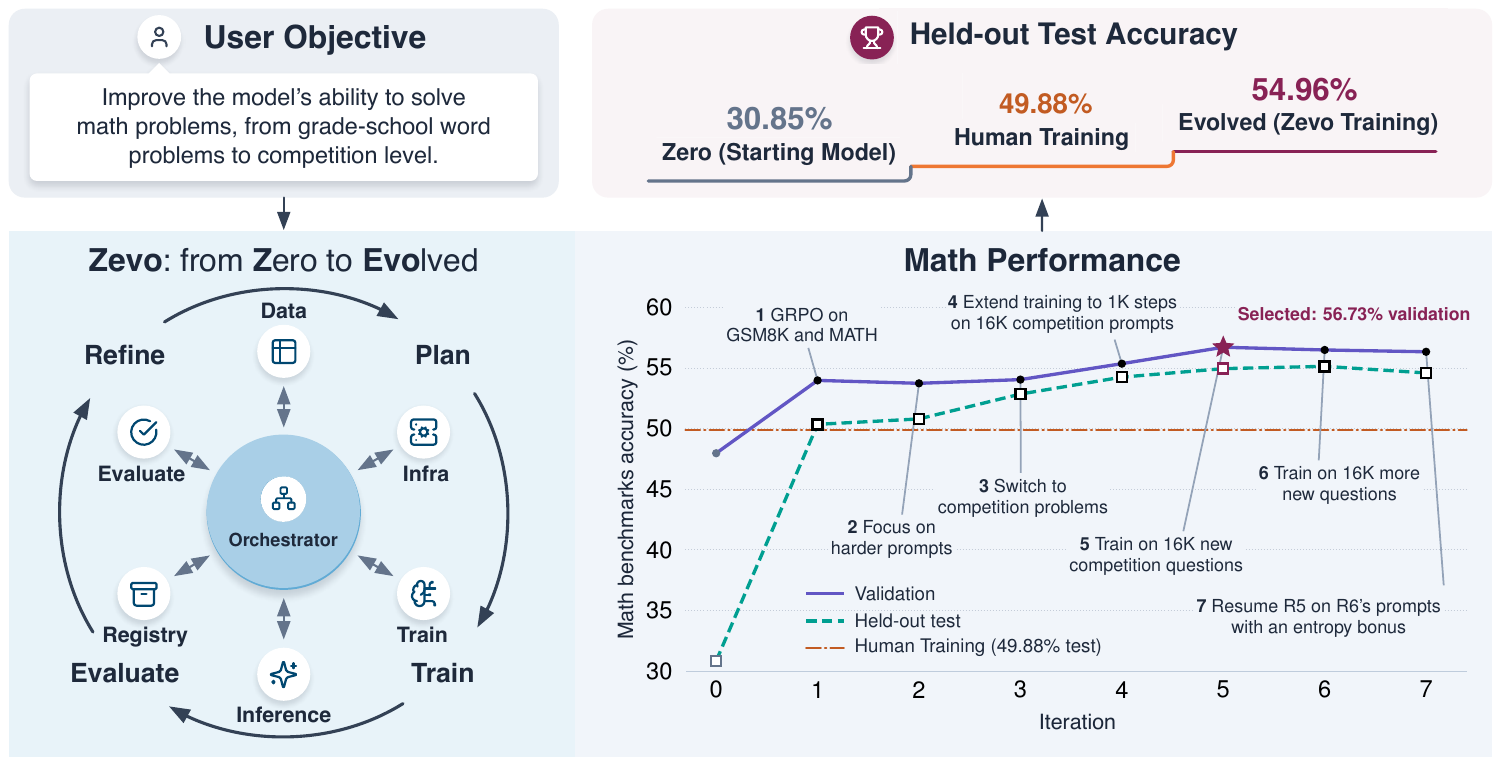}
\caption{\captionlead{Feedback-driven model improvement across seven math L2 iterations.}
Given a user-defined objective, Zevo iteratively refines its experimental strategies based on
validation feedback and accumulated execution experience. The annotations summarize the
training strategy adopted at each iteration. Validation accuracy is averaged across MATH
and Omni-MATH, while held-out test accuracy is averaged across six independent benchmarks.
The star marks the checkpoint selected based on the highest validation accuracy. Held-out
test results are reported for analysis and remain inaccessible to optimization agents
throughout the improvement process.}
\label{fig:zevo-original-intro}
\end{figure}

\section{Zevo System Architecture}
\label{sec:system}
Zevo is a self-improving multi-agent system designed to sustain the continuous evolution of language models through successive training experiments. Given a user-defined objective, Zevo formulates experimental strategies, coordinates their execution, evaluates the resulting models, and uses the observed outcomes to guide subsequent experiments. Rather than treating model development as a predefined sequence of training operations, Zevo continuously adapts the development process according to validation feedback and accumulated execution experience. While the target language model improves through parameter updates, the system refines its experimental and operational decisions by building upon previous findings.

Figure~\ref{fig:zevo-original-intro} illustrates this process through a representative math run in which Zevo conducts seven training iterations, adapting its training data and optimization configurations in response to experimental feedback. The validation-selected checkpoint achieves 54.96\% accuracy on independent held-out benchmarks, exceeding the human-trained reference of 49.88\%. The resulting development trajectory illustrates how model improvement emerges through successive experimental decisions.

\begin{figure}[!t]
\centering
\includegraphics[width=\textwidth]{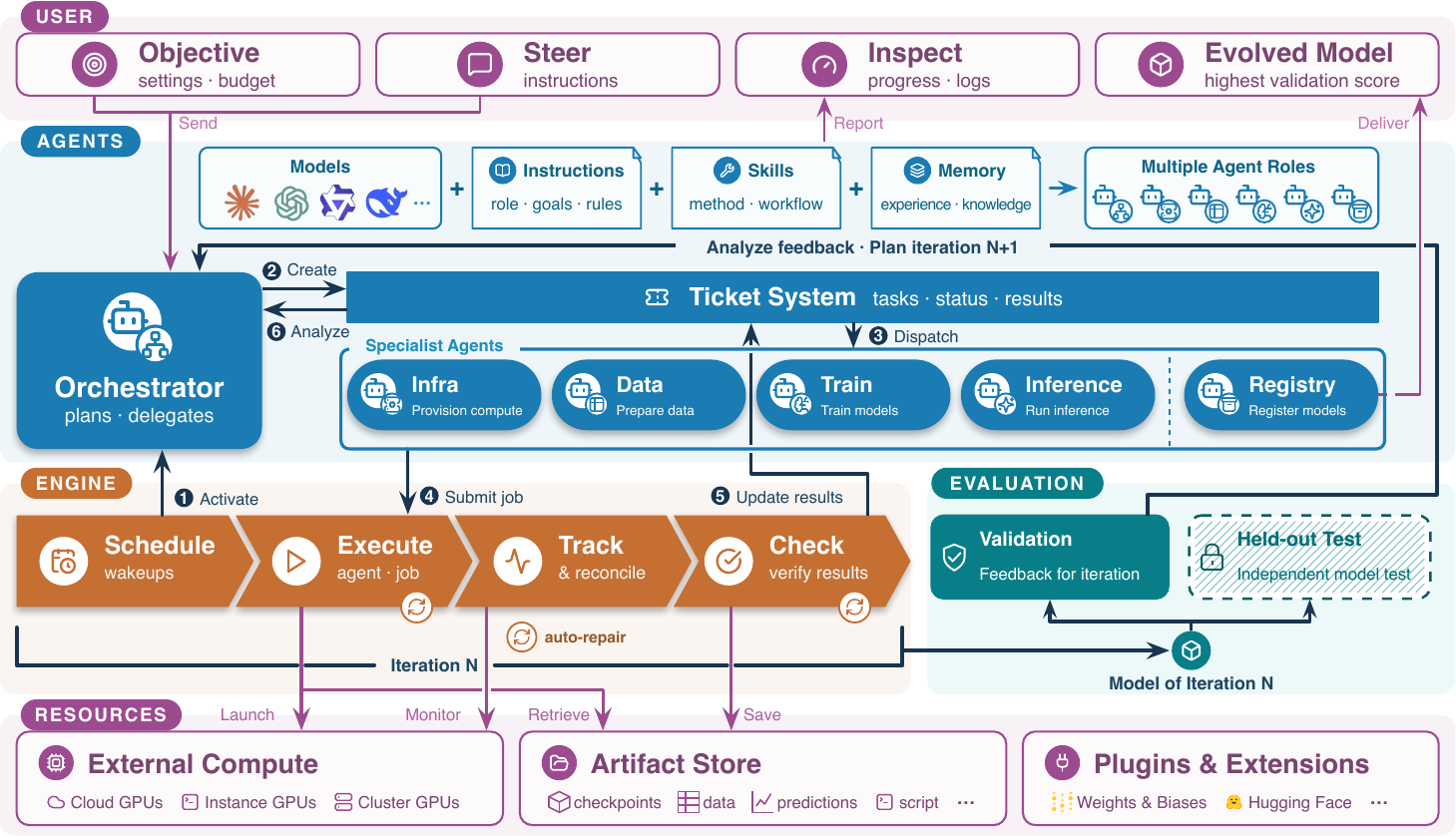}
\caption{\captionlead{System architecture of Zevo for sustained autonomous model improvement.}
The orchestrator translates user objectives into experimental strategies and coordinates specialist agents, including the Infrastructure (Infra) agent, through a persistent ticket system. Agent behavior is supported by independently configurable language models, role-specific instructions, reusable skills, and accumulated memory. The execution engine schedules tasks, executes and tracks computational workloads, verifies outputs, and coordinates failure recovery using shared computational resources and experimental artifacts. Validation feedback from iteration $N$ informs experimental planning for iteration $N + 1$, while independent held-out testing assesses the resulting model without influencing optimization. Users can define objectives, steer subsequent experiments, inspect experimental progress, and obtain the evolved model selected based on validation performance.}
\label{fig:architecture}
\end{figure}

To support this development paradigm, Zevo organizes autonomous model development into two interconnected loops. The outer improvement loop is responsible for experimental planning, model evaluation, and strategy refinement, while the inner execution loop translates experimental decisions into executable tasks, coordinates interdependent workloads, verifies their outputs, and manages recovery from execution failures. As illustrated in Figure~\ref{fig:architecture}, Zevo implements these loops through a hierarchical multi-agent architecture, a ticket-based communication and coordination layer, and a persistent execution engine supported by shared computational resources and experimental artifacts. The orchestrator directs the improvement process, specialist agents implement the corresponding experimental tasks, and the execution engine maintains their operational state. The interaction between these two loops enables Zevo to translate experimental feedback into subsequent model development decisions.

\subsection{Configurable Workflow Modes}
\label{subsec:workflow-modes}
Zevo is designed to accommodate diverse model development objectives and requirements for experimental control. As summarized in Table~\ref{tab:workflow-modes}, Zevo supports four workflow modes that differ in the scope of automated execution, the responsibility for establishing the evaluation contract, and the extent of user customization. Standard serves as the core workflow for autonomous model improvement, while the other modes accommodate different requirements for evaluation setup, execution control, and task granularity.

\paragraph{Standard.}
Standard mode executes the complete model improvement loop given a user-defined objective and evaluation contract. Zevo autonomously coordinates experimental planning, data preparation, computational resource management, model training, evaluation, and subsequent refinement within the specified constraints and delegated decision-making responsibilities. Users can optionally specify training constraints and computational resource limits.

\paragraph{Auto.}
Auto mode extends Standard by delegating the establishment of the evaluation contract to Zevo. Given a user-defined objective, Zevo scopes the development problem and establishes the corresponding evaluation contract before initiating the model improvement loop.

\paragraph{Customized.}
Customized mode extends Standard by providing finer control over experimental execution. Users can specify additional requirements, including training hyperparameters, inference configurations, execution overrides, and role-specific agent instructions, while retaining autonomous coordination and iterative refinement.

\paragraph{Single Stage.}
Single Stage mode allows users to execute individual specialist tasks without initiating the complete model improvement loop. By specifying the task objective and required inputs, users can independently invoke system capabilities such as data preparation, model training, or inference within their existing model development workflows.

Workflow modes are distinct from the levels of training autonomy introduced in Section~\ref{sec:evaluation-design}. While workflow modes determine how the development process is initialized, configured, and executed, autonomy levels characterize which model development decisions are delegated to Zevo. Within a complete model improvement workflow, users can independently determine whether to prescribe the starting model, training data, and training method or delegate these decisions to the system.

In the remainder of this section, we focus on Standard mode, which also serves as the basis for all empirical evaluations reported in this work. The core architectural mechanisms are shared by Auto and Customized modes, while Single Stage provides independent access to individual components of the same architecture.

\begin{table}[!t]
\caption{\captionlead{Configurable workflow modes in Zevo.}
Standard serves as the core model improvement workflow and is used in all empirical evaluations reported in this work. Auto extends Standard by delegating evaluation setup to Zevo, while Customized provides additional control over experimental execution. Single Stage enables the independent execution of individual specialist tasks. Training autonomy is configured separately from the selected workflow mode.}
\label{tab:workflow-modes}
\centering\papertablestyle
\begin{tabularx}{\linewidth}{@{}l@{\hspace{2.2em}}l@{\hspace{4em}}>{\raggedright\arraybackslash}Xc@{}}
\toprule
\tablehead{Scope} & \tablehead{Mode} & \tablehead{User configuration} & \tablehead{Evaluation setup} \\
\midrule
\multirow{3}{*}{\faSync*\enspace Full loop}
 & \textbf{Standard} & Optional training constraints and resource limits & User \\[4pt]
 & Auto & Optional training constraints and resource limits & Zevo \\[4pt]
 & Customized & Standard settings + execution overrides & User \\
\midrule
\faStepForward\enspace One stage & Single Stage & Specialist role and task inputs & N/A \\
\bottomrule
\end{tabularx}
\end{table}

\subsection{Agent Design and Communication Layer}
\label{subsec:agents}
Sustained model development involves heterogeneous responsibilities that require different forms of expertise, contextual information, and execution capabilities. Experimental planning, data preparation, computational resource management, model training, inference, and model registration must remain coordinated throughout successive experiments. Zevo addresses this requirement through a role-based multi-agent architecture and a dedicated communication and coordination layer. The agent architecture distributes decision-making and execution across distinct roles, while the communication layer maintains task dependencies, experimental context, and execution state across agent activations. This separation allows agents to focus on their respective responsibilities while contributing to a coherent model improvement process.

\subsubsection{Orchestrator and Specialist Agents}
Zevo consists of an orchestrator and five specialist agents, as illustrated in Figure~\ref{fig:architecture}. This architecture separates strategic decisions about model improvement from the methodological and operational decisions required to execute individual experiments. The orchestrator determines the experimental direction within the permitted level of autonomy, while specialist agents independently resolve implementation details within the objectives and constraints of their assigned tasks.

\paragraph{Orchestrator.}
The orchestrator directs the model improvement process by translating the user objective into successive experimental strategies. It analyzes validation results, previous experimental decisions, and execution evidence to identify promising improvement directions. Depending on the permitted level of autonomy, the orchestrator can revise training configurations, reuse or construct new datasets, select alternative training methods, and change the starting model. It delegates the corresponding work to specialist agents through tickets and determines subsequent actions based on their returned results, while considering expected model improvement, computational requirements, and execution time.

\paragraph{Data.}
The Data agent prepares the datasets required by the experimental strategy. Depending on the task requirements and delegated responsibilities, it determines appropriate procedures for data acquisition, filtering, sampling, format conversion, synthesis, and augmentation. In addition to producing the resulting dataset, the agent records its preparation recipe and data provenance, allowing subsequent experiments to reuse existing datasets, revise their composition, or construct new datasets based on previous findings.

\paragraph{Infrastructure.}
The Infrastructure (Infra) agent connects experimental requirements to available computational resources. It determines an appropriate resource plan under the selected computing environment and applicable constraints, provisions cloud instances, verifies Slurm submission routes, or leases GPU capacity on dedicated hosts. The agent verifies connectivity and device availability and records the resource information required by downstream tasks. Computational resources are retained or released according to the configured allocation scope.

\paragraph{Train.}
The Train agent translates the experimental strategy into an executable training procedure. Given the assigned dataset, parent checkpoint, training method, and computational resources, it determines unspecified training parameters and implementation details, generates the training program, and executes the corresponding computational workload. Upon completion, the agent returns the resulting model checkpoint, realized training configuration, and associated execution evidence.

\paragraph{Inference.}
The Inference agent generates predictions from candidate models for subsequent evaluation. At the beginning of each model lineage, it establishes the prompt format, input mapping, answer extraction procedure, and decoding configuration according to the task objective, model characteristics, and evaluation contract. Subsequent checkpoints within the same lineage reuse this configuration, allowing model performance to be compared under consistent inference conditions.

\paragraph{Registry.}
The Registry agent preserves the model selected through autonomous experimentation. It verifies the designated champion checkpoint and its associated records, persists the model, and registers its evaluation metrics, training configuration, and experimental provenance. This process connects the final evolved model to the experiments and decisions that produced it.

Specialist agents do not communicate directly with one another. Instead, the orchestrator coordinates task handoffs, and specialist agents consume upstream artifacts through explicit references in their assigned tickets. This design establishes clear responsibility boundaries while allowing specialists to make implementation decisions autonomously within their respective task constraints.

The evaluation stage is implemented by a fixed evaluation runner rather than a specialist agent. It scores model predictions according to the established evaluation contract, independently of the agents responsible for experimental optimization. The corresponding evaluation controls are described in Section~\ref{subsec:evaluation-isolation}.

Zevo additionally supports independently configurable language models for different agent roles, including proprietary models such as Claude and GPT and open-weight models such as Kimi and Qwen. Users can therefore configure agent capabilities according to the requirements of different responsibilities. The language models underlying these agents are configured independently of the target language model being improved.

\subsubsection{Ticket-Based Communication and Coordination}
\label{subsec:communication}
Language model development requires communication that extends beyond individual agent sessions. Training and inference workloads may run for hours or days, downstream tasks may depend on artifacts produced by earlier stages, and execution interruptions may require agents to resume previously incomplete work. Coordinating these activities solely through transient conversational context makes it difficult to preserve experimental dependencies and execution state over extended periods. Zevo addresses this challenge through a persistent communication and coordination layer organized around structured tickets. Rather than treating agent communication solely as an exchange of information, Zevo binds communication to explicit computational tasks, artifact dependencies, execution state, and verified results. Each ticket serves both as a communication interface between the orchestrator and specialist agents and as a persistent record of the corresponding experimental work.

\paragraph{Task-bound communication.}
Each ticket represents an explicit work order that specifies the assigned role, task objective, experimental parameters, input requirements, execution constraints, and expected outputs. The orchestrator creates tickets according to its experimental strategy, while the assigned specialist determines how to fulfill the task within these requirements. Upon completing its work, the specialist submits a task summary, artifact references, and relevant execution information through the same ticket. The execution engine verifies the submitted result, updates the ticket state, and activates the orchestrator when subsequent decisions are required. Communication is therefore directly connected to the progress and outcomes of experimental execution.

\paragraph{Artifact-aware communication.}
Specialist agents collaborate through explicit artifact references rather than direct conversations.
For example, after the Data agent produces a dataset, the orchestrator creates a Train ticket
referencing that dataset and the selected parent checkpoint. The resulting checkpoint becomes an
input to an Inference ticket, whose predictions are subsequently passed to the evaluation runner.
This mechanism allows agents to consume verified upstream outputs without reconstructing the
complete context of previous tasks. The underlying artifact management mechanisms are described
in Section~\ref{subsec:artifacts}.

\paragraph{Persistent communication.}
Each ticket preserves its associated instructions, messages, progress updates, execution records, and returned results independently of individual agent sessions. This persistent record provides agents with the task context and execution history required across successive activations, allowing collaboration to remain consistent over extended experimental horizons and execution interruptions.

\subsubsection{Instructions, Skills, and Memory}
\label{subsec:agent-support}
Effective agent specialization requires not only assigning distinct responsibilities but also providing the contextual knowledge necessary to fulfill those responsibilities. As illustrated in Figure~\ref{fig:architecture}, Zevo organizes agent context into three complementary components: instructions, skills, and memory. Instructions define what an agent is responsible for, skills provide reusable methods for accomplishing its tasks, and memory preserves knowledge accumulated through previous experimentation.

\paragraph{Instructions.}
\label{subsec:instructions}
Zevo defines agent responsibilities, decision boundaries, and execution requirements through structured instructions. Each agent receives a role definition, objectives, operational guidance, and shared system rules, together with additional instructions specifying the input and output requirements associated with different task formats. At each activation, Zevo assembles the relevant instructions and invocation requirements into the agent's working context. More extensive operational guidance remains available through the task workspace and can be consulted when necessary. Stable instruction prefixes can additionally benefit from prompt caching when supported by the underlying agent model. The separation between general role instructions and task-specific ticket requirements allows the same specialist agent to operate across heterogeneous language models, datasets, training methods, and computational environments.

\paragraph{Skills.}
\label{subsec:skills}
Skills provide reusable methodological and operational knowledge that agents can apply to particular tasks. Each skill describes its applicability, recommended procedures, and execution requirements, optionally accompanied by supporting reference materials. Role-specific skills cover data acquisition, format conversion, synthetic data construction, teacher-based augmentation, training algorithms, inference procedures, and computational environment management. For example, the Train agent can access skills for supervised fine-tuning (SFT), direct preference optimization (DPO), group relative policy optimization (GRPO), and generalized knowledge distillation (GKD). The current training skills build on Hugging Face TRL, with agents generating task-specific training programs around its trainer implementations.

Rather than executing a fixed collection of predefined training scripts, agents identify applicable skills and adapt their procedures to the experimental requirements. For example, the Train agent can combine guidance for a selected optimization method with infrastructure-specific knowledge to determine suitable training configurations and generate the corresponding implementation. Zevo makes relevant skills available through each agent's task workspace, allowing agents to discover applicable skills through their names and descriptions and retrieve detailed guidance on demand. Separating skills from role instructions also supports system extensibility, as new training methods, data preparation procedures, and computational environments can be introduced without changing existing agent responsibilities or communication interfaces.

\paragraph{Memory.}
\label{subsec:context-memory}
Unlike instructions and skills, which provide predefined knowledge and guidance, memory captures findings and experience acquired during autonomous experimentation. Zevo maintains structured memory entries that preserve experimental observations, operational requirements, failure diagnoses, and verified solutions. Each entry is associated with its source ticket, supporting evidence, and applicability conditions. During task completion, specialist agents can submit new findings and recommendations derived from their execution experience. For example, the Train agent may identify a software compatibility requirement for a particular model and computing environment. Once recorded, this knowledge can inform subsequent training tasks involving similar conditions, reducing the need to rediscover the same solution.

Before each agent activation, Zevo retrieves relevant memory according to the agent's role, task inputs, and execution environment. Applicable entries are incorporated into the working context, allowing agents to build upon previous findings without reconstructing the complete history of conversations and execution logs. Specialist agents primarily retrieve experience relevant to their own responsibilities, while findings designated for sharing can be made available to the orchestrator to inform subsequent experimental planning. When new evidence revises an existing finding, Zevo preserves the updated information together with its provenance history. Memory is scoped to the current development run and remains subject to the information-access boundaries defined in Section~\ref{subsec:evaluation-isolation}.

Together, instructions, skills, and memory provide complementary forms of contextual support. While instructions establish consistent responsibilities and skills provide reusable methodological knowledge, memory enables experience acquired during execution to inform subsequent experiments. Through this design, Zevo supports the refinement of experimental and operational decisions alongside the improvement of the target language model through parameter updates.

\subsection{Persistent Execution Engine}
\label{subsec:engine-state}
Autonomous model development requires more than generating effective experimental strategies. Model training and evaluation involve prolonged computational workloads, resource contention, software incompatibilities, invalid outputs, and interruptions that may occur independently of agent reasoning. Sustaining experimentation over extended horizons therefore requires an execution framework that preserves progress and coordinates recovery across agent sessions and computational jobs. Zevo addresses these requirements through a persistent execution engine that implements the inner execution loop. As illustrated in Figure~\ref{fig:architecture}, this loop consists of four operations: scheduling eligible tasks, executing agent invocations and computational workloads, tracking their execution state, and checking the resulting outputs. By maintaining execution state independently of individual agent sessions and coordinating recovery according to the nature of execution problems, the engine translates agent-generated decisions into verified experimental results.

\subsubsection{Scheduling and Agent Activation}
\label{subsec:scheduling}
The scheduler manages the execution lifecycle of tickets and determines when the corresponding agents should be activated. Events such as newly assigned tasks, messages requiring action, and remote job completion generate wakeup requests associated with the relevant tickets. For each request, the scheduler examines the current ticket state, execution lane, task dependencies, and concurrency constraints to determine whether execution can proceed. Duplicate requests associated with the same ticket are consolidated, while execution locks prevent multiple agent invocations from processing the same task concurrently.

Once the execution conditions are satisfied, Zevo assembles the relevant role instructions, task requirements, artifact references, and applicable memory into the agent's working context and activates the responsible agent. Following the invocation, the execution engine records the returned result and updates the ticket state to indicate whether the task requires additional processing, is waiting for an external workload, or is ready for completion. Wakeup requests, invocation records, and ticket states are persisted independently of individual agent sessions, allowing Zevo to maintain unfinished work across interruptions and providing the state information necessary to reconcile and resume execution.

\subsubsection{Asynchronous and Parallel Execution}
Zevo supports asynchronous execution to decouple agent activity from long-running computational workloads. When an agent submits a remote job, the execution engine records its execution identifier and associated ticket, allowing the agent to terminate its current invocation while the workload continues independently. Upon job completion, the engine generates a wakeup request and reactivates the responsible agent to collect artifacts, examine execution evidence, and submit the task result for verification.

Independent tasks can also execute concurrently when their artifact dependencies, agent concurrency limits, and computational resource requirements permit. This allows agent activities and computational workloads to overlap without requiring the entire system to wait for individual operations to complete.

Optimization and held-out testing operate in independently scheduled execution lanes. Held-out evaluation can proceed alongside subsequent optimization work when resources and task dependencies permit, subject to the information-access boundaries described in Section~\ref{subsec:evaluation-isolation}.

\subsubsection{Execution Tracking and Verification}
Reliable autonomous experimentation requires distinguishing the completion of a computational workload from the successful completion of its intended task. For example, a training job may terminate without reporting an execution error while producing an incomplete checkpoint, inconsistent configuration records, or artifacts that cannot be consumed by subsequent development stages. Zevo therefore integrates execution tracking with structured result verification. When an agent submits a training or inference workload, the execution engine records its identifier, execution location, associated ticket, and available status information. The engine monitors the workload and uses its termination status and execution evidence to determine whether result collection or recovery is required.

During result collection, the responsible agent examines the generated files and submits the corresponding task result. The execution engine validates this result against the established stage contract, checking the completeness of required fields, the availability of necessary artifacts, and the consistency between the declared outputs and assigned experimental inputs. For example, a training result must provide a usable model checkpoint and the associated configuration records, while an inference result must provide predictions corresponding to the assigned model and evaluation inputs. Once verification succeeds, the engine registers the resulting artifacts and marks the corresponding ticket as complete. Results that fail verification are returned for repair or replanning rather than being passed directly to downstream tasks.

Evaluation results undergo a similar verification procedure. The evaluation runner binds model predictions to the prescribed scoring data and evaluator, verifies the resulting metric records, and associates them with the corresponding candidate checkpoint. By separating workload completion from result acceptance, Zevo reduces the propagation of incomplete or inconsistent outputs across interdependent development stages.

\subsubsection{Failure Recovery and Reconciliation}
\label{subsec:engine}
Continuous model development requires the ability to recover from execution problems without unnecessarily discarding previously completed work. Zevo integrates failure classification, agent self-repair, and execution state reconciliation into its execution engine, allowing recovery to occur within the existing experimental workflow. The system distinguishes four recovery paths according to the scope and recoverability of a problem.

\paragraph{Continuation.}
When an interrupted workload can be resumed from an available execution state, Zevo continues the existing task without restarting the entire experiment. For example, if interrupted training has produced a resumable checkpoint containing model parameters, optimizer state, and training progress, the Train agent can resume from that checkpoint and execute the remaining training steps. This mechanism preserves completed computational work whenever possible.

\paragraph{Local repair.}
When a failure originates from an agent-generated program, execution command, or output artifact, Zevo provides the corresponding error messages, logs, and verification findings to the responsible specialist. The agent is reactivated to diagnose the problem, revise its implementation, and re-execute the task within its original objectives and constraints. For example, the Train agent may correct a software compatibility issue without changing the assigned dataset, training strategy, or parent checkpoint.

\paragraph{Experimental replanning.}
Problems that cannot be resolved within the existing task are returned to the orchestrator. Such failures may require changes to upstream dependencies, computational resource allocation, or the experimental strategy itself. The orchestrator analyzes the available failure evidence and determines an alternative plan within the permitted decision space, addressing problems that extend beyond the responsibilities of an individual specialist agent.

\paragraph{Termination.}
When the conditions required for successful execution cannot be satisfied, such as unavailable access permissions, unsuitable required inputs, or exhausted repair attempts, Zevo marks the affected task as failed and preserves its execution records and failure evidence.

Recovery attempts and their outcomes remain associated with the originating ticket. Verified solutions can additionally be retained in memory and retrieved by subsequent tasks when their applicability conditions are satisfied, allowing failure recovery to contribute knowledge that informs future experimental execution. These recovery paths reflect the decision boundaries established by the multi-agent architecture: continuation and local repair preserve the existing experimental strategy whenever possible, while experimental replanning allows the orchestrator to revise higher-level decisions when necessary. Through this separation, Zevo handles execution problems at the appropriate level while preserving experimental dependencies and previously generated artifacts. The empirical analysis of execution reliability examines the effectiveness and computational overhead of these mechanisms across the evaluated runs.

\subsection{Compute and Artifact Management}
\label{subsec:deployment}
Sustained autonomous experimentation requires flexible access to computational resources and persistent access to the artifacts generated throughout model development. The resource layer illustrated in Figure~\ref{fig:architecture} connects agent-driven experimentation to heterogeneous computing environments, maintains the artifact dependencies underlying each experiment, and extends the system through external tools and services. These mechanisms provide the foundation for portable execution, computational resource reuse, experimental traceability, and integration with existing machine-learning infrastructure.

\subsubsection{Compute Backends and Resource Allocation}
Zevo supports multiple computing environments, including on-demand cloud GPU instances, dedicated GPU servers accessed through SSH, and shared computing clusters managed by Slurm. The Infrastructure agent acquires or verifies computational resources according to the user-selected environment, applicable resource constraints, and any configured budget. It records the connection details, available devices, and usage conditions required by downstream tasks. The Train and Inference agents consume these resource records to prepare execution programs and submit computational workloads, while the execution engine tracks the corresponding jobs and coordinates result collection and recovery. This separation allows experimental agents to focus on model development while the infrastructure and execution mechanisms manage the underlying computing environment.

To accommodate different workload characteristics and resource allocation policies, Zevo supports three allocation granularities. Per-run allocation retains computational resources throughout a development run, allowing them to be reused across successive training, inference, and other computational stages. Per-stage allocation retains resources for an individual development stage, including its associated repair attempts, and releases them when the stage is completed. Per-submission allocation, available for Slurm environments, allocates computational resources independently for individual workload submissions and releases them upon completion, with subsequent workloads and repair attempts reacquiring resources through new submissions. These allocation mechanisms allow users to balance computational resource occupancy against the overhead of repeated provisioning and scheduling according to their infrastructure and experimental requirements.

Although Zevo supports configurable computational constraints and budgets, these capabilities are independent of the experimental setting adopted in this work. Our evaluation investigates sustained autonomous experimentation without preset per-run time or compute budgets, while remaining subject to practical resource availability.

\subsubsection{Artifact Management and Experimental Provenance}
\label{subsec:artifacts}
Zevo manages experimental artifacts through persistent storage, explicit registration, and dependency binding. These artifacts include datasets, preparation recipes, training programs, configurations, model checkpoints, predictions, evaluation results, and execution logs. Upon successful task verification, each artifact is registered with its source ticket, artifact type, storage location, and associated metadata. The artifacts remain available in run-specific storage or remote computational environments independently of individual agent sessions.

For downstream tasks, the execution engine resolves input dependencies to registered artifacts and verifies their availability before execution. Together with records of agent models, execution configurations, task completion states, and recovery histories, these dependencies establish an experimental provenance chain connecting evaluation results to the corresponding checkpoints, training procedures, and data sources.

Persistent artifact management also allows subsequent experiments to reuse previously generated datasets, checkpoints, and training programs without unnecessarily repeating completed work. Verified artifacts remain available across execution interruptions, supporting both reliable autonomous execution and experiment inspection and reuse through the Zevo platform.

\subsubsection{Plugins and External Integrations}
Zevo supports integration with external tools and services through plugins and extensions, allowing autonomous model development to operate within existing machine-learning ecosystems. For example, users can configure Zevo to upload trained models to Hugging Face and record training metrics and logs through Weights \& Biases (W\&B). These integrations complement Zevo's internal artifact and execution management mechanisms by connecting experimental workflows to external services for model distribution, experiment tracking, and monitoring. By supporting such integrations alongside its core architecture, Zevo enables users to incorporate autonomous experimentation into their existing model development workflows.

\subsection{Feedback-Driven Model Improvement}
\label{sec:workflow}
\label{subsec:evolution-overview}
The preceding components establish the coordination and execution infrastructure required for autonomous model development. Building upon this infrastructure, Zevo implements the outer improvement loop, which connects successive training experiments through validation feedback and accumulated execution experience. Rather than executing a predetermined training pipeline repeatedly, Zevo treats each experiment as an opportunity to evaluate an improvement strategy, obtain new evidence, and refine subsequent decisions. This process operates at both the iteration level and the individual training workload level. In addition to determining how individual experiments are conducted, Zevo autonomously determines which checkpoints to build upon and when to conclude the overall improvement process.

\subsubsection{Experimental Planning and Refinement}
\label{subsec:iterative-refinement}
Each development iteration begins with an experimental strategy formulated by the orchestrator. Within the permitted level of autonomy, the strategy specifies the improvement direction, training data, optimization method, training configurations, parent checkpoint, and computational resource requirements. The orchestrator translates these decisions into interdependent tickets, which are implemented by specialist agents and coordinated by the execution engine.

After evaluating the resulting model, the orchestrator analyzes its validation performance, training configuration, previous experimental outcomes, and execution evidence. These observations inform subsequent decisions, such as refining an existing training procedure, revising data composition, adjusting optimization configurations, or exploring alternative approaches. As illustrated in Figure~\ref{fig:zevo-original-intro}, successive experiments are connected through this feedback process rather than specified as a complete training plan before execution.

\subsubsection{Adaptive Training Control}
Feedback-driven improvement can also operate within individual training workloads. For long-running experiments, obtaining validation results only after completing an entire training iteration may delay the identification of ineffective optimization strategies or performance regressions. To shorten this feedback cycle, Zevo optionally supports mid-training validation. When enabled, the system determines when to save intermediate checkpoints and evaluate them using the established validation configuration. Intermediate validation results, together with observed training progress and execution information, provide evidence for determining whether the current workload should continue or terminate early.

Intermediate checkpoints, validation measurements, and the corresponding decisions are retained within the experimental record, allowing them to inform the orchestrator's interpretation of the completed experiment and its planning of future training strategies. Adaptive training control therefore extends the improvement loop from the iteration level to the training workload level. Whereas iterative experimentation allows Zevo to revise strategies between completed experiments, mid-training validation allows it to adapt the execution of an ongoing experiment before its planned completion. This capability is particularly relevant to large-scale model training, where individual experiments may consume substantial computational resources and require extended execution time. The empirical study examines its application to full-parameter instruction tuning of a 32B language model.

\subsubsection{Model Selection and Experimental Progression}
\label{subsec:model-selection-progression}
Successive training experiments do not necessarily produce monotonically improving models. Changes in training data, optimization methods, or training intensity may improve some capabilities while degrading others. Zevo therefore separates experimental progression from final model selection. This separation allows the orchestrator to explore alternative improvement trajectories while preserving the best model identified throughout experimentation.

\paragraph{Parent checkpoint selection.}
At each iteration, the orchestrator autonomously determines which available checkpoint to use as the parent model for the next training experiment. This decision is informed by validation performance, previous experimental outcomes, and the intended improvement strategy. Zevo does not require successive iterations to continue from either the most recently trained checkpoint or the current validation champion. Instead, the orchestrator can select among available checkpoints within the permitted decision space, allowing it to revisit earlier models, refine successful strategies, or explore alternative improvement directions. Model development can therefore follow multiple experimental trajectories rather than a strictly sequential chain of parameter updates.

\paragraph{Validation-based model selection.}
Throughout a development run, Zevo maintains a validation champion representing the candidate checkpoint with the best observed performance according to the established validation objective. The validation champion is updated when a candidate achieves better validation performance, independently of which checkpoint is selected as the parent model for subsequent training. Figure~\ref{fig:zevo-original-intro} illustrates this distinction. Although Zevo conducts seven training iterations, the checkpoint produced in the fifth iteration achieves the highest validation accuracy and is therefore selected as the evolved model. Subsequent experiments contribute additional evidence about alternative training strategies without replacing the validation champion unless they achieve better validation performance.

\paragraph{Autonomous run termination.}
In addition to determining subsequent experimental strategies, the orchestrator autonomously decides when to conclude the model improvement run. Rather than relying exclusively on a predefined number of training iterations or a fixed computational budget, the orchestrator can assess the progress of model improvement, previous experimental outcomes, remaining improvement opportunities, and practical computational constraints when determining whether further experimentation is warranted. This allows the experimental horizon to emerge from the improvement process itself rather than being fully specified before execution. Upon completion of the run, the Registry agent verifies and preserves the designated validation champion together with its training configuration, evaluation records, and experimental provenance.

Checkpoint selection and run termination follow the validation-based evaluation protocol formalized in Section~\ref{subsec:evaluation-isolation}.

Together, experimental planning, adaptive training control, autonomous checkpoint selection, and autonomous run termination establish a continuous improvement loop in which model performance and accumulated execution experience inform subsequent development decisions. Supported by persistent agent coordination, reliable execution, and explicit artifact dependencies, this loop enables Zevo to sustain autonomous language model improvement over extended experimental horizons.

\section{Zevo Platform}
\label{sec:capabilities}
\label{subsec:capabilities}
Zevo provides an open research platform with both a command-line interface (CLI) and an interactive web-based interface. Building upon the system architecture described in Section~\ref{sec:system}, the platform enables researchers to configure and launch autonomous model development experiments, inspect and interact with ongoing execution, and share and reuse experimental resources. These capabilities make autonomous experimentation accessible, transparent, and reproducible without requiring researchers to implement the underlying agent coordination and execution infrastructure.

\subsection{Experiment Configuration and Launch}
\label{subsec:run-setup}
\begin{figure}[!t]
\centering
\includegraphics[width=\linewidth]{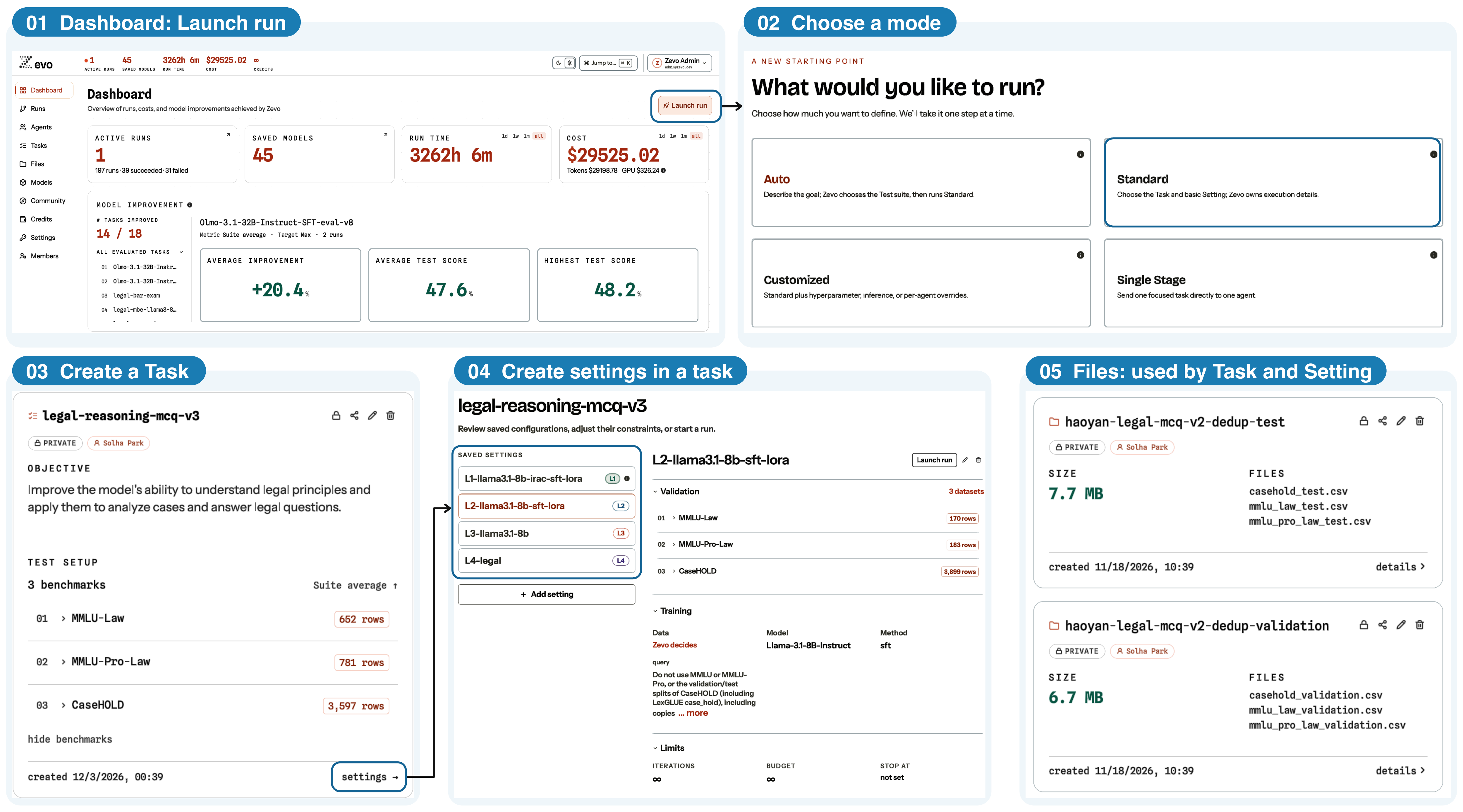}
\caption{\captionlead{Configuring and launching autonomous model development with Zevo.}
The panels illustrate the process of launching a run from the Dashboard (01), selecting a workflow mode (02), defining a Task with its improvement objective and evaluation benchmarks (03), configuring alternative experimental Settings within a Task (04), and managing reusable Files referenced by Tasks and Settings (05). The law task example illustrates how experimental objectives, evaluation protocols, training configurations, and data resources are organized within the Zevo platform.}
\label{fig:platform-workspace}
\end{figure}

Zevo allows researchers to configure and launch model development experiments through its web interface or CLI. As illustrated in Figure~\ref{fig:platform-workspace}, users select a workflow mode, define an improvement objective and evaluation contract, configure experimental settings, and provide the required computational and data resources.

\paragraph{Tasks, Settings, and Files.}
Zevo separates development objectives from experimental configurations. A Task defines the improvement objective and evaluation contract, while a Setting specifies the starting model, training data, training method, autonomy level, and execution configuration. Multiple Settings can be associated with the same Task, allowing researchers to investigate alternative improvement strategies under a common evaluation protocol. Training datasets, evaluation data, and other experimental inputs are managed as reusable Files that can be referenced across Tasks, Settings, and Runs.

\paragraph{Agent and compute configurations.}
Users can independently configure language models for the orchestrator and specialist agents and establish reusable connections to cloud GPU services, dedicated GPU servers, and Slurm-managed clusters. When launching a run, users select the desired agent and compute configurations and optionally specify GPU limits, resource allocation modes, iteration limits, cost budgets, runtime limits, and stopping thresholds. Each run retains its own experimental configuration and execution records, supporting controlled comparisons and repeated experimentation.

\subsection{Experiment Transparency and Human Steering}
\begin{figure}[!t]
\centering
\includegraphics[width=\linewidth]{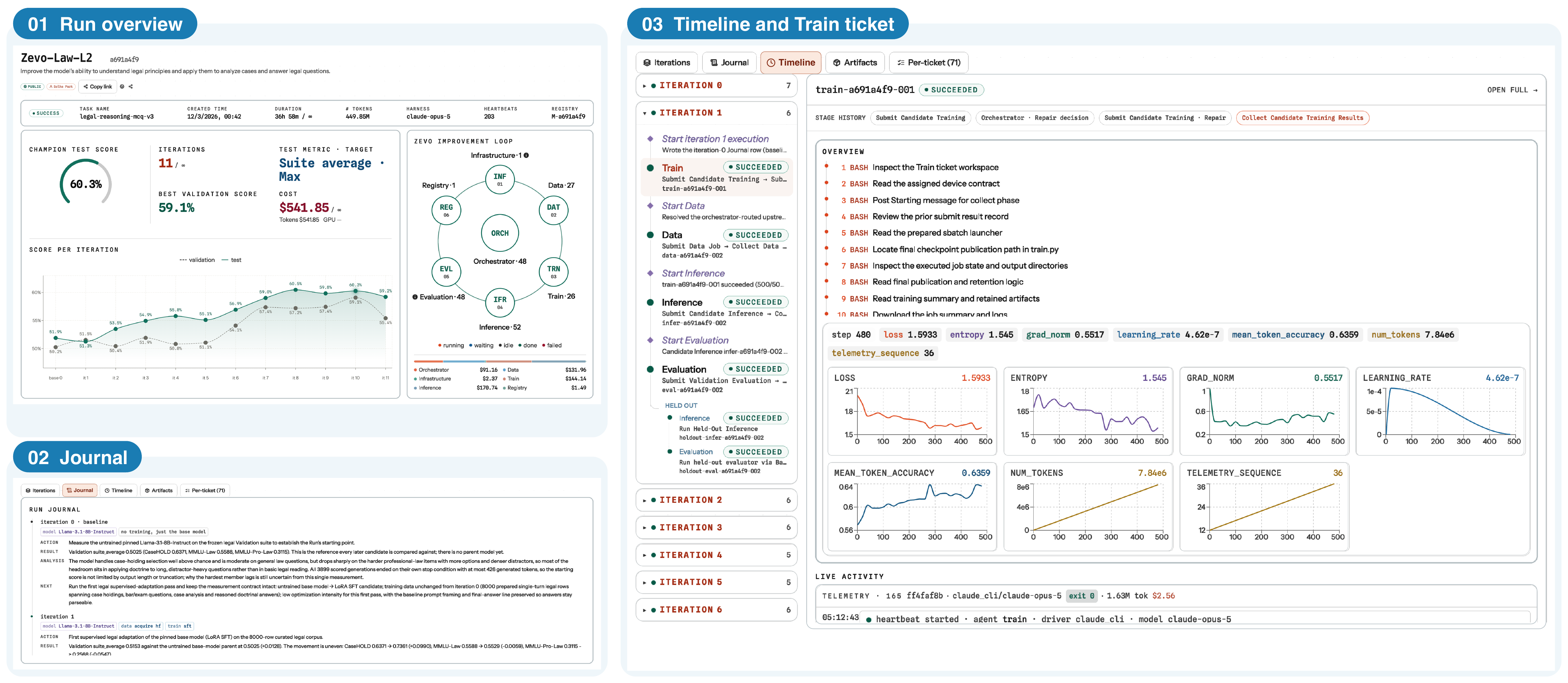}
\caption{\captionlead{Inspecting autonomous model development at multiple levels of granularity.}
Using the Zevo-Law-L2 run as an example, the Run Overview (01) presents aggregate experimental metrics and model performance across iterations. The Journal (02) records experimental actions, outcomes, analyses, and subsequent plans. The Timeline and selected Train ticket (03) expose individual agent activities, execution records, and training telemetry. Together, these views connect model performance to the experimental decisions and execution processes underlying its improvement.}
\label{fig:platform-run-detail}
\end{figure}

Zevo exposes autonomous model development at multiple levels of granularity, from aggregate model performance to individual experimental decisions and computational workloads. Figure~\ref{fig:platform-run-detail} illustrates these capabilities using the Zevo-Law-L2 run.

\paragraph{Model development trajectories.}
The Run Overview summarizes execution status, iteration count, runtime, cost, and model performance. Validation and held-out test curves visualize the development trajectory and identify the validation-selected checkpoint. When mid-training validation is enabled, users can also inspect intermediate checkpoints, validation measurements, and decisions concerning training continuation or early termination.

\paragraph{Experimental decision and execution inspection.}
The Iterations view presents the training data, parent models, training methods, and evaluation results associated with each iteration. The Journal records experimental actions, outcomes, analyses, and subsequent plans. The Timeline and Per-ticket views expose task assignments, agent messages, execution attempts, recovery processes, and training telemetry, while the Artifacts view provides access to the corresponding datasets, configurations, generated programs, predictions, and checkpoints. Together, these views connect observed model improvements to the underlying experimental decisions and execution processes.

\paragraph{Interactive human steering.}
Zevo allows users to guide ongoing model development through User Instructions, such as introducing training constraints, revising data strategies, adjusting resource requests, or redirecting subsequent experiments. Each instruction is recorded together with its processing status and associated decisions. Users can also pause, modify, or cancel ongoing execution through the available run controls, providing explicit and traceable mechanisms for human interaction.

\subsection{Reproducibility, Sharing, and Reuse}
Building upon the persistent experimental records described in Section~\ref{sec:system}, Zevo provides mechanisms for sharing and reusing model development resources.

\begin{figure}[!t]
\centering
\includegraphics[width=\linewidth]{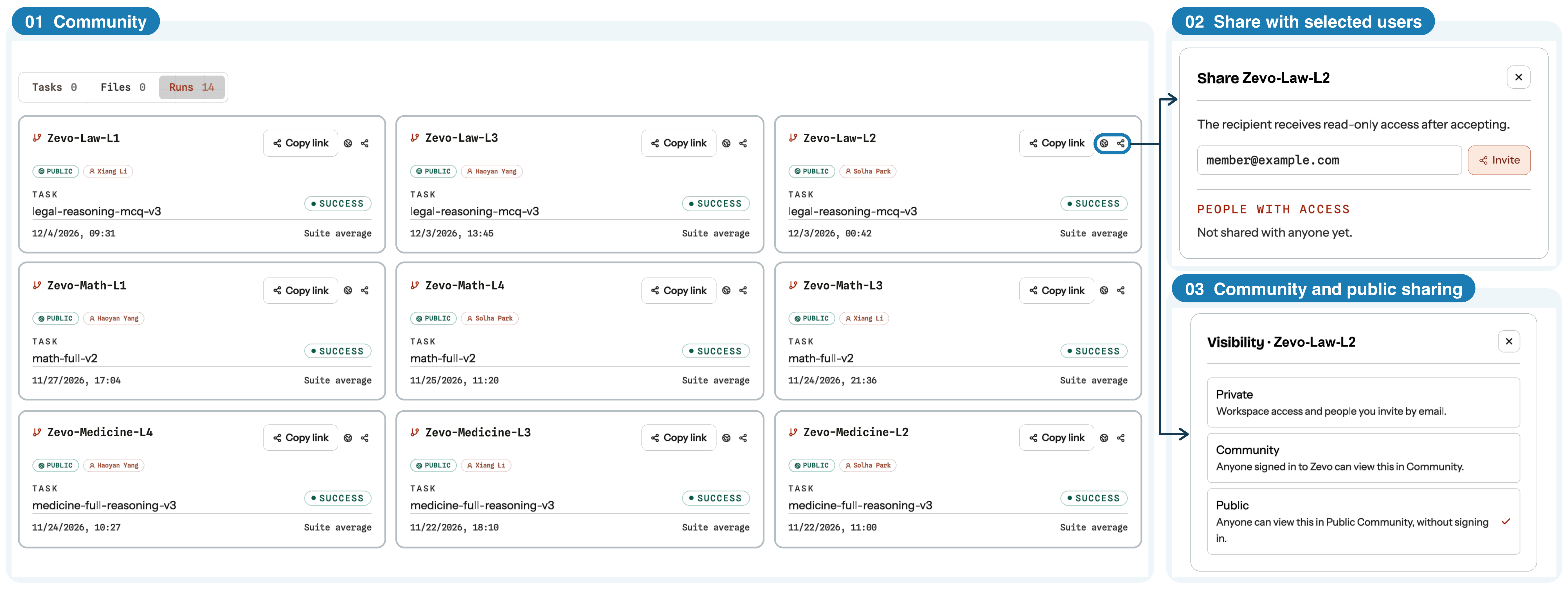}
\caption{\captionlead{Sharing autonomous model development experiments with collaborators and the research community.}
The Community interface (01) enables researchers to browse shared Tasks, Files, and Runs. Resource owners can invite selected collaborators by email to provide read-only access (02) or configure resource visibility (03). Community visibility allows signed-in Zevo users to access shared resources, while Public visibility enables access without authentication.}
\label{fig:platform-community}
\end{figure}

\paragraph{Resource sharing.}
As illustrated in Figure~\ref{fig:platform-community}, users can share Tasks, Files, and Runs with selected collaborators or the broader research community. Resource owners can grant read-only access through email invitations or configure resource visibility. Private resources are restricted to authorized users, Community resources are accessible to signed-in Zevo users, and Public resources can be accessed without authentication.

\paragraph{Community-based reuse.}
The Community interface organizes shared Tasks, Files, and Runs, allowing researchers to discover existing development objectives, reuse experimental configurations and data resources, and inspect previously conducted experiments. Shared runs expose model performance trajectories, journals, execution records, and associated artifacts, supporting the investigation of alternative improvement strategies.

\paragraph{Open experimental records.}
We release the experimental traces of all 14 runs reported in this work alongside Zevo's open-source implementation and released model checkpoints. These records provide access to the experimental decisions, training configurations, generated programs, and evaluation results underlying the reported improvements.

\section{Zevo Evaluation Framework}
\label{sec:evaluation-design}
\label{sec:task-design}

Evaluating autonomous model improvement requires characterizing not only the performance of the resulting models but also the decisions delegated to the system and whether the observed improvements generalize beyond the feedback available during optimization. To this end, we introduce four levels of training autonomy, establish controlled evaluation protocols, and construct ZevoBench, a benchmark framework spanning diverse model development objectives, model scales, and training paradigms. Together, these components provide a systematic foundation for studying autonomous model improvement under varying degrees of human involvement.

\subsection{Levels of Training Autonomy}
\label{subsec:autonomy-levels}
\label{subsec:evaluation-comparisons}

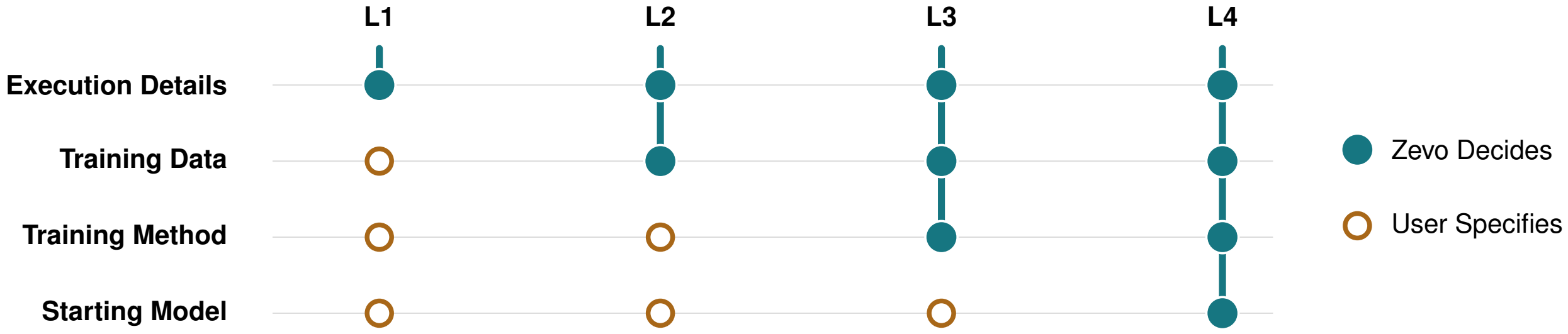
\begin{figure}[!t]
\centering\papertablestyle
\resizebox{\linewidth}{!}{%
\begin{tikzpicture}[x=.17\linewidth,y=2.35em,
    header/.style={font=\sffamily\bfseries\footnotesize},
    delegated/.style={fill=scopeTeal,draw=white,line width=.65pt},
    specified/.style={fill=white,draw=scopeOchre,line width=1.35pt}]
\definecolor{scopeTeal}{HTML}{167681}
\definecolor{scopeOchre}{HTML}{A86718}
\foreach \row/\heading in {1/Execution Details,2/Training Data,3/Training Method,4/Starting Model} {
    \node[header,anchor=east] at (0,-\row) {\heading};
    \draw[black!14,line width=.35pt] (.12,-\row) -- (3.68,-\row);
}
\foreach \level in {1,2,3,4} {
    \begin{scope}[shift={({\level-.5},0)}]
    \node[header] at (0,-.10) {L\level};
    \draw[scopeTeal,line width=2pt,line cap=round] (0,-.52) -- (0,-\level);
    \foreach \row in {1,2,3,4} {
        \ifnum\row>\level
            \draw[specified] (0,-\row) circle[radius=3.5pt];
        \else
            \draw[delegated] (0,-\row) circle[radius=4.6pt];
        \fi
    }
    \end{scope}
}
\draw[delegated] (3.98,-1.85) circle[radius=4.6pt];
\draw[specified] (3.98,-2.85) circle[radius=3.5pt];
\node[font=\sffamily\footnotesize,anchor=west] at (4.06,-1.85) {Zevo Decides};
\node[font=\sffamily\footnotesize,anchor=west] at (4.06,-2.85) {User Specifies};
\end{tikzpicture}}
\caption{\captionlead{Levels of training autonomy in Zevo.} From L1 to L4, users progressively delegate execution details, training data selection, training method selection, and starting-model selection to Zevo. Filled circles indicate decisions delegated to Zevo, while outlined circles indicate decisions specified by the user.}
\label{fig:setting-autonomy}
\end{figure}

Autonomy in language model development is not an all-or-nothing property. Model development involves multiple interdependent decisions, and users may choose to retain or delegate different responsibilities according to their objectives, expertise, and experimental constraints. We characterize training autonomy along four dimensions: execution details, which encompass training hyperparameters, data sampling and processing within permitted sources, program implementation, computational resource management, and failure handling; training data, which concerns the selection, acquisition, and construction of training examples; training method, which determines the learning objective, optimization paradigm, and parameter adaptation approach; and starting model, which determines the initial language model from which autonomous improvement proceeds. Based on these dimensions, we introduce four progressively more autonomous levels, as illustrated in Figure~\ref{fig:setting-autonomy}.

\paragraph{L1: Execution autonomy.} The user specifies the starting model, training data, and training method. Zevo autonomously determines unspecified execution details and iteratively refines training configurations within the prescribed recipe.

\paragraph{L2: Data autonomy.} In addition to execution details, Zevo determines the training data, allowing it to explore alternative data sources, construct synthetic supervision, and refine training mixtures. The starting model and training method remain specified by the user.

\paragraph{L3: Training-method autonomy.} Zevo determines the training method, training data, and execution details, while the starting model remains specified by the user. This level allows Zevo to explore alternative learning objectives and optimization strategies.

\paragraph{L4: Model-development autonomy.} Zevo determines the starting model, training method, training data, and execution details given a user-defined objective and applicable experimental constraints. This level provides the broadest decision space, including the exploration of alternative model lineages.

The four levels define progressively broader experimental search spaces rather than different system architectures. Greater autonomy expands the scope of training decisions without changing the evaluation rules. Within each development setting, validation and held-out test populations, scoring procedures, aggregation rules, and metric directions remain fixed across autonomy levels. Importantly, greater autonomy does not necessarily translate into better model performance, as broader decision spaces introduce both additional improvement opportunities and greater exploration complexity.

\subsection{Evaluation Protocol and Isolation}
\label{subsec:evaluation-isolation}

Feedback-driven model improvement introduces two methodological challenges. First, evaluation results used to guide subsequent experiments become part of the optimization process, making improvements on these benchmarks insufficient to establish generalization. Second, changes in inference configurations or scoring procedures may alter measured performance independently of model training. We therefore establish an evaluation protocol that separates optimization feedback from independent performance measurement while maintaining consistent evaluation procedures.

\subsubsection{Validation and Held-out Testing}

We separate evaluation into two complementary components. Validation results provide feedback for experimental planning, training strategy refinement, parent checkpoint selection, and stopping decisions, while held-out test results independently measure the resulting model performance. Although held-out testing can be conducted on candidate checkpoints throughout experimentation, its results remain inaccessible to optimization agents and do not influence subsequent experimental decisions.

Zevo implements this separation through independent execution lanes and explicit information-access boundaries. Private held-out evaluation data are mounted with read-only access for the held-out execution lane but are not mounted into the ordinary optimization environment. Optimization context excludes private test artifacts and results, while held-out workers receive no optimization memory. Authorized prediction and scoring components access only the inputs required for their assigned evaluation tasks. These boundaries allow held-out evaluation to proceed alongside subsequent optimization without returning test results to the experimental planning loop.

\subsubsection{Controlled Inference and Scoring}
\label{subsec:evaluation-protocol}

Measured language model performance depends on both model parameters and evaluation procedures. To distinguish model improvement from changes in measurement, Zevo establishes a fixed evaluation contract specifying the benchmark population, inference query, answer fields, prediction schema, scoring procedure, metric direction, and aggregation rules. These components remain fixed throughout the corresponding optimization process.

Within each model lineage, the starting model and subsequent trained checkpoints are evaluated using the same prompt, input processing, decoding settings, generation-length limit, and answer extraction procedure. When Zevo selects an alternative starting model, a new baseline and corresponding inference configuration are established before training. Necessary model-specific formatting requirements, such as chat templates, are recorded without modifying the established configuration of an existing lineage. Starting models, Zevo-trained checkpoints, and human-trained references are evaluated under matched protocols where direct comparisons are made. The controlled quantity is the permitted generation length rather than the realized response length, which may vary across models.

Zevo additionally separates prediction generation from evaluation scoring. The Inference agent generates predictions according to the established inference configuration, while a fixed evaluation runner executes the prescribed scoring program or metric implementation. Optimization agents cannot modify scoring procedures after observing model predictions. When evaluator hashes are recorded, they are verified before execution. For evaluations involving model-based judgment, the judging model and procedure are fixed by the evaluation contract, although the resulting scores are not assumed to be deterministic.

For each evaluation suite, the aggregate score is computed as the macro-average of its constituent evaluation configurations. In domain-specific settings, the constituent metrics measure question-answering accuracy, while general-purpose instruction tuning combines native benchmark scores across heterogeneous capabilities. Individual benchmark results are retained alongside aggregate scores to support capability-specific analysis. Repeated evaluations of fixed checkpoints characterize variability in the evaluation process rather than variation across independently trained models or training seeds.

\subsubsection{Checkpoint Selection and Improvement Measurement}
\label{subsec:improvement-measurement}

As described in Section~\ref{subsec:model-selection-progression}, Zevo maintains a validation champion throughout each development run. The final evolved model is selected according to validation performance rather than the highest observed held-out test score. Formally, let \(\mathcal{C}\) denote the candidate checkpoints considered during a run and \(S_{\mathrm{val}}(M)\) denote the aggregate validation score of model \(M\). The selected model is defined as
\[
M^{*} = \operatorname*{arg\,max}_{M\in\mathcal{C}} S_{\mathrm{val}}(M).
\]

We evaluate the selected model relative to two complementary reference points: its corresponding starting model, \(M_{\mathrm{start}}\), and the human-trained reference associated with the development objective, \(M_{\mathrm{human}}\). The corresponding performance differences are defined as
\[
\begin{aligned}
\Delta_{\mathrm{start}} &= S_{\mathrm{test}}(M^{*}) - S_{\mathrm{test}}(M_{\mathrm{start}}),\\
\Delta_{\mathrm{human}} &= S_{\mathrm{test}}(M^{*}) - S_{\mathrm{test}}(M_{\mathrm{human}}),
\end{aligned}
\]
where \(S_{\mathrm{test}}\) denotes the aggregate held-out test score. The former measures the improvement achieved from the corresponding starting model, while the latter characterizes the competitiveness of the evolved model relative to an established human-developed training approach.

To measure improvement beyond initial training, let \(M_{\mathrm{first}}\) denote the first trained checkpoint of a run. We compare its held-out test score with that of the validation-selected checkpoint:
\[
\Delta_{\mathrm{iter}} = S_{\mathrm{test}}(M^{*}) - S_{\mathrm{test}}(M_{\mathrm{first}}).
\]

This difference characterizes the additional performance gains associated with successive experimentation. For runs that explore alternative starting models, development trajectories may reflect both model selection and subsequent training. Improvements achieved through training within a newly selected model lineage are therefore measured against its corresponding starting-model baseline.

\subsection{Data Contamination and Experimental Provenance}
\label{subsec:evaluation-integrity}

Autonomous data acquisition and construction introduce potential risks of overlap between training and evaluation examples, particularly at higher autonomy levels where Zevo can discover external datasets, generate synthetic examples, and revise training data mixtures. To mitigate these risks, the data preparation pipeline checks overlap between validation and held-out test populations and supports filtering training examples against evaluation-question identities. Detected overlaps are removed or rejected before the corresponding artifacts are accepted. These checks are designed to operate without exposing private held-out evaluation examples to optimization agents.

These controls address overlap introduced during autonomous data preparation. They do not establish the complete absence of pre-existing contamination in starting models or guarantee the detection of all semantically equivalent or paraphrased evaluation examples.

Through the artifact management mechanisms described in Section~\ref{sec:system}, Zevo additionally retains the provenance of training datasets, parent checkpoints, generated programs, execution configurations, and evaluation results. These records document how externally acquired data, synthetic supervision, and training methods enter the optimization process, allowing researchers to inspect data preparation procedures and trace reported model improvements to the experiments that produced them.

\begin{table}[!t]
\caption{\captionlead{Model development settings and reference configurations in ZevoBench.} Each setting specifies a reference starting model, human-trained reference, training method, training dataset, and corresponding validation and held-out test configurations. Reference training configurations define the prescribed decisions at the applicable autonomy levels, while evaluation objectives remain fixed across autonomy levels. Dataset sizes are provided in Appendix~\ref{app:datasets}.}
\label{tab:domain-settings}
\centering\papertablestyle
\begin{NiceTabularX}{\textwidth}{@{}>{\raggedright\arraybackslash}p{.10\textwidth}>{\raggedright\arraybackslash}p{.132\textwidth}l@{\hspace{10pt}}>{\raggedright\arraybackslash}X@{}}
\toprule
\tablehead{Task} & \tablehead{Domain} & \tablehead{Configuration} & \tablehead{Details} \\
\midrule
\Block[l]{6-1}{General-\\purpose} & \Block[l]{6-1}{Instruction\\Tuning~\citep{olmo2025olmo3}} & Starting model & OLMo-3-1125-32B \\[1.5pt]
 & & Human-trained reference & OLMo-3.1-32B-Instruct-SFT~\citep{olmo2025olmo3} \\[1.5pt]
 & & Training method & Full-parameter SFT \\[1.5pt]
 & & Training data & Dolci-Instruct-SFT~\citep{olmo2025olmo3} \\
\noalign{\vskip 9pt}
 & & Validation sets & \mbox{MATH-Hard~\citep{mathdataset}}, \mbox{GSM8K~\citep{gsm8k}}, \mbox{ARC Challenge~\citep{arcchallenge}}, Multi-turn Context (UltraChat)~\citep{ultrachat}, \mbox{MBPP~\citep{mbpp}}, \mbox{CodeContests~\citep{codecontests}}, \mbox{IF Multi-Constraints (verifiable)~\citep{ifbench}}, \mbox{Dolly~\citep{dolly}}, \mbox{OpenBookQA~\citep{openbookqa}}, \mbox{MMLU (val)~\citep{mmlu}}, \mbox{IF Multi-Constraints (length \& structure)~\citep{ifbench}}, \mbox{FOLIO~\citep{folio}} \\
\noalign{\vskip 9pt}
 & & Held-out test sets & \mbox{MATH~\citep{mathdataset}}, \mbox{AIME 2024~\citep{maa}}, \mbox{AIME 2025~\citep{maa}}, \mbox{OMEGA~\citep{omega}}, \mbox{BigBenchHard~\citep{bbh}}, \mbox{ZebraLogic~\citep{zebralogic}}, \mbox{AGIEval English~\citep{agieval}}, \mbox{MBPP+~\citep{evalplus}}, \mbox{HumanEval+~\citep{evalplus}}, \mbox{IFEval~\citep{ifeval}}, \mbox{IFBench~\citep{ifbench}}, \mbox{AlpacaEval LC~\citep{alpacaevallc}}, \mbox{PopQA~\citep{popqa}}, \mbox{GPQA Main~\citep{gpqa}}, \mbox{MMLU (test)~\citep{mmlu}}, \mbox{LiveCodeBench v3~\citep{livecodebench}} \\
\midrule
\Block[l]{18-1}{Domain-\\specific} & \Block[l]{6-1}{Math~\citep{zeng2025simplerl}} & Starting model & Qwen2.5-Math-7B~\citep{yang2024qwen25math} \\[1.5pt]
 & & Human-trained reference & Qwen-2.5-Math-7B-SimpleRL-Zoo~\citep{zeng2025simplerl} \\[1.5pt]
 & & Training method & GRPO~\citep{shao2024deepseekmath} \\[1.5pt]
 & & Training data & MATH Level 3--5~\citep{mathdataset,gallouedecmath8k} \\[1.5pt]
 & & Validation sets & \mbox{Omni-MATH~\citep{omnimath}}, \mbox{MATH~\citep{mathdataset}} \\
\noalign{\vskip 9pt}
 & & Held-out test sets & \mbox{GSM8K~\citep{gsm8k}}, \mbox{MATH500~\citep{math500}}, \mbox{Minerva Math~\citep{minerva}}, \mbox{OlympiadBench~\citep{olympiadbench}}, \mbox{AIME24-26~\citep{maa}}, \mbox{AMC23~\citep{maa}} \\
\cmidrule(l){2-4}
 & \Block[l]{6-1}{Medicine~\citep{sun2025reasonmed}} & Starting model & Qwen2.5-7B~\citep{qwen2024qwen25} \\[1.5pt]
 & & Human-trained reference & Qwen2.5-7B-ReasonMed-response-123k~\citep{sun2025reasonmed} \\[1.5pt]
 & & Training method & Full-parameter SFT \\[1.5pt]
 & & Training data & ReasonMed~\citep{sun2025reasonmed} \\
\noalign{\vskip 9pt}
 & & Validation sets & \mbox{CareQA~\citep{careqa}}, \mbox{MedExQA~\citep{medexqa}}, \mbox{MedXpertQA-Text~\citep{medxpertqa}}, \mbox{HEAD-QA-en~\citep{headqa}} \\
\noalign{\vskip 9pt}
 & & Held-out test sets & \mbox{MedQA-US~\citep{medqa}}, \mbox{MedMCQA~\citep{medmcqa}}, \mbox{PubMedQA~\citep{pubmedqa}}, \mbox{MMLU-Med~\citep{mmlu}} \\
\cmidrule(l){2-4}
 & \Block[l]{6-1}{Law~\citep{fernandes2025llamabar}} & Starting model & Llama-3.1-8B-Instruct~\citep{dubey2024llama3} \\[1.5pt]
 & & Human-trained reference & Bar-Llama adapter on Llama-3.1-8B-Instruct~\citep{fernandes2025llamabar} \\[1.5pt]
 & & Training method & LoRA SFT~\citep{hu2021lora} \\[1.5pt]
 & & Training data & MBE IRAC~\citep{fernandes2025llamabar} \\[1.5pt]
 & & Validation sets\textsuperscript{1} & \mbox{MMLU-Law~\citep{mmlu}}, \mbox{MMLU-Pro Law~\citep{mmlupro}}, \mbox{CaseHOLD~\citep{casehold}} \\[1.5pt]
 & & Held-out test sets\textsuperscript{1} & \mbox{MMLU-Law}~\citep{mmlu}, \mbox{MMLU-Pro Law~\citep{mmlupro}}, \mbox{CaseHOLD~\citep{casehold}} \\
\bottomrule
\end{NiceTabularX}
\par\vspace{4pt}
\begin{minipage}{\textwidth}
\scriptsize\raggedright
\textsuperscript{1}As the original MBE test set was unavailable, we constructed disjoint validation and held-out test subsets from three publicly available benchmarks: MMLU-Law, MMLU-Pro Law, and CaseHOLD.
\end{minipage}
\end{table}

\subsection{ZevoBench}
\label{subsec:zevobench}

We introduce ZevoBench, a benchmark framework designed to evaluate autonomous language model improvement across diverse development objectives, model scales, and training paradigms. Each development setting includes a reference starting model, training method, training corpus, human-trained reference, and separate validation and held-out test suites, as summarized in Table~\ref{tab:domain-settings}.

ZevoBench encompasses four complementary development settings. General-purpose instruction tuning investigates large-scale model improvement across heterogeneous capabilities, including reasoning, coding, factual knowledge, dialogue, and instruction following. The math task represents a reasoning-oriented setting with verifiable outcomes, enabling the study of autonomous reinforcement learning. The medicine task examines knowledge-intensive domain adaptation through supervised fine-tuning, while law investigates specialized model adaptation through parameter-efficient fine-tuning. Together, these settings cover diverse learning signals, optimization approaches, parameter scales, and computational requirements.

Across these four settings, ZevoBench comprises 50 evaluation sets (21 validation and 29 held-out test sets). Validation suites provide feedback for iterative experimentation, while held-out test suites independently assess whether the resulting model improvements generalize beyond this feedback. The reference training configurations establish the prescribed decisions at the applicable autonomy levels, while higher autonomy levels allow Zevo to explore alternative training data, training methods, and starting models without changing the evaluation objectives. This design enables systematic investigation of autonomous model improvement across heterogeneous development settings and degrees of training autonomy. Dataset sizes are provided in Appendix~\ref{app:datasets}.

\section{Zevo Empirical Evaluation}
\label{sec:experiments}
We evaluate Zevo to investigate whether autonomous model development can sustain effective improvement across diverse model scales, development objectives, training approaches, and levels of autonomy. Beyond final model performance, we examine the contribution of successive training iterations, the experimental decisions underlying model improvement, computational resource requirements, and the ability of the system to recover from execution failures and accumulate experience.

\subsection{Experimental Setup}
\label{subsec:setup}
\label{subsec:evaluation-coverage}
\label{subsec:evaluation-horizon}
We evaluate Zevo across all four development settings in ZevoBench, as introduced in Section~\ref{subsec:zevobench}. All experiments are conducted in Standard mode with predefined evaluation contracts, using Claude Opus 5 for the orchestrator and all specialist agents. For general-purpose instruction tuning, we evaluate L1 and L2 using the 32B reference starting model, allowing us to investigate autonomous data decisions while keeping the starting model and training method fixed. For math, medicine, and law, we evaluate all four autonomy levels. Together, these experiments comprise 14 runs involving seven starting models.

The instruction tuning experiments use NVIDIA B200 GPUs, while the domain-specific experiments use NVIDIA H200 GPUs. We impose no preset per-run limits on wall-clock time, GPU-hours, or training iterations. Experiments proceed under available computational resources, with Zevo autonomously determining subsequent experimental strategies, parent checkpoints, and run termination. Throughout experimentation, we record execution duration, completed training iterations, GPU-hours, agent token consumption, and associated costs.

Following the evaluation protocol established in Section~\ref{sec:evaluation-design}, we report the held-out test performance of the validation-selected model from each run and compare it with its corresponding starting model and human-trained reference. These comparisons characterize model improvement and competitiveness rather than compute-matched training efficiency.

\subsection{Model Improvement}
\label{subsec:model-improvement-results}
Across 14 runs and 139 training iterations, Zevo improves the held-out performance of all target models relative to their corresponding starting models. Averaged equally across runs, the validation-selected models achieve improvements of 11.79 percentage points over their starting models and 4.57 percentage points over the corresponding human-trained references. We first examine model improvement in large-scale instruction tuning and domain-specific development, followed by an analysis of the additional gains achieved through successive experimentation.

\subsubsection{Large-Scale Instruction Tuning}
\label{subsec:general-tasks}
\label{subsec:human-comparison}
General-purpose instruction tuning presents a challenging setting for autonomous model development because individual training experiments require substantial computational resources, while improvements must be balanced across heterogeneous language model capabilities. We investigate whether Zevo can sustain experimentation at this scale and refine its training strategies using feedback across multiple capabilities.

\paragraph{Model improvement across iterations.}
Table~\ref{tab:general-results} reports the performance of the validation-selected checkpoints from the Zevo-L1 and Zevo-L2 runs. Starting from a mean held-out score of 27.17\%, Zevo achieves 48.18\% at L1 and 47.00\% at L2, corresponding to improvements of 21.01 and 19.83 percentage points, respectively. Both models achieve performance comparable to the human-trained reference OLMo-3.1-32B-Instruct-SFT, which scores 48.37\%. On the validation suite, both Zevo models outperform the human-trained reference. Appendix~\ref{app:long-horizon-training} compares Zevo-L1's training configurations with Ai2's published recipe and details the inference settings used to evaluate Zevo-L1 and the reference model.

\begin{table}[!tp]
\caption{\captionlead{Performance of Zevo on 32B general-purpose instruction tuning.} We compare the validation-selected Zevo-L1 and Zevo-L2 checkpoints with their starting model and human-trained reference across 12 validation and 16 held-out test configurations. Starting denotes OLMo-3-1125-32B, while Human denotes OLMo-3.1-32B-Instruct-SFT. Starting scores are averaged across runs that use the same starting model. Aggregate scores assign equal weight to each evaluation configuration. In each Average row, the highest score is bold and the second highest is underlined.}
\label{tab:general-results}
\centering\papertablestyle
\setlength{\tabcolsep}{4pt}
\begin{tabularx}{\textwidth}{@{}lc*{4}{>{\centering\arraybackslash}X}@{}}
\toprule
\rowcolor{zesearchLink!9}\multicolumn{6}{@{}l@{}}{\rule[-3pt]{0pt}{13pt}{\sffamily\bfseries\fontsize{10}{12}\selectfont Instruction Tuning}} \\
\multicolumn{2}{@{}l}{} & \multicolumn{4}{c@{}}{\textit{OLMo-3-1125-32B}} \\
\cmidrule(l){3-6}
\tablehead{Split} & \tablehead{Benchmark} & \tablehead{Starting} & \tablehead{Human} & \tablehead{Zevo-L1} & \tablehead{Zevo-L2} \\
\midrule
 & MATH-Hard & $47.75$ & 51.58 & 51.37 & 50.14 \\
 & GSM8K & $48.45$ & 94.24 & 94.39 & 93.93 \\
 & ARC Challenge & $55.69$ & 92.98 & 91.97 & 91.97 \\
 & FOLIO & $56.86$ & 61.27 & 63.24 & 66.67 \\
 & CodeContests & $5.00$ & 5.00 & 10.00 & 7.50 \\
 & MBPP & $0.90$ & 57.83 & 58.43 & 62.05 \\
 & IF Multi-Constraints (verifiable) & $12.30$ & 77.80 & 78.60 & 74.60 \\
 & IF Multi-Constraints (length \& structure) & $21.67$ & 73.33 & 70.67 & 64.67 \\
 & OpenBookQA & $54.92$ & 86.14 & 89.56 & 89.56 \\
 & MMLU Validation & $45.32$ & 77.28 & 79.14 & 80.07 \\
 & Dolly & $24.90$ & 68.54 & 67.03 & 67.94 \\
 & Multi-turn Context (UltraChat) & $30.25$ & 49.60 & 49.20 & 49.60 \\
\multirow{-13}{*}{Val.} & \tablehead{Average} & 33.67 & 66.30 & \textbf{66.97} & \underline{66.56} \\
\midrule
 & MATH & $50.80$ & 74.91 & 74.41 & 74.53 \\
 & AIME 2024 & $18.33$ & 20.00 & 10.00 & 13.33 \\
 & AIME 2025 & $13.33$ & 6.67 & 10.00 & 6.67 \\
 & OMEGA & $7.46$ & 19.55 & 17.87 & 18.14 \\
 & BigBenchHard & $51.88$ & 62.09 & 60.64 & 74.63 \\
 & ZebraLogic & $18.70$ & 30.10 & 26.80 & 25.20 \\
 & AGIEval English & $62.42$ & 72.54 & 73.49 & 73.27 \\
 & HumanEval+ & $34.15$ & 82.32 & 77.44 & 73.78 \\
 & MBPP+ & $33.20$ & 61.11 & 63.49 & 61.11 \\
 & IFEval & $31.79$ & 86.32 & 86.14 & 83.92 \\
 & IFBench & $16.17$ & 31.33 & 31.33 & 28.00 \\
 & MMLU & $46.26$ & 78.75 & 79.93 & 79.50 \\
 & PopQA & $5.54$ & 22.06 & 28.77 & 28.67 \\
 & GPQA Main & $19.42$ & 43.97 & 44.42 & 42.63 \\
 & AlpacaEval LC & $2.29$ & 45.64 & 52.65 & 34.97 \\
 & LiveCodeBench v3 & $22.96$ & 36.60 & 33.50 & 33.66 \\
\multirow{-17}{*}{Test} & \tablehead{Average} & 27.17 & \textbf{48.37} & \underline{48.18} & 47.00 \\
\bottomrule
\end{tabularx}
\end{table}

\begin{figure}[!tp]
\centering
\captionsetup{skip=3pt}
\captionsetup[subfigure]{skip=1pt,justification=centering,textfont=bf,labelfont+=bf}
\includegraphics[width=.56\linewidth]{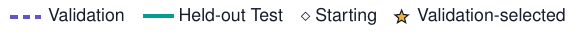}\par
\begin{subfigure}[b]{.48\linewidth}
\centering
\includegraphics[width=\linewidth]{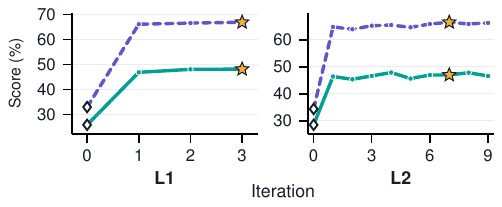}
\caption{L1 and L2 across iterations.}
\label{fig:general-by-iteration}
\end{subfigure}\hfill
\begin{subfigure}[b]{.50\linewidth}
\centering
\includegraphics[width=\linewidth]{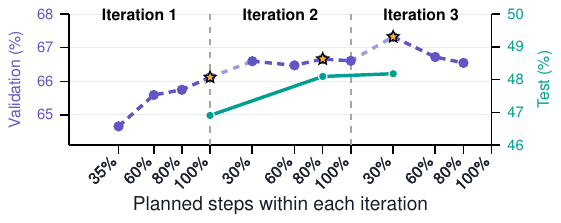}
\caption{Mid-training validation within L1 iterations.}
\label{fig:general-within-iteration}
\end{subfigure}
\caption{\captionlead{Large-scale instruction tuning and adaptive training control.} Panel (a) shows validation and held-out test performance across iterations of Zevo-L1 and Zevo-L2. Panel (b) shows intermediate validation measurements within the three L1 training iterations. Diamonds denote starting-model measurements, and stars indicate validation-selected checkpoints. Two independent evaluations of the retained L1 checkpoint on the same validation suite yielded slightly different scores.}
\label{fig:long-horizon-validation}
\end{figure}

Figure~\ref{fig:general-by-iteration} illustrates the development trajectories of the two runs. Although the initial training experiments produce substantial improvements, subsequent iterations allow Zevo to further refine its training strategies. At L1, Zevo adjusts the sampling composition and training configurations within the prescribed Dolci-Instruct-SFT corpus. At L2, it explores alternative data mixtures and incorporates verified responses generated by the target model. These trajectories illustrate how Zevo can pursue different improvement strategies under distinct autonomy levels while sustaining full-parameter training of a large language model.

\paragraph{Adaptive training control.}
Individual training experiments at the 32B scale can extend over several days. Iteration 1 of the L1 run, for example, takes 124 hours of training. Obtaining feedback only after completing an entire iteration can therefore delay the identification of performance regressions and consume computational resources on training that may no longer be beneficial.

As illustrated in Figure~\ref{fig:general-within-iteration}, Zevo performs 11 intermediate validation checks across the three L1 training iterations. During Iteration 3, which initially contains 907 planned optimization steps, validation performance peaks at 67.33\% at step 273 before declining to 66.72\% and 66.55\% at steps 544 and 726, respectively. Based on these observations, Zevo terminates training at step 726 and retains the checkpoint produced at step 273. This decision avoids the remaining 181 optimization steps, corresponding to approximately 20\% of the planned training for that iteration.

\FloatBarrier

These results illustrate how Zevo uses experimental feedback at two temporal scales. Across iterations, it revises training strategies based on previous outcomes. Within individual iterations, it uses intermediate validation to adapt training execution and checkpoint selection. This capability is particularly relevant to large-scale model development, where a single experimental decision may involve substantial computational resources.

\subsubsection{Domain-Specific Model Improvement}
\label{sec:results}
\label{subsec:domain-tasks}
Domain-specific model development allows us to investigate autonomous improvement under a broader range of delegated decisions. We evaluate all four autonomy levels in math, medicine, and law, progressively allowing Zevo to explore alternative training data, training methods, and starting models.

\paragraph{Model improvement across autonomy levels.}
As shown in Table~\ref{tab:domain-results}, the validation-selected models at all four autonomy levels outperform their corresponding human-trained references in mean held-out accuracy across the three domains. Even at L1, where the starting model, training data source, and training method are prescribed, Zevo achieves 54.46\% in math, 68.25\% in medicine, and 52.41\% in law, compared with 49.88\%, 65.19\%, and 48.63\% for the corresponding human-trained references. These results demonstrate that autonomous decisions concerning training implementation, sampling, and optimization configurations can provide meaningful improvements even within a restricted experimental search space.

\begin{table}[!t]
\caption{\captionlead{Performance of Zevo on domain-specific model improvement.} We compare validation-selected checkpoints across four autonomy levels in math, medicine, and law. Starting denotes the corresponding starting model, while Human denotes the human-trained reference for each domain. Starting scores are averaged across runs that use the same starting model. At L4, Zevo can select an alternative starting model, whose baseline performance is reported separately. Aggregate scores assign equal weight to each evaluation configuration. In each Average row, the highest score is bold and the second highest is underlined.}
\label{tab:main}
\label{tab:domain-results}
\label{tab:validation-results}
\centering\papertablestyle
\setlength{\tabcolsep}{3pt}
\newcommand{\resultsdomain}[1]{%
  \rowcolor{zesearchLink!9}[0pt][0pt]%
  \multicolumn{9}{@{}l@{}}{\rule[-3pt]{0pt}{13pt}{\color{black}\sffamily\bfseries\upshape\fontsize{10}{12}\selectfont #1}} \\
}
\newcommand{\domainscorecolumns}[1]{%
\tablehead{Split} & \tablehead{Benchmark} & \tablehead{Starting} & \tablehead{Human} & \tablehead{#1-L1} & \tablehead{#1-L2} & \tablehead{#1-L3} & \tablehead{Starting} & \tablehead{#1-L4} \\
  \midrule
}
\begin{tabularx}{\textwidth}{lc>{\hsize=.95\hsize\linewidth=\hsize\centering\arraybackslash}X>{\hsize=1.3\hsize\linewidth=\hsize\centering\arraybackslash}X*{5}{>{\hsize=.95\hsize\linewidth=\hsize\centering\arraybackslash}X}}
\toprule
\resultsdomain{Math}
\multicolumn{2}{l}{} & \multicolumn{5}{c}{\footnotesize\textit{Qwen2.5-Math-7B}} &
\multicolumn{2}{c}{\makebox[0pt]{\footnotesize\textit{Qwen2.5-Math-7B-Instruct}\textsuperscript{*}}} \\
\cmidrule(lr){3-7}\cmidrule(l){8-9}
\domainscorecolumns{Zevo}
 & Omni-MATH & $19.72$ & 24.09 & 26.84 & 25.69 & 23.50 & 23.19 & 23.94 \\
 & MATH & $78.76$ & 84.63 & 87.35 & 87.77 & 86.86 & 88.82 & 88.89 \\
\multirow{-3}{*}{Val.} & \tablehead{Average} & 49.24 & 54.36 & \textbf{57.10} & \underline{56.73} & 55.18 & 56.00 & 56.41 \\
\cmidrule(lr){2-9}
\addlinespace[2pt]
 & GSM8K & $55.38$ & 86.88 & 91.43 & 92.34 & 91.36 & 95.15 & 95.98 \\
 & MATH500 & $65.00$ & 72.80 & 78.80 & 77.60 & 75.60 & 80.40 & 80.20 \\
 & Minerva Math & $17.10$ & 27.94 & 33.82 & 31.99 & 32.72 & 31.62 & 33.46 \\
 & OlympiadBench & $25.78$ & 37.19 & 42.96 & 45.63 & 40.74 & 38.22 & 41.33 \\
 & AIME24-26 & $0.56$ & 14.44 & 22.22 & 12.22 & 11.11 & 12.22 & 12.22 \\
 & AMC23 & $22.50$ & 60.00 & 57.50 & 70.00 & 55.00 & 55.00 & 57.50 \\
\multirow{-7}{*}{Test} & \tablehead{Average} & 31.05 & 49.88 & \underline{54.46} & \textbf{54.96} & 51.09 & 52.10 & 53.45 \\
\midrule
\resultsdomain{Medicine}
\multicolumn{2}{l}{} & \multicolumn{5}{c}{\footnotesize\textit{Qwen2.5-7B}} &
\multicolumn{2}{c}{\footnotesize\textit{Qwen2.5-7B-Instruct}\textsuperscript{*}} \\
\cmidrule(lr){3-7}\cmidrule(l){8-9}
\domainscorecolumns{Zevo}
 & CareQA & $34.90$ & 68.36 & 71.22 & 71.48 & 73.47 & 71.63 & 73.70 \\
 & MedExQA & $60.21$ & 73.62 & 73.72 & 72.87 & 75.43 & 75.64 & 76.38 \\
 & MedXpertQA-Text & $7.95$ & 12.21 & 12.99 & 14.67 & 18.29 & 12.58 & 13.07 \\
 & HEAD-QA-en & $38.18$ & 71.59 & 73.71 & 72.73 & 75.30 & 75.08 & 77.12 \\
\multirow{-5}{*}{Val.} & \tablehead{Average} & 35.31 & 56.44 & 57.91 & 57.94 & \textbf{60.62} & 58.73 & \underline{60.07} \\
\cmidrule(lr){2-9}
\addlinespace[2pt]
 & MedQA-US & $51.49$ & 61.74 & 64.26 & 67.09 & 65.91 & 62.92 & 64.02 \\
 & MedMCQA & $51.52$ & 58.59 & 59.02 & 56.79 & 58.90 & 55.97 & 59.16 \\
 & PubMedQA & $70.10$ & 66.40 & 74.00 & 72.20 & 76.00 & 75.00 & 74.80 \\
 & MMLU-Med & $60.54$ & 74.04 & 75.73 & 76.38 & 77.04 & 77.79 & 79.10 \\
\multirow{-5}{*}{Test} & \tablehead{Average} & 58.41 & 65.19 & 68.25 & 68.11 & \textbf{69.46} & 67.92 & \underline{69.27} \\
\midrule
\resultsdomain{Law}
\multicolumn{2}{l}{} & \multicolumn{5}{c}{\footnotesize\textit{Llama-3.1-8B-Instruct}} &
\multicolumn{2}{c}{\footnotesize\textit{Qwen3-8B}\textsuperscript{*}} \\
\cmidrule(lr){3-7}\cmidrule(l){8-9}
\domainscorecolumns{Zevo}
 & MMLU-Law & $54.31$ & 53.53 & 56.47 & 58.24 & 50.00 & 51.18 & 54.71 \\
 & MMLU-Pro-Law & $30.97$ & 27.87 & 34.97 & 31.15 & 25.14 & 35.52 & 39.89 \\
 & CaseHOLD & $61.85$ & 58.25 & 60.96 & 87.84 & 82.43 & 65.99 & 76.20 \\
\multirow{-4}{*}{Val.} & \tablehead{Average} & 49.04 & 46.55 & 50.80 & \textbf{59.08} & 52.52 & 50.90 & \underline{56.93} \\
\cmidrule(lr){2-9}
\addlinespace[2pt]
 & MMLU-Law & $61.09$ & 57.21 & 60.74 & 61.35 & 58.90 & 61.35 & 66.56 \\
 & MMLU-Pro-Law & $31.67$ & 31.37 & 36.24 & 31.50 & 32.14 & 35.21 & 39.82 \\
 & CaseHOLD & $61.05$ & 57.33 & 60.24 & 87.93 & 82.96 & 65.03 & 75.48 \\
\multirow{-4}{*}{Test} & \tablehead{Average} & 51.27 & 48.63 & 52.41 & \underline{60.26} & 58.00 & 53.86 & \textbf{60.62} \\
\bottomrule
\end{tabularx}
\par\vspace{3pt}{\raggedright\footnotesize\textsuperscript{*}At L4, Zevo selects its own starting model, which can differ from the user-specified starting model shared by L1--L3.\par}
\end{table}

Higher autonomy levels enable Zevo to explore a broader range of improvement strategies. The strongest held-out results are achieved at L2 for math (54.96\%), L3 for medicine (69.46\%), and L4 for law (60.62\%). However, performance does not improve monotonically with increasing autonomy. Broader decision spaces introduce additional improvement opportunities but also increase the complexity of experimental exploration.

\begin{figure}[!tp]
\centering
\includegraphics[width=.56\linewidth]{figures/evolution_general_legend.pdf}\par
\includegraphics[width=\linewidth]{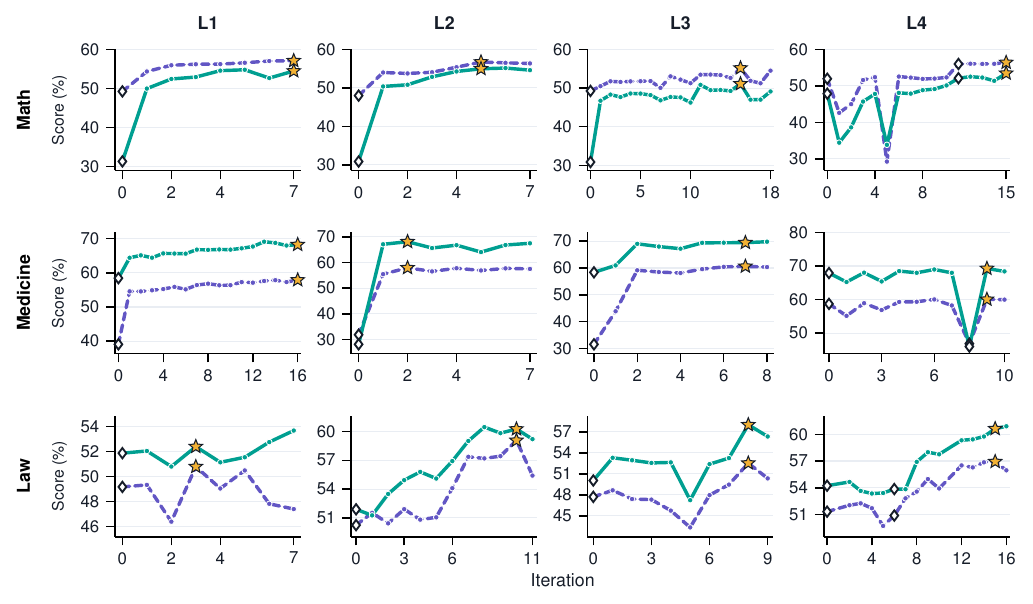}
\caption{\captionlead{Model improvement trajectories across domains and autonomy levels.} Rows correspond to math, medicine, and law, while columns correspond to autonomy levels L1 through L4. Curves show validation and held-out test performance across successive iterations. Diamonds denote starting-model measurements, including newly selected starting models, and stars indicate validation-selected checkpoints. Iteration indices follow the original run records and may include baseline evaluations or iterations without an evaluated trained checkpoint. Axis ranges vary across runs.}
\label{fig:evolution-domains}
\label{fig:math-evolution-journal}
\end{figure}

\paragraph{Development trajectories.}
Figure~\ref{fig:evolution-domains} illustrates how model performance evolves throughout the 12 domain-specific runs. Although many runs achieve substantial gains during their initial training experiments, subsequent trajectories exhibit different patterns of improvement, regression, and recovery. Some runs progressively refine successful training strategies, while others explore alternative supervision sources, optimization objectives, or model lineages before identifying stronger candidates.

For example, in math L1, Zevo retains the prescribed data source and GRPO objective while refining problem sampling and optimization configurations, increasing mean held-out accuracy from 49.94\% after Iteration 1 to 54.46\% at the validation-selected checkpoint from Iteration 7. In contrast, math L4 explores different training objectives and eventually selects a starting model specialized for math. Its held-out accuracy increases from 52.10\% before training to 53.45\% after autonomous improvement. These trajectories illustrate different forms of experimental refinement under distinct autonomy levels. The corresponding training decisions are examined in greater detail in Section~\ref{subsec:agent-trajectories}.

\begin{figure}[!tp]
\centering
\includegraphics[width=\linewidth]{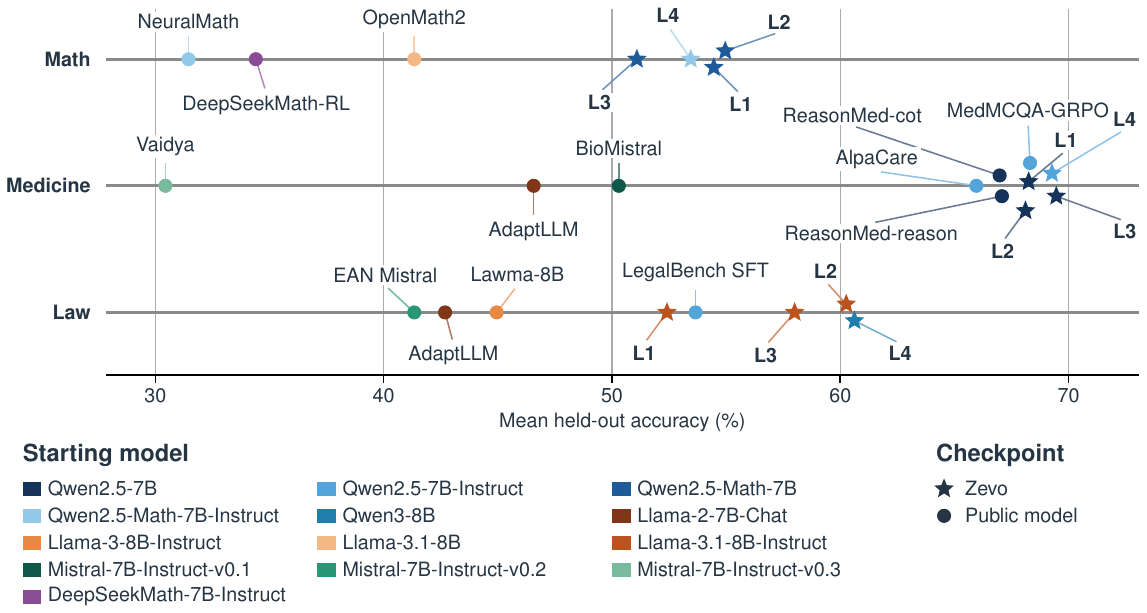}
\caption{\captionlead{Comparison with publicly available domain-specific models.} Each point represents mean held-out accuracy across equally weighted evaluation configurations within the corresponding domain. Stars denote models developed by Zevo, circles denote public model checkpoints, and colors indicate their starting models. Benchmark-level results are provided in Appendix~\ref{app:public-domain-checkpoints}.}
\label{fig:public-domain-checkpoints}
\end{figure}

\paragraph{Comparison with public domain-specific models.}
Beyond the human-trained references in Table~\ref{tab:domain-results}, we compare Zevo with 14 publicly available domain-specific model checkpoints using the same held-out evaluation populations within each domain. Figure~\ref{fig:public-domain-checkpoints} summarizes the aggregate results, with individual benchmark scores provided in Appendix~\ref{app:public-domain-checkpoints}.

In math, all four Zevo models outperform the three additional public checkpoints, achieving mean held-out accuracies between 51.09\% and 54.96\%, compared with 41.34\% for the strongest additional model, OpenMath2. In law, Zevo-L2, Zevo-L3, and Zevo-L4 achieve accuracies between 58.00\% and 60.62\%, exceeding the strongest additional legal model, LegalBench SFT, which achieves 53.66\%. The medicine comparison provides a complementary comparison among models sharing the same starting model. Starting from Qwen2.5-7B, Zevo L1 through L3 achieve accuracies between 68.11\% and 69.46\%, exceeding ReasonMed-cot and ReasonMed-reason, which achieve 66.98\% and 67.08\%, respectively.

These comparisons provide additional evidence that autonomously developed models can be competitive with established domain-specific models. Since the compared checkpoints may differ in their starting models, training resources, and development procedures, the results characterize the performance of the resulting models rather than the relative efficiency of their training approaches.

\subsubsection{Gains from Iterative Experimentation}
\label{subsec:continued-evolution}
Improvement over a starting model alone does not establish the value of sustained autonomous experimentation, since a single successful training experiment may already produce substantial gains. We therefore examine the additional improvements achieved beyond Iteration 1 using the performance difference defined in Section~\ref{subsec:improvement-measurement}.

\begin{figure}[!t]
\centering
\includegraphics[width=\textwidth]{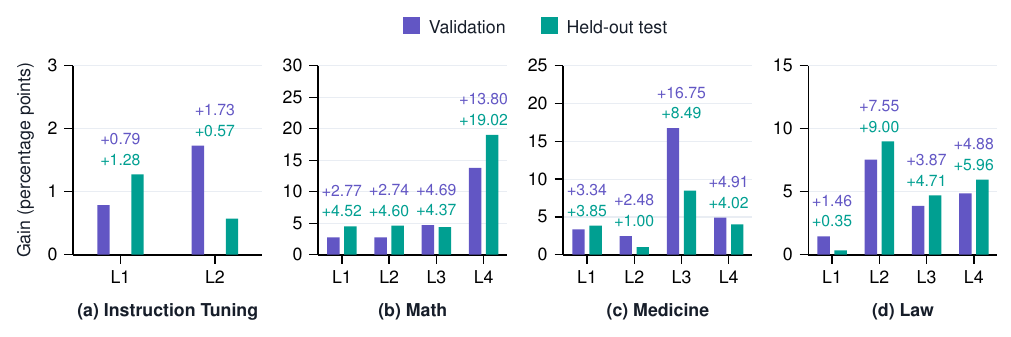}
\caption{\captionlead{Additional model improvements beyond Iteration 1.} Bars show the differences in aggregate validation and held-out test scores in percentage points between the validation-selected checkpoint and the first trained checkpoint from the same run. Results are grouped by development setting and autonomy level. For runs involving starting-model changes, the observed gains may reflect both model selection and subsequent training.}
\label{fig:post-first-round-gains}
\end{figure}

As shown in Figure~\ref{fig:post-first-round-gains}, the validation-selected checkpoint in every run outperforms the first trained checkpoint from that run on both validation and held-out test suites. Averaged equally across all 14 runs, subsequent experimentation yields additional improvements of 5.12 percentage points on validation and 5.12 percentage points on held-out tests.

Several runs continue to improve well beyond their initial training experiments. In medicine L3, law L2, and math L3, Zevo selects checkpoints from iterations 7, 10, and 15, respectively. These checkpoints outperform their corresponding first trained checkpoints on held-out tests by 8.49, 9.00, and 4.37 percentage points, respectively. At L4, additional improvements may also reflect the exploration and selection of alternative starting models.

These results provide evidence that continued experimentation can yield additional model improvements beyond the initial training strategy. Importantly, these gains extend to held-out evaluation populations that are not used to guide experimental decisions.

\subsection{Computational Cost and Resource Usage}
\label{sec:execution-cost}
Autonomous model development incurs computational costs beyond those associated with individual training experiments. In addition to training and inference workloads, Zevo consumes resources for experimental planning, data preparation, program implementation, execution monitoring, and failure recovery. We analyze the overall resource requirements of sustained experimentation, their distribution across development stages, and their relationship with model improvement.

\paragraph{Overall computational requirements.}
Table~\ref{tab:execution-cost} summarizes resource usage and estimated costs across all 14 runs. Zevo completes 139 training iterations using approximately 3,224 GPU-hours and 9.78 billion agent tokens. The estimated total cost is \$32,509.76, of which GPU computation accounts for 66.7\% (\$21,696.34) and agent calls account for 33.3\% (\$10,813.42). GPU costs are estimated using cloud rates for the corresponding GPU types, while agent costs are obtained from the recorded model calls. A detailed breakdown of agent token consumption is provided in Appendix~\ref{app:agent-tokens}.

\begin{table}[!t]
\caption{\captionlead{Computational resource usage and estimated costs across 14 Zevo runs.} We report completed training iterations, GPU-hours, agent token consumption, GPU types, and associated costs. Each iteration counts a trained checkpoint with an evaluation result. Starting-model baseline evaluations are excluded throughout the run. GPU-hours aggregate GPU counts multiplied by their allocation durations. GPU costs are estimated using \href{https://www.runpod.io/pricing}{cloud rates} of \$5.29 per H200 GPU-hour and \$7.99 per B200 GPU-hour. Agent token consumption includes cached input tokens without double counting.}
\label{tab:execution-cost}
\centering\papertablestyle
\begin{tabularx}{\textwidth}{@{}>{\hsize=1.2\hsize\linewidth=\hsize\raggedright\arraybackslash}X>{\hsize=0.75\hsize\linewidth=\hsize\centering\arraybackslash}X>{\hsize=1.1\hsize\linewidth=\hsize\centering\arraybackslash}X>{\hsize=1\hsize\linewidth=\hsize\centering\arraybackslash}X>{\hsize=1.15\hsize\linewidth=\hsize\centering\arraybackslash}X>{\hsize=0.8\hsize\linewidth=\hsize\centering\arraybackslash}X>{\hsize=1\hsize\linewidth=\hsize\centering\arraybackslash}X>{\hsize=1\hsize\linewidth=\hsize\centering\arraybackslash}X>{\hsize=1\hsize\linewidth=\hsize\centering\arraybackslash}X@{}}
\toprule
 & & & & & & \multicolumn{3}{c}{\tablehead{Cost (\$)}} \\
\cmidrule(lr){7-9}
\tablehead{Domain} & \tablehead{Level} & \tablehead{Iterations} & \shortstack{\tablehead{GPU time}\\\tablehead{(GPU-h)}} & \tablehead{Tokens (M)} & \tablehead{GPU} & \tablehead{Agent} & \tablehead{GPU} & \tablehead{Total} \\
\midrule
\multirow{2}{*}{\shortstack[l]{\tablehead{Instruction}\\\tablehead{Tuning}}} & L1 & 3 & 949.39 & 589.06 & B200 & 673.77 & 7585.61 & 8259.38 \\
 & L2 & 9 & 770.02 & 1319.03 & B200 & 1376.97 & 6152.45 & 7529.42 \\
\midrule
\multirow{4}{*}{\tablehead{Math}} & L1 & 7 & 184.74 & 408.15 & H200 & 459.20 & 977.28 & 1436.48 \\
 & L2 & 7 & 314.29 & 235.04 & H200 & 306.05 & 1662.58 & 1968.63 \\
 & L3 & 18 & 387.80 & 1418.15 & H200 & 1507.34 & 2051.44 & 3558.78 \\
 & L4 & 14 & 159.31 & 1147.87 & H200 & 1234.68 & 842.75 & 2077.43 \\
\midrule
\multirow{4}{*}{\tablehead{Medicine}} & L1 & 16 & 132.20 & 717.71 & H200 & 823.12 & 699.32 & 1522.45 \\
 & L2 & 7 & 44.50 & 467.01 & H200 & 515.16 & 235.39 & 750.55 \\
 & L3 & 8 & 83.74 & 496.31 & H200 & 553.05 & 442.98 & 996.04 \\
 & L4 & 9 & 37.87 & 627.63 & H200 & 701.19 & 200.31 & 901.50 \\
\midrule
\multirow{4}{*}{\tablehead{Law}} & L1 & 7 & 12.03 & 355.33 & H200 & 428.88 & 63.62 & 492.50 \\
 & L2 & 11 & 24.64 & 449.85 & H200 & 541.85 & 130.37 & 672.22 \\
 & L3 & 9 & 27.66 & 572.57 & H200 & 644.52 & 146.30 & 790.83 \\
 & L4 & 14 & 95.64 & 980.35 & H200 & 1047.64 & 505.93 & 1553.57 \\
\midrule
\tablehead{Total} & \textbf{\textendash{}} & \textbf{139} & \textbf{3,224} & \textbf{9784.07} & \textbf{\textendash{}} & \textbf{10813.42} & \textbf{21696.34} & \textbf{32509.76} \\
\tablehead{Average} & \textbf{\textendash{}} & \textbf{9.93} & \textbf{230.27} & \textbf{698.86} & \textbf{\textendash{}} & \textbf{772.39} & \textbf{1549.74} & \textbf{2322.13} \\
\bottomrule
\end{tabularx}
\end{table}

The relative contributions of GPU computation and agent-model usage vary substantially across development settings. The two 32B instruction tuning runs account for 48.6\% of the total estimated cost, reflecting the computational requirements of large-scale full-parameter training. In contrast, agent costs exceed estimated GPU costs in all four law runs (L1--L4). These differences highlight that reducing the cost of autonomous model development requires considering both target-model computation and agent-model usage.

\begin{figure}[!htbp]
\centering
\includegraphics[width=\textwidth]{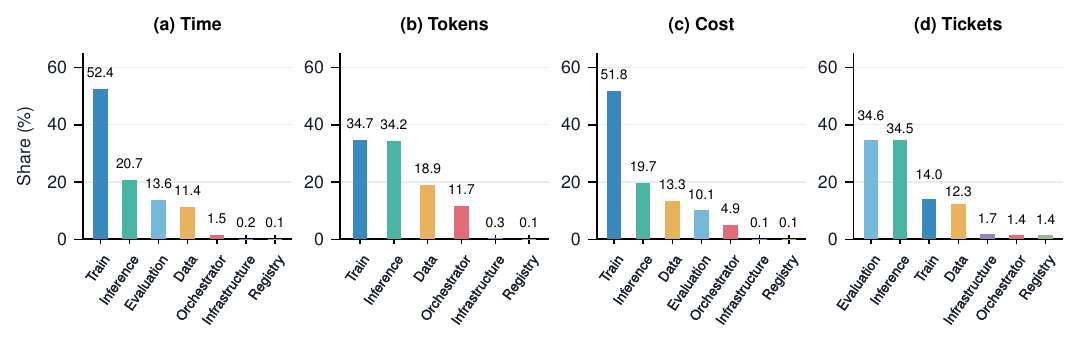}
\caption{\captionlead{Resource distribution across model development stages.} Panels (a) through (d) show the proportions of elapsed time, agent token consumption, estimated cost, and tickets attributed to each execution stage across all 14 runs. Elapsed time includes scheduling and external workload waiting, with overlapping intervals distributed equally among concurrent stages.}
\label{fig:resource-distribution}
\label{fig:stage-execution-analysis}
\end{figure}

\paragraph{Resource distribution across development stages.}
Figure~\ref{fig:resource-distribution} decomposes resource usage according to execution stage. Across the 14 runs, the combined elapsed time is 1,388.89 hours, including computational workloads, scheduling delays, and waiting for external jobs. Training accounts for the largest proportion of elapsed time (52.4\%), followed by inference (20.7\%). These two stages also account for approximately 69.0\% of total agent token consumption, using 3.40 billion and 3.35 billion tokens, respectively.

The distribution of tickets differs from that of computational resources. Evaluation and inference account for the largest proportions of tickets, while training dominates elapsed time and estimated cost. This distinction reflects the heterogeneous execution characteristics of model development stages and motivates the separation between agent activity and computational workloads implemented by Zevo's persistent execution engine.

\begin{figure}[!t]
\centering
\includegraphics[width=\textwidth]{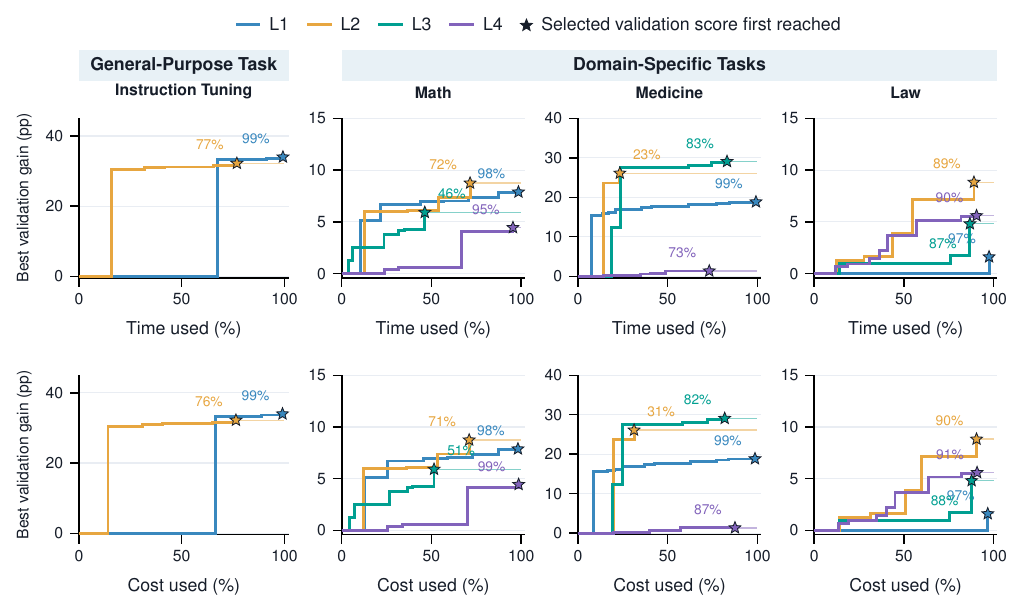}
\caption{\captionlead{Validation improvement relative to time and cost.} Curves show the best observed validation gain over the starting-model baseline as a function of elapsed time (top) and cumulative estimated cost (bottom). Time and cost are normalized by the corresponding run totals. Stars indicate when the validation score of the selected checkpoint is first reached, and the associated percentages indicate the proportion of resources consumed at that point.}
\label{fig:performance-budget}
\end{figure}

\paragraph{Exploration and autonomous stopping.}
\label{subsec:performance-budget}
Figure~\ref{fig:performance-budget} illustrates how validation improvements emerge as computational time and costs accumulate. Averaged equally across the 14 runs, Zevo first reaches the validation score of the ultimately selected checkpoint after consuming 80.7\% of total elapsed time and 82.8\% of total estimated cost. In 10 of the 14 runs, Zevo completes one to five additional training iterations after first reaching the selected validation score. The remaining resources are associated with further experimental exploration, held-out evaluation, and run finalization.

For example, in the Zevo-L2 instruction-tuning run, Iteration 7 produces the strongest validation checkpoint after 76.9\% of total elapsed time and 76.4\% of total cost. Zevo subsequently conducts two additional training iterations, neither of which exceeds the validation score of Iteration 7. The orchestrator then terminates the run and retains the earlier checkpoint.

This behavior illustrates the relationship between autonomous exploration and stopping. Rather than terminating immediately after identifying a strong candidate, Zevo can investigate additional improvement opportunities before concluding experimentation. Although such exploration may consume resources without producing a stronger final model, it allows the system to evaluate alternative strategies while preserving the best checkpoint identified during the run.

\subsection{Analysis of Autonomous Training Decisions}
\label{subsec:agent-trajectories}
\label{subsec:agent-decisions-memory}
The preceding results demonstrate that Zevo can improve language models through successive experiments across diverse development settings. To understand how these improvements emerge, we analyze the experimental decisions recorded throughout the 139 completed training iterations. Our analysis examines the types and outcomes of training decisions, the selection and construction of training data, the training approaches adopted under different autonomy levels, and representative cases in which previous experimental outcomes inform subsequent strategies.

\subsubsection{Types and Outcomes of Training Decisions}
\label{subsec:iteration-changes}
\begin{figure}[!t]
\centering
\includegraphics[width=\linewidth]{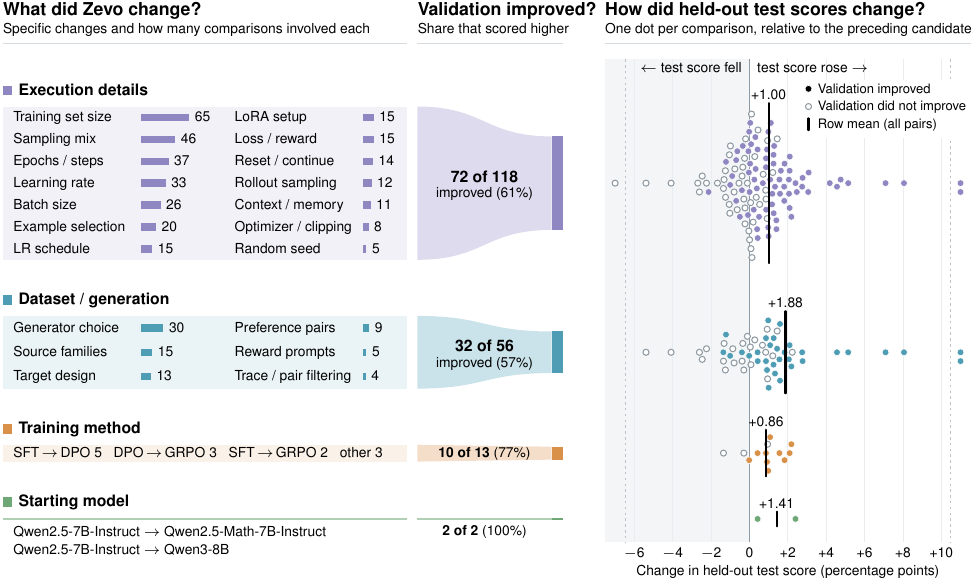}
\caption{\captionlead{Autonomous training decisions and associated performance changes.} Across 125 comparisons between consecutive trained candidates, the left panel summarizes the types and frequencies of experimental decisions, the middle panel shows the proportion of comparisons yielding higher validation scores, and the right panel shows changes in held-out test performance. Filled and outlined points indicate comparisons with and without validation improvement, respectively. Black lines denote mean held-out test changes within each decision category. A comparison may involve multiple decision categories. Values outside the displayed range are annotated at the corresponding plot boundaries.}
\label{fig:iteration-decision-outcomes}
\end{figure}

We characterize Zevo's experimental decisions according to the four decision categories introduced in Section~\ref{subsec:autonomy-levels}. By comparing consecutive trained candidates within each run, we obtain 125 comparisons across the 139 completed training iterations. Figure~\ref{fig:iteration-decision-outcomes} summarizes the observed changes, their frequencies, and the corresponding variations in validation and held-out test performance.

Adjustments to execution details represent the most frequent form of experimental refinement. Common changes include training set size, sampling composition, training duration, and learning rate. Training set size changes by at least 1\% in 65 comparisons, the sampling composition changes in 46, and the learning rate changes in 33. Across 118 comparisons involving changes to execution details, 72 (61.0\%) achieve higher validation scores than the preceding trained candidate. Among these validation-improving comparisons, the mean validation and held-out test gains are 2.50 and 2.19 percentage points, respectively. Considering all 118 comparisons, the average held-out gain is 1.00 percentage point.

At higher autonomy levels, Zevo additionally explores changes to data sources, supervision construction, training methods, and starting models. Among the 56 comparisons involving dataset or generation decisions, 32 (57.1\%) improve validation performance, with an average held-out gain of 1.88 percentage points across all 56 comparisons. Training method changes improve validation performance in 10 of 13 comparisons, while both recorded starting-model switches improve validation performance. Across all comparisons in these two categories, the corresponding average held-out gains are 0.86 and 1.41 percentage points.

In 62 of the 65 comparisons involving a change in training set size, at least one other setting also changed. The reported gains in these comparisons reflect the combined changes.

\subsubsection{Training Data Selection and Construction}
\label{subsec:training-data-selection}
Training data provides one of the principal mechanisms through which Zevo adapts its model improvement strategies. Depending on the permitted autonomy level and previous experimental outcomes, Zevo can refine sampling within prescribed data sources, acquire additional datasets, or construct new supervision using model-generated content.

\begin{figure}[!t]
\centering
\includegraphics[width=\textwidth]{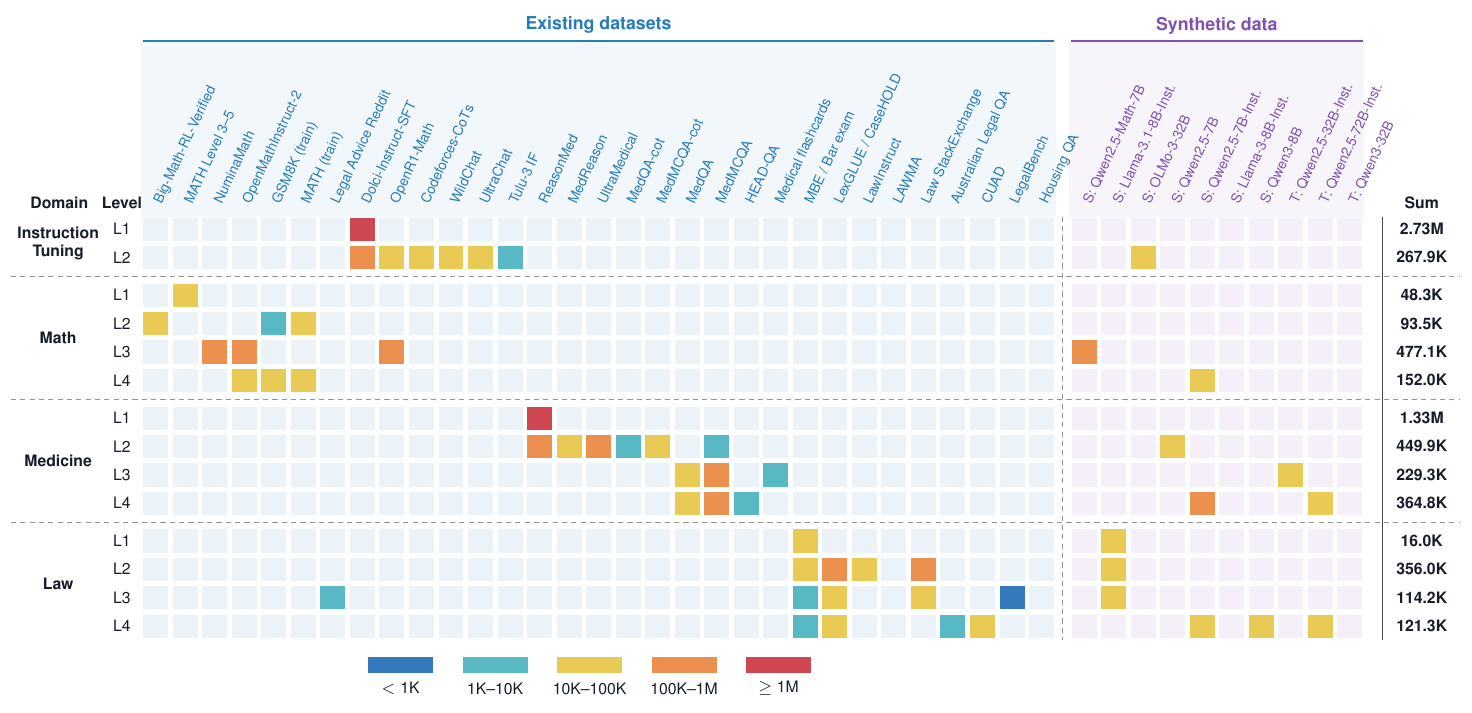}
\caption{\captionlead{Training data sources and volume across development settings and autonomy levels.} Each row represents one Zevo run. Blue column labels denote existing datasets supplying training questions, while purple labels identify models used to generate synthetic training content. S denotes generation by the target model, and T denotes generation by an external teacher model. Cell colors indicate training data volume. The rightmost column reports the cumulative number of training input rows across iterations, counting repeated use of the same example in different iterations separately.}
\label{fig:agent-data-methods}
\end{figure}

\paragraph{Data selection and supervision construction.}
Figure~\ref{fig:agent-data-methods} summarizes the existing datasets and synthetic supervision used across the evaluated runs. In 32B instruction tuning, L1 operates within the prescribed Dolci-Instruct-SFT corpus, while L2 incorporates mathematical reasoning problems from OpenR1-Math, coding examples from Codeforces-CoTs, and conversational data from UltraChat and WildChat. The math L2 run primarily draws on Big-Math-RL-Verified, supplemented with problems from the GSM8K and MATH training sets. These examples illustrate how Zevo combines data sources according to the development objective and identified capability requirements.

Zevo also constructs training supervision using both the target model and external teacher models. In math L3, it uses solutions generated by Qwen2.5-Math-7B itself to construct training examples. The medicine L4 run uses both self-generated responses and responses from an external teacher, Qwen2.5-72B-Instruct. In law L4, Zevo additionally explores synthetic question generation. Of the 14,000 training examples used in Iteration 8, 6,300 are model-generated legal examination questions. In Iteration 10, Zevo uses Qwen2.5-72B-Instruct to generate questions, answer choices, and intended answers, retaining questions only when a majority of three independent answer-generation attempts agree with the intended answer.

After applying the overlap check described in Section~\ref{subsec:evaluation-integrity}, we audited the training data from all ten L2--L4 runs for semantic matches with evaluation examples. On average, only 0.3978\% of evaluation examples per run had a potential match (Appendix~\ref{app:semantic-overlap-audit}, Table~\ref{tab:semantic-overlap-audit}). The audit found no evidence of systematic training-data contamination.

\paragraph{Adaptive training data volume.}
Training data volume varies substantially across development settings and successive iterations. Among the 139 completed training iterations, 82 (59.0\%) use between 10,000 and fewer than 100,000 examples, while 43 use fewer than 10,000 examples and 14 use at least 100,000 examples.

Rather than consistently increasing training data volume, Zevo adapts it according to previous experimental outcomes. In the Zevo-L1 instruction-tuning run, the training corpus decreases from approximately 2.15 million examples in Iteration 1 to 400,000 in Iteration 2 and 181,000 in Iteration 3 as Zevo refines the sampling composition. In contrast, law L2 initially operates on 8,000 examples before expanding the training corpus to 24,000 in Iteration 6 and approximately 76,000 in Iteration 8.

These contrasting trajectories illustrate that autonomous data decisions involve more than increasing training volume. Zevo explores different combinations of data coverage, supervision construction, sampling composition, and training intensity according to the development objective and previous evaluation results.

\subsubsection{Training Approaches Across Autonomy Levels}
\label{subsec:methods-by-level}
\begin{figure}[!t]
\centering
\includegraphics[width=\textwidth]{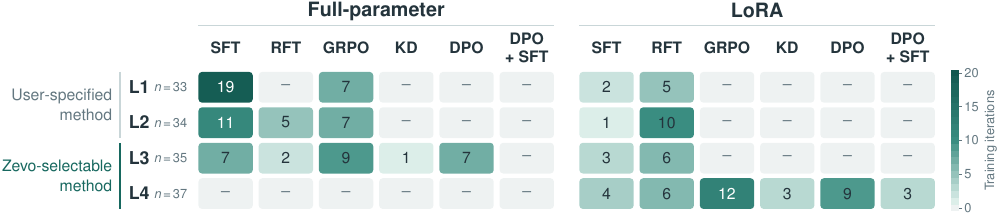}
\caption{\captionlead{Training approaches across autonomy levels.} The two panels group completed training iterations by parameter update strategy (full-parameter or LoRA). Each iteration is counted once under its primary training approach. At L1 and L2, the training method is prescribed by the user, while Zevo can adapt supervision and execution details within the permitted decision space. At L3 and L4, Zevo can additionally select the training method. RFT uses verified responses generated by the target model, while KD uses responses generated by external teacher models. Both approaches can employ an SFT objective.}
\label{fig:agent-decision-landscape}
\end{figure}

Figure~\ref{fig:agent-decision-landscape} groups the 139 completed training iterations by parameter update strategy: 75 used full-parameter updates and 64 used LoRA. Within each group, we classify iterations by their primary training approach. For supervised fine-tuning, we distinguish rejection-sampling fine-tuning (RFT) using verified responses from the target model and knowledge distillation (KD) using responses from an external teacher. The remaining supervised fine-tuning iterations appear in the SFT column.

At L1 and L2, the training method is prescribed by the user. Nevertheless, the realized training approaches may differ through changes in supervision construction, data processing, and execution details permitted by the selected autonomy level. Full-parameter SFT is the most frequent approach at L1, accounting for 19 of 33 training iterations. At L2, where Zevo can additionally select and construct training data, RFT becomes the most frequent approach, accounting for 15 of 34 training iterations. RFT retains the prescribed supervised learning objective while using verified responses generated by the target model as training supervision.

At L3 and L4, Zevo can additionally select the training method. KD and DPO first appear at L3, while L4 introduces a further combination of DPO and SFT. All 37 L4 iterations use LoRA. GRPO and DPO are the most frequent approaches at this level, accounting for 12 and nine iterations, respectively. Three additional iterations combine DPO with supervised fine-tuning.

Across both parameter update strategies, the SFT, GRPO, and RFT columns account for 47, 35, and 34 iterations, respectively (83.5\% of all training iterations). Of the 35 GRPO iterations, 23 use full-parameter updates and 12 use LoRA. The broader range of approaches observed at higher autonomy levels illustrates how Zevo can explore different forms of learning signals, including supervised demonstrations, verified self-generated responses, preference comparisons, and outcome-based rewards.

\subsubsection{Training Decision Case Studies}
\label{subsec:iteration-cases}
\label{subsec:math-iterations}
\begin{figure}[!htbp]
\centering
\newsavebox{\casetracebox}
\sbox{\casetracebox}{\includegraphics[width=\linewidth]{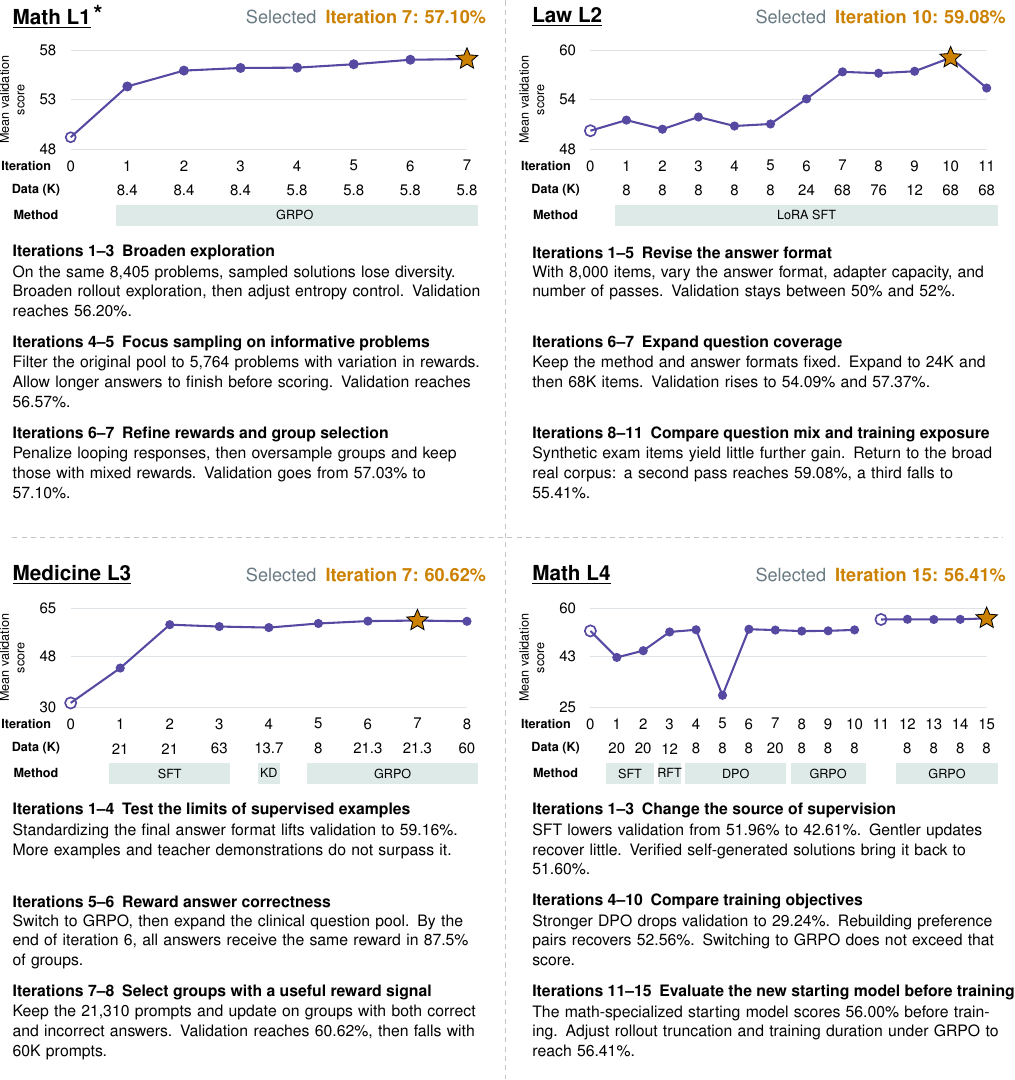}}
\begin{tikzpicture}[inner sep=0pt,outer sep=0pt]
\node[anchor=south west] (cases) at (0,0) {\usebox{\casetracebox}};
\begin{scope}[overlay,x={(cases.south east)},y={(cases.north west)}]
\node[anchor=south west] at (0.00000,0.97776) {\href{https://console.zevoai.dev/runs/e99db796-ad30-4d47-ae7a-7f4052286a27?from=public}{\phantom{\rule{0.08001\wd\casetracebox}{0.02255\ht\casetracebox}}}};
\node[anchor=south west] at (0.52331,0.97980) {\href{https://console.zevoai.dev/runs/a691a4f9-3a17-4a74-9519-b56da9ff1f03?from=public}{\phantom{\rule{0.07036\wd\casetracebox}{0.01844\ht\casetracebox}}}};
\node[anchor=south west] at (0.00000,0.45036) {\href{https://console.zevoai.dev/runs/af94a9cc-8156-42b9-9dd7-9c2498ff289f?from=public}{\phantom{\rule{0.11933\wd\casetracebox}{0.01844\ht\casetracebox}}}};
\node[anchor=south west] at (0.52331,0.45057) {\href{https://console.zevoai.dev/runs/e0abbe99-8afd-4caa-b8bb-3d48f6a2ce78?from=public}{\phantom{\rule{0.07876\wd\casetracebox}{0.01844\ht\casetracebox}}}};
\end{scope}
\end{tikzpicture}
\par\smallskip
\vspace{4pt}{\raggedright\footnotesize {\normalsize\bfseries *}\enspace Click an underlined case name to open its full run record in Zevo Console.\par}
\caption{\captionlead{Representative training decision trajectories across four autonomy levels.} Each panel illustrates validation performance, training data volume, training approaches, and key experimental decisions within a representative Zevo run. Open circles denote starting-model measurements, and stars denote validation-selected checkpoints. Training data volume is reported in thousands of examples. The remaining ten development trajectories are provided in Appendix~\ref{app:run-trajectories}.}
\label{fig:training-decision-cases}
\end{figure}

Aggregate statistics characterize the types of decisions made by Zevo but do not fully explain how the system responds to particular experimental outcomes. We therefore examine four representative development trajectories, one at each autonomy level. Figure~\ref{fig:training-decision-cases} connects changes in validation performance to the corresponding training data, training approaches, and experimental decisions. The remaining ten development trajectories are provided in Appendix~\ref{app:run-trajectories}.

\paragraph{L1: Refining execution within a prescribed training recipe.}
In math L1, Zevo operates with a fixed data source and GRPO objective. During the initial experiments, it observes that groups of sampled solutions receiving identical rewards provide no relative reward variation for policy optimization. Zevo initially adjusts rollout exploration and entropy control, then narrows the training population to problems exhibiting reward variation. Subsequent experiments refine response handling, reward configurations, and the selection of informative rollout groups. Through these successive adjustments, validation accuracy reaches 57.10\% at Iteration 7. This case illustrates how Zevo can refine a training strategy without changing its prescribed data source or primary training method.

\paragraph{L2: Revising training data in response to limited progress.}
In law L2, Zevo initially explores answer formats, adapter configurations, and training exposure using the same 8,000 examples. Validation accuracy remains between approximately 50\% and 52\% across the first five iterations. Zevo then expands the question coverage while retaining the LoRA training method and established answer formats. Validation accuracy increases to 54.09\% and subsequently 57.37\% as the corpus expands to 24,000 and approximately 68,000 examples. After experimenting with synthetic examples and alternative training exposure, Zevo returns to the broader corpus of real questions and achieves its strongest validation accuracy of 59.08\% at Iteration 10. This trajectory illustrates how experimental feedback can motivate changes in data coverage beyond refinements to the initial supervision format.

\paragraph{L3: Revising the learning objective.}
In medicine L3, Zevo initially investigates supervised training with different data volumes and supervision sources. Neither expanding the supervised dataset nor introducing teacher demonstrations surpasses the validation accuracy of 59.16\% achieved at Iteration 2. Zevo subsequently switches to GRPO to optimize answer correctness directly. By the end of Iteration 6, 87.5\% of sampled response groups receive identical rewards. Zevo retains the existing question pool and updates the model using groups with differing rewards, increasing validation accuracy to 60.62\% at Iteration 7. This trajectory illustrates how Zevo can revise both the learning objective and its implementation when previous strategies fail to produce further improvements.

\paragraph{L4: Revisiting the starting model.}
In math L4, Zevo initially explores supervised fine-tuning, preference optimization, and reinforcement learning on a general instruction-tuned model. After ten training iterations, the best validation accuracy achieved within this lineage is 52.56\%. Zevo subsequently evaluates a starting model specialized for math, Qwen2.5-Math-7B-Instruct, before training it. The alternative model achieves 56.00\% validation accuracy, exceeding the strongest previously trained checkpoint. Zevo therefore switches to the new model lineage and continues improvement through GRPO, reaching 56.41\% validation accuracy at iteration index 15. By evaluating the newly selected starting model separately, we distinguish the benefit of model selection from the additional 0.41 percentage point improvement achieved through training.

Together, these cases illustrate how the permitted autonomy level determines the experimental responses available to Zevo. The system can refine execution details, reconsider data strategies, revise learning objectives, or explore alternative starting models according to previous experimental outcomes. The recorded trajectories also demonstrate that autonomous experimentation is not consistently successful. Regressions and unsuccessful strategies provide evidence for subsequent decisions, while validation-based checkpoint selection preserves the strongest candidate identified during the run.

\subsection{Execution Reliability and Agent Memory}
\label{subsec:execution-reliability}
Long-horizon autonomous model development requires not only effective experimental decisions but also the ability to sustain execution despite operational failures and changing computational conditions. We examine the effectiveness and overhead of Zevo's recovery mechanisms, followed by examples of how execution experience is retained and reused through agent memory.

\subsubsection{Automatic Repair}
\label{subsec:automatic-repair}
\begin{figure}[!t]
\centering
\includegraphics[width=.435\textwidth]{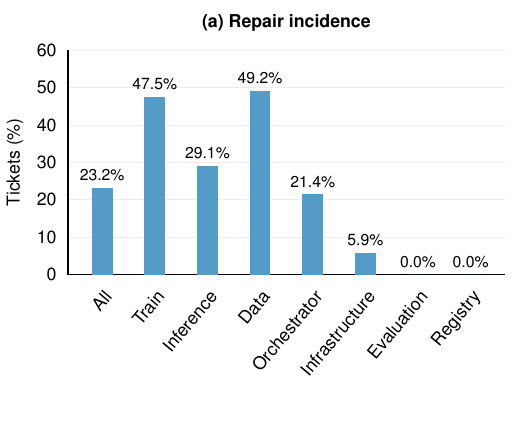}\hfill
\includegraphics[width=.24\textwidth]{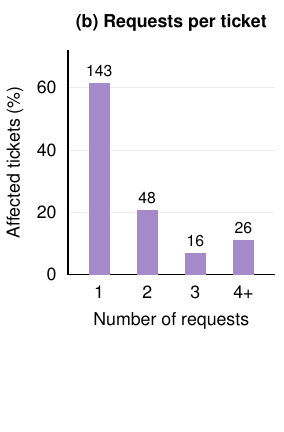}\hfill
\includegraphics[width=.3225\textwidth]{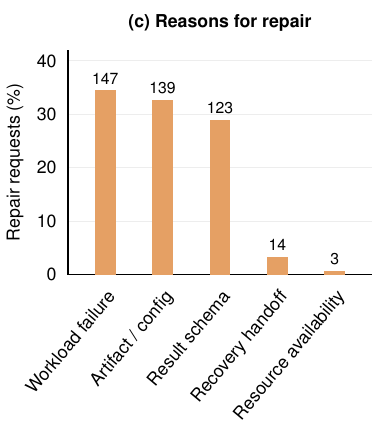}

\caption{\captionlead{Automatic repair and execution recovery across 1,005 tickets in 14 runs.} Panel (a) shows the percentage of tickets that triggered at least one repair or recovery request, overall and within each stage. Panel (b) shows the distribution of repair requests per affected ticket. Panel (c) summarizes the reasons triggering repair or recovery. Repair requests include recovery handoffs. Numbers above the bars in panels (b) and (c) indicate absolute counts.}
\label{fig:repair-outcomes}
\label{fig:stage-repair-share}
\label{fig:repair-causes}
\end{figure}

\paragraph{Repair incidence and completion.}
\label{subsec:repair-outcomes}
Across the 14 runs, 233 of 1,005 tickets (23.2\%) trigger at least one repair or recovery request. All 14 runs (100\%) completed and registered a model despite requiring repair or recovery. As shown in Figure~\ref{fig:repair-outcomes}a, repair requests are particularly frequent in Data and Train, affecting 61 of 124 tickets (49.2\%) and 67 of 141 tickets (47.5\%), respectively. Inference has a lower repair incidence (29.1\%) but the largest absolute number of affected tickets, with 101 of 347 tickets requiring repair or recovery. Most affected tickets require relatively few requests, with 82.0\% triggering only one or two requests.

These observations highlight the importance of execution recovery in autonomous model development. Prolonged experimentation introduces operational problems that extend beyond generating an effective training strategy, including implementation errors, invalid artifacts, and inconsistencies between development stages.

\paragraph{Repair triggers and responses.}
Among the 426 recorded repair or recovery requests, workload failures account for 34.5\%, artifact or configuration issues account for 32.6\%, and invalid result schemas account for 28.9\%. Artifact or configuration issues and invalid result schemas together account for 61.5\% of all requests, indicating that reliable execution involves not only recovering failed computational workloads but also ensuring that their outputs satisfy downstream experimental requirements.

\label{subsec:recovery-cases}
For example, in math L3, a training workload produces finite loss during the forward pass but non-finite gradients during backpropagation. Zevo diagnoses the problem, switches from scaled dot-product attention to the eager attention implementation, and enables non-reentrant gradient checkpointing. Training subsequently completes all 1,404 planned optimization steps. In another case, Zevo identifies an inconsistency between the metadata of a prepared dataset and its recorded preparation recipe. Correcting the metadata allows the downstream task to reuse the existing artifact without repeating the data preparation workload.

\paragraph{Repair overhead.}
\label{subsec:repair-overhead}
The execution logs record 424 repair-phase agent activations, consuming 1.46 billion tokens and 62.26 hours of agent activity. These account for 14.9\% of total agent token consumption and 14.8\% of total agent activation time, respectively. GPU computation incurred by rerunning workloads is accounted for separately.

\subsubsection{Agent Memory Across Iterations}
\label{subsec:memory-analysis}
Beyond resolving individual execution problems, Zevo allows knowledge acquired during experimentation to inform subsequent tasks. As described in Section~\ref{subsec:agent-support}, memory entries preserve experimental findings, verified solutions, and their applicability conditions across agent activations within the same run. We examine representative cases in which agents retain and refine experimental or operational knowledge.

\paragraph{Reusing verified execution knowledge.}
Following the gradient failure in math L3, the Train agent records the software environment, observed failure, and attention and gradient checkpointing configurations that enable successful training. When a subsequent workload with a different training schedule completes using the same configurations, the agent updates the existing memory entry with additional supporting evidence. This process allows subsequent tasks to retrieve both the successful configuration and the conditions under which it has been verified, rather than independently rediscovering the same solution.

\paragraph{Refining experimental and operational decisions.}
Memory also captures observations concerning model performance and computational resource usage. In medicine L1, the Train agent observes that training loss and trainer diagnostics do not necessarily reflect progress on the target evaluation objective. It records a recommendation to prioritize accuracy on the fixed validation suite when selecting checkpoints. In the same run, the Inference agent refines its computational resource estimates using observations from four workloads on a single H200 GPU. Generating predictions for 8,082 validation examples takes between 188 and 230 seconds, while total job duration ranges from 4.5 to 12 minutes. Based on these observations, the agent recommends reducing the requested allocation time from four hours to one hour for subsequent workloads under the same configuration.

These cases illustrate how execution experience can become reusable knowledge rather than remaining isolated within individual agent sessions. By retaining supporting evidence and applicability conditions, Zevo allows subsequent agents to determine whether previous findings remain relevant and revise them as new observations become available.

\section{Discussion and Outlook}
\label{sec:discussion}
Beyond the reported model improvements, our experiments provide insights into how autonomous systems discover training strategies, adapt experimental decisions, and sustain language model development. We discuss these observations, reflect on the scope and limitations of our current evaluation, and explore opportunities for advancing autonomous and collaborative model development.

\subsection{Autonomous Discovery and Experimental Variability}

\paragraph{Autonomous discovery of training strategies.}
An important question is whether autonomous model development systems discover effective training strategies through experimentation or simply reproduce existing human-developed recipes. In the 32B instruction-tuning L1 run, we find no evidence in the experimental traces that Zevo consulted the OLMo technical report or retrieved its published training recipe. Instead, Zevo adopted substantially different learning rates, sequence lengths, batching strategies, and optimization settings, while achieving comparable held-out performance (Appendix~\ref{app:long-horizon-training}). This suggests that Zevo can develop effective training strategies through its own experimental decisions rather than merely reproducing documented human-developed recipes.

\paragraph{Experimental variability.}
Autonomous model development introduces additional sources of variability beyond conventional model training, as agents may formulate different hypotheses, select different training strategies, and respond differently to experimental outcomes. Our current evaluation prioritizes breadth across development settings and autonomy levels rather than repeated runs under identical initial conditions. Future studies involving independent repetitions would provide a more comprehensive understanding of the variability in experimental trajectories, achievable model improvements, and computational resource requirements.

\subsection{Scaling Models and Agents}

Our evaluation covers multiple model families, training approaches, and development objectives at scales of up to 32B parameters. Scaling autonomous model development to larger models offers opportunities to investigate how experimental strategies evolve under more demanding distributed training, memory management, and computational resource requirements. Extending Zevo to additional development objectives, such as code generation, multilingual modeling, and multimodal learning, would further characterize its generality.

Another promising direction is to investigate the influence of agent models on autonomous model development. While all reported experiments use Claude Opus 5, Zevo is designed to be model-agnostic, allowing different language models to serve as the orchestrator and specialist agents. Future research can explore alternative frontier models, smaller open-weight models, or even models specifically trained for individual agent roles. Different roles may benefit from distinct capabilities, such as experimental reasoning, code generation, and operational execution. Investigating these heterogeneous agent configurations and how improvements in agent capabilities translate into more effective and efficient autonomous model development represents an important direction for future research.

\subsection{Safety and Computational Cost}

\paragraph{Safety.}
Autonomous model development involves agents executing programs, accessing computational resources, and modifying target models, making explicit task boundaries and execution constraints important. Zevo's configurable constraints, persistent execution records, and modular agent architecture provide a foundation for incorporating additional safeguards. Future work should investigate safety-aware experimental planning, controlled execution permissions, and safety evaluation of autonomously developed models.

\paragraph{Computational cost.}
Sustained autonomous experimentation remains computationally expensive, with agent-model calls accounting for 33.3\% of the estimated total cost in our experiments. Zevo's modular architecture offers opportunities to reduce these costs by assigning smaller or open-weight models to specialist tasks while reserving more capable models for complex experimental decisions. Adaptive agent-model selection, efficient context management, and resource-aware experimental planning provide further opportunities to improve computational efficiency and broaden access to autonomous model development.

\subsection{Human-AI Collaborative Model Development}
\label{subsec:human-intervention}

We view autonomous model development not as a replacement for human researchers but as an opportunity to redefine their role in the development process. By delegating experimental implementation, execution, and iterative refinement to autonomous systems, researchers can devote greater attention to defining objectives, contributing domain expertise, and exploring high-level research directions.

Beyond fully autonomous experimentation, an important direction for future research is to understand how human expertise and autonomous experimental capabilities can complement one another. Questions include when human guidance is most valuable, which decisions benefit from collaborative reasoning, and how autonomous systems can incorporate additional guidance without disrupting ongoing experimentation. We envision a development paradigm in which human creativity and strategic insight complement the capacity of self-improving multi-agent systems to conduct sustained experimentation, making language model development more effective, accessible, and scalable.

\section{Conclusion}
We introduce Zevo, a self-improving multi-agent system for continuous language model improvement, together with four levels of training autonomy and ZevoBench for systematic evaluation. Across 14 runs spanning diverse development settings and model scales of up to 32B parameters, Zevo achieves average held-out test gains of 11.79, 5.12, and 4.57 percentage points over starting models, first trained checkpoints, and human-trained references, respectively. These findings demonstrate the potential of autonomous systems to move beyond executing individual training experiments toward continuously refining model development strategies. By releasing Zevo as an open-source system and an accessible research platform, we aim to advance a model development paradigm in which human expertise and autonomous experimentation complement one another.

\bibliographystyle{unsrtnat}
\bibliography{references}

\clearpage
\appendix
\section{Dataset Details}
\label{app:datasets}
Table~\ref{tab:dataset-details} reports the training corpus size and the number of examples in each evaluation set for all four task configurations.

\begingroup
\papertablestyle
\newcommand{\datasetsplitrule}{%
  \noalign{\nobreak\vskip 2pt}%
  \arrayrulecolor{black!22}\cline{2-4}\arrayrulecolor{black}%
  \noalign{\nobreak\vskip 2pt\nobreak}}
\begin{longtable}{@{}p{.15\textwidth}p{.18\textwidth}p{.49\textwidth}>{\raggedleft\arraybackslash}p{\dimexpr.18\textwidth-6\tabcolsep\relax}@{}}
\caption{Training corpus sizes and evaluation split sizes. Instruction tuning and medicine training counts refer to source rows before filtering.}
\label{tab:dataset-details} \\
\toprule
\tablehead{Domain} & \tablehead{Split} & \tablehead{Dataset} & \tablehead{\# data} \\
\midrule
\endfirsthead
\multicolumn{4}{@{}l}{\textbf{Table \thetable} (continued)} \\
\toprule
\tablehead{Domain} & \tablehead{Split} & \tablehead{Dataset} & \tablehead{\# data} \\
\midrule
\endhead
\bottomrule
\endfoot
\multirow[c]{29}{=}{\raggedright Instruction Tuning} & \multirow[c]{1}{=}{\raggedright Training} & Dolci-Instruct-SFT~\citep{olmo2025olmo3} & 2,152,112 \\*
\datasetsplitrule
 & \multirow[c]{12}{=}{\raggedright Validation} & MATH-Hard & 2,265 \\*
 &  & GSM8K & 1,319 \\*
 &  & ARC Challenge & 299 \\*
 &  & FOLIO & 204 \\*
 &  & CodeContests & 80 \\*
 &  & MBPP & 166 \\*
 &  & IF Multi-Constraints (verifiable) & 500 \\*
 &  & IF Multi-Constraints (length \& structure) & 300 \\*
 &  & OpenBookQA & 498 \\*
 &  & MMLU & 1,480 \\*
 &  & Dolly & 499 \\*
 &  & Multi-turn Context (UltraChat) & 500 \\*
\datasetsplitrule
 & \multirow[c]{16}{=}{\raggedright Held-out test} & MATH & 5,000 \\*
 &  & AIME 2024 & 30 \\*
 &  & AIME 2025 & 30 \\*
 &  & OMEGA & 9,715 \\*
 &  & BigBenchHard & 6,511 \\*
 &  & ZebraLogic & 1,000 \\*
 &  & AGIEval English & 2,646 \\*
 &  & HumanEval+ & 164 \\*
 &  & MBPP+ & 378 \\*
 &  & IFEval & 541 \\*
 &  & IFBench & 300 \\*
 &  & MMLU & 14,042 \\*
 &  & PopQA & 14,267 \\*
 &  & GPQA Main & 448 \\*
 &  & AlpacaEval LC & 805 \\*
 &  & LiveCodeBench v3 & 612 \\
\specialrule{\lightrulewidth}{3pt}{3pt}
\multirow[c]{9}{=}{\raggedright Math} & \multirow[c]{1}{=}{\raggedright Training} & MATH Level 3--5~\citep{mathdataset,gallouedecmath8k} & 8,405 \\*
\datasetsplitrule
 & \multirow[c]{2}{=}{\raggedright Validation} & Omni-MATH~\citep{omnimath} & 3,200 \\*
 &  & MATH~\citep{mathdataset} & 1,431 \\*
\datasetsplitrule
 & \multirow[c]{6}{=}{\raggedright Held-out test} & GSM8K~\citep{gsm8k} & 1,319 \\*
 &  & MATH500~\citep{math500} & 500 \\*
 &  & Minerva Math~\citep{minerva} & 272 \\*
 &  & OlympiadBench~\citep{olympiadbench} & 675 \\*
 &  & AIME24-26~\citep{maa} & 90 \\*
 &  & AMC23~\citep{maa} & 40 \\
\multirow[c]{9}{=}{\raggedright Medicine} & \multirow[c]{1}{=}{\raggedright Training} & ReasonMed~\citep{sun2025reasonmed} & 352,958 \\*
\datasetsplitrule
 & \multirow[c]{4}{=}{\raggedright Validation} & CareQA~\citep{careqa} & 5,604 \\*
 &  & MedExQA~\citep{medexqa} & 940 \\*
 &  & MedXpertQA-Text~\citep{medxpertqa} & 2,433 \\*
 &  & HEAD-QA-en~\citep{headqa} & 1,320 \\*
\datasetsplitrule
 & \multirow[c]{4}{=}{\raggedright Held-out test} & MedQA-US~\citep{medqa} & 1,273 \\*
 &  & MedMCQA~\citep{medmcqa} & 4,170 \\*
 &  & PubMedQA~\citep{pubmedqa} & 500 \\*
 &  & MMLU-Med~\citep{mmlu} & 1,067 \\
\specialrule{\lightrulewidth}{3pt}{3pt}
\multirow[c]{7}{=}{\raggedright Law} & \multirow[c]{1}{=}{\raggedright Training} & MBE IRAC~\citep{fernandes2025llamabar} & 1,512 \\*
\datasetsplitrule
 & \multirow[c]{3}{=}{\raggedright Validation} & MMLU Professional Law~\citep{mmlu} & 170 \\*
 &  & MMLU-Pro Law~\citep{mmlupro} & 183 \\*
 &  & CaseHOLD~\citep{casehold} & 3,899 \\*
\datasetsplitrule
 & \multirow[c]{3}{=}{\raggedright Held-out test} & MMLU Professional Law~\citep{mmlu} & 652 \\*
 &  & MMLU-Pro Law~\citep{mmlupro} & 781 \\*
 &  & CaseHOLD~\citep{casehold} & 3,597 \\
\end{longtable}
\endgroup

\section{Long-Horizon Training and Evaluation Configuration}
\label{app:long-horizon-training}
Table~\ref{tab:long-horizon-hyperparameters} compares Zevo-L1 with Ai2's published training recipe for OLMo-3.1-32B-Instruct-SFT~\citep{olmo2025olmo3,ai2official32bsft,ai2officialsftimplementation}. Both use OLMo-3-1125-32B and Dolci-Instruct-SFT. Ai2's recipe specifies 64 NVIDIA H100 GPUs (80 GB each), while Zevo uses four NVIDIA B200 GPUs.

\suppressfloats[t]
\begin{table}[t]
\caption{\captionlead{Training configuration comparison.}
Human recipe values come from Ai2's published 32B Instruct SFT launcher and its
linked implementation; Zevo values come from the three runtime configurations.
The official token batch is converted to packed sequences using its fixed
sequence length. Effective batch sizes include all GPUs and gradient accumulation.}
\label{tab:long-horizon-hyperparameters}
\centering\papertablestyle
\setlength{\aboverulesep}{3pt}\setlength{\belowrulesep}{3pt}
\begin{tabularx}{\textwidth}{@{}l*{4}{>{\centering\arraybackslash}X}@{}}
\toprule
\tablehead{Parameter} & \tablehead{Human recipe} & \shortstack{\tablehead{Zevo-L1}\\\tablehead{Iteration 1}} & \shortstack{\tablehead{Zevo-L1}\\\tablehead{Iteration 2}} & \shortstack{\tablehead{Zevo-L1}\\\tablehead{Iteration 3}} \\
\midrule
Learning rate & $8\times10^{-5}$ & $8\times10^{-6}$ & $2\times10^{-6}$ & $2\times10^{-6}$ \\
LR schedule & Linear decay & Cosine & Cosine & Cosine \\
Warmup fraction & 3\% & 3\% & 3\% & 3\% \\
Sequence length & 32,768 & 4,096 & 4,096 & 4,096 \\
Effective batch size & 128 packed seq. & 256 seq. & 256 seq. & 256 seq. \\
Sequence packing & Enabled & Disabled & Disabled & Disabled \\
Optimizer & SkipStepAdamW & AdamW & AdamW & AdamW \\
Weight decay & 0 & 0 & 0 & 0 \\
Gradient clipping & 1.0 & 1.0 & 1.0 & 1.0 \\
Parameter precision & BF16 & BF16 & BF16 & BF16 \\
Planned epochs & 2 & 1 & 1 & 1 \\
GPUs & 64 H100 (80 GB) & 4 B200 & 4 B200 & 4 B200 \\
\bottomrule
\end{tabularx}
\end{table}

Zevo uses Full-parameter SFT with DeepSpeed ZeRO-3, on-device optimizer state,
and gradient checkpointing. A per-device batch of four sequences, 16 gradient
accumulation steps, and four GPUs yield the effective batch of
$4\times4\times16=256$ sequences per optimizer update. The official
implementation derives per-device microbatching and accumulation from the
hardware and parallelism configuration; the launcher specifies the effective
token batch. Its 4,194,304-token effective batch equals
$4{,}194{,}304/32{,}768=128$ packed sequences per optimizer update.
Thus the effective sequence counts are 128 for the official recipe and 256
for Zevo, but their token budgets differ: the official sequences contain
32,768 tokens each, whereas Zevo's unpacked sequences are at most 4,096 tokens
long. Zevo's batch consequently has at most $256\times4{,}096=1{,}048{,}576$
sequence-token positions, with fewer non-padding tokens for shorter examples.
Neither count denotes the number of supervised target tokens alone.
Each iteration plans one pass over its own realized data mixture; the
third stops at 726 of 907 optimizer steps. These are not three epochs over
an unchanged corpus. Conversations expand into assistant-target sequences,
with context tokens masked from the supervised loss. Packing is disabled,
so 256 sequences is not a fixed number of non-padding tokens.

The comparison highlights differences in learning rate, context length,
batching, and data adaptation. The main results compare the resulting models;
resource accounting records hardware, runtime, and executed work.

\subsection{Inference Configuration for the 32B Evaluation}
\label{app:long-horizon-inference}
For the comparison in Section~\ref{subsec:human-comparison}, we ran inference on both the human-trained reference and Zevo-L1 using identical settings for each of the 16 benchmarks. Table~\ref{tab:long-horizon-inference} summarizes the shared decoding settings and reports the output limit for each benchmark alongside the truncation rate for each model.

\begin{table}[!t]
\caption{\captionlead{Inference settings, output limits, and truncation rates for the 32B test comparison.}
Human denotes OLMo-3.1-32B-Instruct-SFT, the human-trained reference. Both models share the inference settings. Output limits count newly generated tokens.
For each model, the truncation rate is the mean percentage of generations with finish reason \texttt{length}. The final row weights all 16 benchmarks equally.}
\label{tab:long-horizon-inference}
\centering\papertablestyle
\setlength{\aboverulesep}{3pt}\setlength{\belowrulesep}{3pt}
\fontsize{8.5}{10.2}\selectfont
\setlength{\tabcolsep}{2pt}
\begin{minipage}[t]{.45\linewidth}\vspace{0pt}
\begin{tabularx}{\linewidth}{@{}>{\raggedright\arraybackslash}X@{}}
\toprule
\rowcolor{zesearchLink!9}\tablehead{Shared inference settings} \\
\midrule
\begin{itemize}[leftmargin=1em,labelsep=.38em,topsep=1pt,partopsep=0pt,parsep=0pt,itemsep=7.42pt]
\item \textbf{Backend.} vLLM with BF16 precision.
\item \textbf{Parallelism.} Four single-GPU replicas, each with tensor parallel size 1.
\item \textbf{Decoding.} Greedy, temperature 0, top-$p$ 1, top-$k$ disabled.
\item \textbf{Sampling.} Seed 0, one sample per prompt.
\item \textbf{Penalties.} Repetition 1.0, presence 0, frequency 0.
\item \textbf{Context limit.} 16,384 tokens.
\item \textbf{Batching.} Up to 40 concurrent sequences per replica, 192 input rows per batch.
\item \textbf{Prompt format.} Fixed ChatML template with an assistant generation prefix.
\item \textbf{System prompt.} \texttt{You are a helpful assistant.}
\item \textbf{Stopping.} EOS enabled. Stop token IDs are 100257, 100264, and 100265.
\end{itemize} \\
\bottomrule
\end{tabularx}
\end{minipage}\hfill
\begin{minipage}[t]{.53\linewidth}\vspace{0pt}
\noindent\begin{tabularx}{\linewidth}{@{}l@{\hspace{40pt}}>{\raggedright\arraybackslash}X>{\centering\arraybackslash}p{34pt}>{\centering\arraybackslash}p{34pt}@{}}
\toprule
\rowcolor{zesearchLink!9}\multicolumn{4}{@{}l}{\tablehead{Truncation rate (\%) by output limit}} \\
\midrule
\tablehead{Tokens} & \tablehead{Benchmark} & \tablehead{Human} & \tablehead{Zevo-L1} \\
\midrule
512 & PopQA & 0.00 & 0.06 \\
\arrayrulecolor{black!22}\specialrule{0.3pt}{2pt}{2pt}\arrayrulecolor{black}
1,024 & MMLU & 0.06 & 0.05 \\
 & BigBenchHard & 0.52 & 0.18 \\
 & AGIEval English & 0.11 & 0.15 \\
\arrayrulecolor{black!22}\specialrule{0.3pt}{2pt}{2pt}\arrayrulecolor{black}
2,048 & MATH & 0.52 & 0.54 \\
 & OMEGA & 1.86 & 2.06 \\
 & HumanEval+ & 0.00 & 0.00 \\
 & MBPP+ & 0.53 & 0.53 \\
 & GPQA Main & 0.00 & 0.00 \\
 & IFBench & 4.33 & 4.67 \\
 & AlpacaEval LC & 0.99 & 0.99 \\
\arrayrulecolor{black!22}\specialrule{0.3pt}{2pt}{2pt}\arrayrulecolor{black}
4,096 & AIME 2024 & 3.33 & 3.33 \\
 & AIME 2025 & 0.00 & 0.00 \\
 & ZebraLogic & 3.37 & 7.80 \\
 & LiveCodeBench v3 & 3.81 & 0.82 \\
 & IFEval & 1.48 & 2.59 \\
\midrule
 & \tablehead{Average} & \textbf{1.31} & \textbf{1.49} \\
\bottomrule
\end{tabularx}
\par
\end{minipage}
\end{table}

\clearpage
\section{Domain-Specialized Checkpoint Scores by Dataset}
\label{app:public-domain-checkpoints}
Table~\ref{tab:public-domain-checkpoints} breaks down the domain averages in Figure~\ref{fig:public-domain-checkpoints} by held-out benchmark. Grouping checkpoints by starting model makes it possible to compare models with the same initialization and see which benchmarks account for differences in their average scores.

\begin{table}[!htbp]
\caption{\captionlead{Held-out accuracy by starting model.} Within each domain, checkpoints that share a starting model are grouped together. Scores are test accuracies (\%). The average weights each benchmark equally. Within each domain, the highest score is bold and the second highest is underlined.}
\label{tab:public-domain-checkpoints}
\centering\papertablestyle
\setlength{\aboverulesep}{3pt}\setlength{\belowrulesep}{3pt}
\fontsize{8.5}{10}\selectfont
\setlength{\tabcolsep}{1.8pt}
\begin{tabularx}{\textwidth}{@{}>{\raggedright\arraybackslash}p{99pt}>{\raggedright\arraybackslash}p{87pt}*{7}{>{\centering\arraybackslash}X}@{}}
\toprule
\rowcolor{zesearchLink!9}\multicolumn{9}{@{}l@{}}{\rule[-3pt]{0pt}{13pt}{\sffamily\bfseries\fontsize{10}{12}\selectfont Math}} \\
\shortstack{\tablehead{Starting model}} & \shortstack{\tablehead{Evaluated model}} & \shortstack{\tablehead{GSM8K}} & \shortstack{\tablehead{MATH500}} & \shortstack{\tablehead{Minerva}\\\tablehead{Math}} & \shortstack{\tablehead{Olympiad}\\\tablehead{Bench}} & \shortstack{\makebox[0pt]{\tablehead{AIME24-26}}} & \shortstack{\tablehead{AMC23}} & \shortstack{\tablehead{Avg.}} \\
\midrule
Qwen2.5-Math-7B & Zevo-L1 & 91.43 & 78.80 & 33.82 & 42.96 & 22.22 & 57.50 & \underline{54.46} \\
 & Zevo-L2 & 92.34 & 77.60 & 31.99 & 45.63 & 12.22 & 70.00 & \textbf{54.96} \\
 & Zevo-L3 & 91.36 & 75.60 & 32.72 & 40.74 & 11.11 & 55.00 & 51.09 \\
\addlinespace[3pt]
Qwen2.5-Math-7B-Instruct & Zevo-L4 & 95.98 & 80.20 & 33.46 & 41.33 & 12.22 & 57.50 & 53.45 \\
 & NeuralMath-7B~\cite{hfneuralmath} & 73.84 & 56.00 & 12.50 & 19.11 & 2.22 & 25.00 & 31.45 \\
\addlinespace[3pt]
Llama-3.1-8B & OpenMath2~\cite{openmathinstruct2} & 90.83 & 65.60 & 12.13 & 27.56 & 4.44 & 47.50 & 41.34 \\
\addlinespace[3pt]
DeepSeekMath-7B-Instruct & DeepSeekMath-RL~\cite{shao2024deepseekmath} & 88.40 & 50.60 & 22.43 & 17.78 & 2.22 & 25.00 & 34.40 \\
\end{tabularx}\par
\begin{tabularx}{\textwidth}{@{}>{\raggedright\arraybackslash}p{99pt}>{\raggedright\arraybackslash}p{104pt}*{5}{>{\centering\arraybackslash}X}@{}}
\midrule
\rowcolor{zesearchLink!9}\multicolumn{7}{@{}l@{}}{\rule[-3pt]{0pt}{13pt}{\sffamily\bfseries\fontsize{10}{12}\selectfont Medicine}} \\
\shortstack{\tablehead{Starting model}} & \shortstack{\tablehead{Evaluated model}} & \shortstack{\tablehead{MedQA-US}} & \shortstack{\tablehead{MedMCQA}} & \shortstack{\tablehead{PubMedQA}} & \shortstack{\tablehead{MMLU-Med}} & \shortstack{\tablehead{Avg.}} \\
\midrule
Qwen2.5-7B & Zevo-L1 & 64.26 & 59.02 & 74.00 & 75.73 & 68.25 \\
 & Zevo-L2 & 67.09 & 56.79 & 72.20 & 76.38 & 68.11 \\
 & Zevo-L3 & 65.91 & 58.90 & 76.00 & 77.04 & \textbf{69.46} \\
 & ReasonMed-cot~\cite{sun2025reasonmed} & 62.06 & 57.53 & 72.80 & 75.54 & 66.98 \\
 & ReasonMed-reason~\cite{sun2025reasonmed} & 62.92 & 57.55 & 72.60 & 75.26 & 67.08 \\
\addlinespace[3pt]
Qwen2.5-7B-Instruct & Zevo-L4 & 64.02 & 59.16 & 74.80 & 79.10 & \underline{69.27} \\
 & AlpaCare-MedInstruct QLoRA~\cite{hfalpacareqlora} & 58.84 & 54.29 & 76.00 & 74.70 & 65.96 \\
 & MedMCQA-GRPO~\cite{hfmedmcqagrpo} & 61.67 & 58.61 & 75.00 & 77.98 & 68.31 \\
\addlinespace[3pt]
Llama-2-7B-Chat~\cite{llama2} & AdaptLLM medicine-chat~\cite{adaptllm} & 36.92 & 35.54 & 66.40 & 47.42 & 46.57 \\
\addlinespace[3pt]
Mistral-7B-Instruct-v0.1~\cite{mistral7b} & BioMistral-7B~\cite{biomistral} & 43.05 & 41.77 & 58.00 & 58.39 & 50.30 \\
\addlinespace[3pt]
Mistral-7B-Instruct-v0.3 & Vaidya~\cite{hfvaidya} & 33.62 & 30.31 & 12.00 & 45.83 & 30.44 \\
\end{tabularx}\par
\begin{tabularx}{\textwidth}{@{}>{\raggedright\arraybackslash}p{99pt}>{\raggedright\arraybackslash}p{104pt}*{4}{>{\centering\arraybackslash}X}@{}}
\midrule
\rowcolor{zesearchLink!9}\multicolumn{6}{@{}l@{}}{\rule[-3pt]{0pt}{13pt}{\sffamily\bfseries\fontsize{10}{12}\selectfont Law}} \\
\shortstack{\tablehead{Starting model}} & \shortstack{\tablehead{Evaluated model}} & \shortstack{\tablehead{MMLU-Law}} & \shortstack{\tablehead{MMLU-Pro-Law}} & \shortstack{\tablehead{CaseHOLD}} & \shortstack{\tablehead{Avg.}} \\
\midrule
Llama-3.1-8B-Instruct & Zevo-L1 & 60.74 & 36.24 & 60.24 & 52.41 \\
 & Zevo-L2 & 61.35 & 31.50 & 87.93 & \underline{60.26} \\
 & Zevo-L3 & 58.90 & 32.14 & 82.96 & 58.00 \\
\addlinespace[3pt]
Qwen3-8B~\cite{qwen3} & Zevo-L4 & 66.56 & 39.82 & 75.48 & \textbf{60.62} \\
\addlinespace[3pt]
Llama-3-8B-Instruct & Lawma-8B~\cite{lawma} & 52.45 & 22.54 & 59.86 & 44.95 \\
\addlinespace[3pt]
Qwen2.5-7B-Instruct & LegalBench SFT~\cite{hflegalbenchsft} & 62.42 & 30.60 & 67.95 & 53.66 \\
\addlinespace[3pt]
Mistral-7B-Instruct-v0.2 & EAN Mistral~\cite{hfeanmistral} & 43.25 & 12.93 & 67.83 & 41.34 \\
\addlinespace[3pt]
Llama-2-7B-Chat & AdaptLLM law-chat~\cite{adaptllm} & 57.36 & 15.62 & 55.10 & 42.69 \\
\bottomrule
\end{tabularx}\par
\end{table}

\section{Agent Token Usage}
\label{app:agent-tokens}
Table~\ref{tab:agent-token-details} expands the total agent token counts in
Table~\ref{tab:execution-cost}. Counts aggregate model calls across each run,
including retries. Input includes cached input; Total equals Input plus Output,
so cached tokens are not added again. Target-model training tokens and
GPU-hosted generation are excluded. Reasoning tokens are not separately
itemized in the source records.

\begin{table}[!ht]
\caption{Detailed agent token usage. Counts are in millions (M). Input includes cached tokens.}
\label{tab:agent-token-details}
\centering\papertablestyle
\setlength{\aboverulesep}{3pt}\setlength{\belowrulesep}{3pt}
\begin{tabular*}{\textwidth}{@{\extracolsep{\fill}}lllll@{}}
\toprule
\tablehead{Domain} & \tablehead{Level} & \tablehead{Input (M)} & \tablehead{Output (M)} & \tablehead{Total (M)} \\
\midrule
\multirow{2}{*}{Instruction tuning} & L1 & 583.40 & 5.67 & 589.06 \\
 & L2 & 1,309.08 & 9.95 & 1,319.03 \\
\arrayrulecolor{black!22}\specialrule{0.3pt}{2pt}{2pt}\arrayrulecolor{black}
\multirow{4}{*}{Math} & L1 & 404.04 & 4.11 & 408.15 \\
 & L2 & 232.41 & 2.64 & 235.04 \\
 & L3 & 1,405.28 & 12.87 & 1,418.15 \\
 & L4 & 1,136.98 & 10.89 & 1,147.87 \\
\arrayrulecolor{black!22}\specialrule{0.3pt}{2pt}{2pt}\arrayrulecolor{black}
\multirow{4}{*}{Medicine} & L1 & 710.72 & 6.99 & 717.71 \\
 & L2 & 462.36 & 4.65 & 467.01 \\
 & L3 & 491.46 & 4.85 & 496.31 \\
 & L4 & 621.43 & 6.21 & 627.63 \\
\arrayrulecolor{black!22}\specialrule{0.3pt}{2pt}{2pt}\arrayrulecolor{black}
\multirow{4}{*}{Law} & L1 & 351.46 & 3.87 & 355.33 \\
 & L2 & 444.93 & 4.92 & 449.85 \\
 & L3 & 566.58 & 5.98 & 572.57 \\
 & L4 & 971.45 & 8.90 & 980.35 \\
\midrule
\tablehead{Total} & & \textbf{9,691.58} & \textbf{92.49} & \textbf{9,784.07} \\
\bottomrule
\end{tabular*}
\end{table}

\section{Semantic Overlap Audit}
\label{app:semantic-overlap-audit}

\begin{table}[!h]
\caption{\captionlead{Potential semantic matches (\%) after the training-data overlap check.}
Each entry gives the percentage of a run's evaluation examples with a potential semantic match in its training data. Average is the unweighted mean across the ten runs with data autonomy.}
\label{tab:semantic-overlap-audit}
\centering\papertablestyle
\setlength{\tabcolsep}{3pt}
\begin{tabular*}{\linewidth}{@{}@{\extracolsep{\fill}}*{11}{c}@{}}
\toprule
\shortstack{Instruction\\Tuning} & \multicolumn{3}{c}{Math} & \multicolumn{3}{c}{Medicine} & \multicolumn{3}{c}{Law} & Average \\
\cmidrule(lr){1-1}\cmidrule(lr){2-4}\cmidrule(lr){5-7}\cmidrule(lr){8-10}
L2 & L2 & L3 & L4 & L2 & L3 & L4 & L2 & L3 & L4 & \\
\midrule
0.1316 & 1.9264 & 1.7271 & 0.1461 & 0.0116 & 0.0231 & 0.0116 & 0 & 0 & 0 & \textbf{0.3978} \\
\bottomrule
\end{tabular*}
\end{table}

\clearpage
\section{Training Decision Trajectories for the Remaining Runs}
\label{app:run-trajectories}
The panels follow Figure~\ref{fig:training-decision-cases}. Click a case name to
open its run record. Curves show iteration-level validation on independent scales.
Open circles mark starting-model measurements, filled circles mark trained models,
and a gold star marks the selected iteration. Training data counts are in thousands (K) or millions (M).
\begingroup
\definecolor{casecurve}{HTML}{5549A2}
\definecolor{caseband}{HTML}{DDEAE7}
\colorlet{caseink}{black}
\definecolor{selectedGold}{HTML}{CC8100}
\definecolor{selectedLabel}{HTML}{687982}
\newcommand{\caseSelected}[1]{{\fontsize{9.2}{10.8}\selectfont\color{selectedLabel}Selected\enspace\textbf{\textcolor{selectedGold}{#1}}}}
\newcommand{\caseDivider}{\par\noindent\tikz\draw[black!22,dashed,line width=.4pt] (0,0) -- (\dimexpr\linewidth-.4pt\relax,0);\par}
\definecolor{casegrid}{HTML}{DEE3E7}

\subsection{Instruction Tuning}
\par\bigskip\noindent
\begin{minipage}[t]{\linewidth}\vspace{0pt}\raggedright\sffamily
\textbf{\href{https://console.zevoai.dev/runs/0d6cc735-2c10-4900-a505-55736f2be583?from=public}{\underline{Zevo-L1}}}\hfill\caseSelected{Iteration 3: 66.97}\par\medskip
\begin{tikzpicture}[x=\linewidth,y=1.4cm,inner sep=.4pt,font=\sffamily\fontsize{7.6}{8.6}\selectfont]
\path[use as bounding box] (0,-1.15) rectangle (1,2.10);
\node[rotate=90,align=center,text=black] at (.035,.97) {Mean validation score};
\draw[casegrid] (0.13000,0) -- (0.97500,0);
\node[anchor=center,text=black] at (.095,0) {32};
\draw[casegrid] (0.13000,0.97) -- (0.97500,0.97);
\node[anchor=center,text=black] at (.095,0.97) {49.5};
\draw[casegrid] (0.13000,1.94) -- (0.97500,1.94);
\node[anchor=center,text=black] at (.095,1.94) {67};
\draw[casecurve,line width=1pt] (0.13000,0.05359) -- (0.41167,1.89452);
\draw[casecurve,line width=1pt] (0.41167,1.89452) -- (0.69333,1.92030);
\draw[casecurve,line width=1pt] (0.69333,1.92030) -- (0.97500,1.93815);
\draw[casecurve,fill=white,line width=.8pt] (0.13000,0.05359) circle (.85mm);
\fill[casecurve] (0.41167,1.89452) circle (.85mm);
\fill[casecurve] (0.69333,1.92030) circle (.85mm);
\fill[casecurve] (0.97500,1.93815) circle (.85mm);
\node[star,star points=5,star point ratio=2.2,fill=selectedGold,draw=caseink,minimum size=3.8mm,inner sep=0pt] at (0.97500,1.93815) {};
\node[anchor=center] at (.055,-0.24) {\bfseries Iteration};
\node[anchor=center] at (.055,-0.59) {\bfseries Data (K)};
\node[anchor=center] at (.055,-0.98) {\bfseries Method};
\node at (0.13000,-.24) {0};
\node at (0.41167,-.24) {1};
\node at (0.41167,-0.59) {\adjustbox{max width=0.23942\linewidth}{2.15M}};
\node at (0.69333,-.24) {2};
\node at (0.69333,-0.59) {\adjustbox{max width=0.23942\linewidth}{400}};
\node at (0.97500,-.24) {3};
\node at (0.97500,-0.59) {\adjustbox{max width=0.23942\linewidth}{181.3}};
\fill[caseband] (0.39367,-1.09) rectangle (0.99300,-.86);
\node at (0.69333,-.975) {\adjustbox{max width=0.59933\linewidth}{SFT}};
\end{tikzpicture}\par\medskip
{\small\bfseries\textcolor{casecurve}{Iterations 1--2}\enspace Reweight the Dolci corpus\par}
{\small After broad SFT on 2.15M examples, emphasize code, math, and dialogue in a 400K-example pass.\par}\medskip
{\small\bfseries\textcolor{casecurve}{Iterations 2--3}\enspace Shift the sampling mix\par}
{\small Move toward open dialogue and constraint following on 181K examples. Iteration-level validation rises from 66.64 to 66.97.\par}\medskip
{\small\bfseries\textcolor{casecurve}{Within Iteration 3}\enspace Stop on validation\par}
{\small Scores decline at both checks after step 273. Stop at step 726 of 907 and keep the step-273 checkpoint.\par}\medskip
\end{minipage}%
\par\medskip
\caseDivider\medskip\noindent
\begin{minipage}[t]{\linewidth}\vspace{0pt}\raggedright\sffamily
\textbf{\href{https://console.zevoai.dev/runs/48631e2c-c855-49a7-bf2f-84fcce4306fd?from=public}{\underline{Zevo-L2}}}\hfill\caseSelected{Iteration 7: 66.56}\par\medskip
\begin{tikzpicture}[x=\linewidth,y=1.4cm,inner sep=.4pt,font=\sffamily\fontsize{7.6}{8.6}\selectfont]
\path[use as bounding box] (0,-1.15) rectangle (1,2.10);
\node[rotate=90,align=center,text=black] at (.035,.97) {Mean validation score};
\draw[casegrid] (0.13000,0) -- (0.97500,0);
\node[anchor=center,text=black] at (.095,0) {34};
\draw[casegrid] (0.13000,0.97) -- (0.97500,0.97);
\node[anchor=center,text=black] at (.095,0.97) {50.5};
\draw[casegrid] (0.13000,1.94) -- (0.97500,1.94);
\node[anchor=center,text=black] at (.095,1.94) {67};
\draw[casecurve,line width=1pt] (0.13000,0.02155) -- (0.22389,1.81222);
\draw[casecurve,line width=1pt] (0.22389,1.81222) -- (0.31778,1.76122);
\draw[casecurve,line width=1pt] (0.31778,1.76122) -- (0.41167,1.83793);
\draw[casecurve,line width=1pt] (0.41167,1.83793) -- (0.50556,1.85338);
\draw[casecurve,line width=1pt] (0.50556,1.85338) -- (0.59944,1.80318);
\draw[casecurve,line width=1pt] (0.59944,1.80318) -- (0.69333,1.87583);
\draw[casecurve,line width=1pt] (0.69333,1.87583) -- (0.78722,1.91401);
\draw[casecurve,line width=1pt] (0.78722,1.91401) -- (0.88111,1.87664);
\draw[casecurve,line width=1pt] (0.88111,1.87664) -- (0.97500,1.90003);
\draw[casecurve,fill=white,line width=.8pt] (0.13000,0.02155) circle (.85mm);
\fill[casecurve] (0.22389,1.81222) circle (.85mm);
\fill[casecurve] (0.31778,1.76122) circle (.85mm);
\fill[casecurve] (0.41167,1.83793) circle (.85mm);
\fill[casecurve] (0.50556,1.85338) circle (.85mm);
\fill[casecurve] (0.59944,1.80318) circle (.85mm);
\fill[casecurve] (0.69333,1.87583) circle (.85mm);
\fill[casecurve] (0.78722,1.91401) circle (.85mm);
\fill[casecurve] (0.88111,1.87664) circle (.85mm);
\fill[casecurve] (0.97500,1.90003) circle (.85mm);
\node[star,star points=5,star point ratio=2.2,fill=selectedGold,draw=caseink,minimum size=3.8mm,inner sep=0pt] at (0.78722,1.91401) {};
\node[anchor=center] at (.055,-0.24) {\bfseries Iteration};
\node[anchor=center] at (.055,-0.59) {\bfseries Data (K)};
\node[anchor=center] at (.055,-0.98) {\bfseries Method};
\node at (0.13000,-.24) {0};
\node at (0.22389,-.24) {1};
\node at (0.22389,-0.59) {\adjustbox{max width=0.07981\linewidth}{20}};
\node at (0.31778,-.24) {2};
\node at (0.31778,-0.59) {\adjustbox{max width=0.07981\linewidth}{49.9}};
\node at (0.41167,-.24) {3};
\node at (0.41167,-0.59) {\adjustbox{max width=0.07981\linewidth}{30}};
\node at (0.50556,-.24) {4};
\node at (0.50556,-0.59) {\adjustbox{max width=0.07981\linewidth}{32}};
\node at (0.59944,-.24) {5};
\node at (0.59944,-0.59) {\adjustbox{max width=0.07981\linewidth}{8}};
\node at (0.69333,-.24) {6};
\node at (0.69333,-0.59) {\adjustbox{max width=0.07981\linewidth}{32}};
\node at (0.78722,-.24) {7};
\node at (0.78722,-0.59) {\adjustbox{max width=0.07981\linewidth}{32}};
\node at (0.88111,-.24) {8};
\node at (0.88111,-0.59) {\adjustbox{max width=0.07981\linewidth}{32}};
\node at (0.97500,-.24) {9};
\node at (0.97500,-0.59) {\adjustbox{max width=0.07981\linewidth}{32}};
\fill[caseband] (0.20589,-1.09) rectangle (0.61744,-.86);
\node at (0.41167,-.975) {\adjustbox{max width=0.41156\linewidth}{SFT}};
\fill[caseband] (0.67533,-1.09) rectangle (0.99300,-.86);
\node at (0.83417,-.975) {\adjustbox{max width=0.31767\linewidth}{RFT}};
\end{tikzpicture}\par\medskip
{\small\bfseries\textcolor{casecurve}{Iterations 1--3}\enspace Rebalance supervision\par}
{\small Scaling the initial mixture from 20K to 50K lowers validation. Restore breadth with a smaller 30K mixture.\par}\medskip
{\small\bfseries\textcolor{casecurve}{Iterations 4--7}\enspace Generate verified targets\par}
{\small After trying a new mix and a short focused pass, use verified self-generated math and code targets. Doubling their share lifts validation to 66.56.\par}\medskip
{\small\bfseries\textcolor{casecurve}{Iterations 8--9}\enspace Test further reallocations\par}
{\small Shift the verified targets again, finally concentrating them in coding. Neither pass surpasses Iteration 7.\par}\medskip
\end{minipage}%
\par\medskip
\subsection{Math}
\par\bigskip\noindent
\begin{minipage}[t]{\linewidth}\vspace{0pt}\raggedright\sffamily
\textbf{\href{https://console.zevoai.dev/runs/1d436226-2d31-446f-beb8-49ef1b458e4d?from=public}{\underline{Math L2}}}\hfill\caseSelected{Iteration 5: 56.73\%}\par\medskip
\begin{tikzpicture}[x=\linewidth,y=1.4cm,inner sep=.4pt,font=\sffamily\fontsize{7.6}{8.6}\selectfont]
\path[use as bounding box] (0,-1.15) rectangle (1,2.10);
\node[rotate=90,align=center,text=black] at (.035,.97) {Mean validation score};
\draw[casegrid] (0.13000,0) -- (0.97500,0);
\node[anchor=center,text=black] at (.095,0) {47};
\draw[casegrid] (0.13000,0.97) -- (0.97500,0.97);
\node[anchor=center,text=black] at (.095,0.97) {52};
\draw[casegrid] (0.13000,1.94) -- (0.97500,1.94);
\node[anchor=center,text=black] at (.095,1.94) {57};
\draw[casecurve,line width=1pt] (0.13000,0.19042) -- (0.25071,1.35646);
\draw[casecurve,line width=1pt] (0.25071,1.35646) -- (0.37143,1.30973);
\draw[casecurve,line width=1pt] (0.37143,1.30973) -- (0.49214,1.36931);
\draw[casecurve,line width=1pt] (0.49214,1.36931) -- (0.61286,1.62435);
\draw[casecurve,line width=1pt] (0.61286,1.62435) -- (0.73357,1.88746);
\draw[casecurve,line width=1pt] (0.73357,1.88746) -- (0.85429,1.84376);
\draw[casecurve,line width=1pt] (0.85429,1.84376) -- (0.97500,1.81488);
\draw[casecurve,fill=white,line width=.8pt] (0.13000,0.19042) circle (.85mm);
\fill[casecurve] (0.25071,1.35646) circle (.85mm);
\fill[casecurve] (0.37143,1.30973) circle (.85mm);
\fill[casecurve] (0.49214,1.36931) circle (.85mm);
\fill[casecurve] (0.61286,1.62435) circle (.85mm);
\fill[casecurve] (0.73357,1.88746) circle (.85mm);
\fill[casecurve] (0.85429,1.84376) circle (.85mm);
\fill[casecurve] (0.97500,1.81488) circle (.85mm);
\node[star,star points=5,star point ratio=2.2,fill=selectedGold,draw=caseink,minimum size=3.8mm,inner sep=0pt] at (0.73357,1.88746) {};
\node[anchor=center] at (.055,-0.24) {\bfseries Iteration};
\node[anchor=center] at (.055,-0.59) {\bfseries Data (K)};
\node[anchor=center] at (.055,-0.98) {\bfseries Method};
\node at (0.13000,-.24) {0};
\node at (0.25071,-.24) {1};
\node at (0.25071,-0.59) {\adjustbox{max width=0.10261\linewidth}{15}};
\node at (0.37143,-.24) {2};
\node at (0.37143,-0.59) {\adjustbox{max width=0.10261\linewidth}{6.5}};
\node at (0.49214,-.24) {3};
\node at (0.49214,-0.59) {\adjustbox{max width=0.10261\linewidth}{8}};
\node at (0.61286,-.24) {4};
\node at (0.61286,-0.59) {\adjustbox{max width=0.10261\linewidth}{16}};
\node at (0.73357,-.24) {5};
\node at (0.73357,-0.59) {\adjustbox{max width=0.10261\linewidth}{16}};
\node at (0.85429,-.24) {6};
\node at (0.85429,-0.59) {\adjustbox{max width=0.10261\linewidth}{16}};
\node at (0.97500,-.24) {7};
\node at (0.97500,-0.59) {\adjustbox{max width=0.10261\linewidth}{16}};
\fill[caseband] (0.23271,-1.09) rectangle (0.99300,-.86);
\node at (0.61286,-.975) {\adjustbox{max width=0.76029\linewidth}{GRPO}};
\end{tikzpicture}\par\medskip
{\small\bfseries\textcolor{casecurve}{Iterations 1--2}\enspace Reweight existing problems\par}
{\small Concentrate GRPO on harder questions from the same GSM8K and MATH pool. Validation slips from 53.99 to 53.75.\par}\medskip
{\small\bfseries\textcolor{casecurve}{Iterations 3--5}\enspace Acquire competition problems\par}
{\small Switch to fresh competition-level prompts and extend training on successive batches. Validation rises from 54.06 to 56.73.\par}\medskip
{\small\bfseries\textcolor{casecurve}{Iterations 6--7}\enspace Test further exploration\par}
{\small An additional pass and then broader rollout exploration both score below Iteration 5. Retain that checkpoint.\par}\medskip
\end{minipage}%
\par\medskip
\caseDivider\medskip\noindent
\begin{minipage}[t]{\linewidth}\vspace{0pt}\raggedright\sffamily
\textbf{\href{https://console.zevoai.dev/runs/b53669b5-9936-4055-bf10-c970a2505b37?from=public}{\underline{Math L3}}}\hfill\caseSelected{Iteration 15: 55.18\%}\par\medskip
\begin{tikzpicture}[x=\linewidth,y=1.4cm,inner sep=.4pt,font=\sffamily\fontsize{7.6}{8.6}\selectfont]
\path[use as bounding box] (0,-1.15) rectangle (1,2.10);
\node[rotate=90,align=center,text=black] at (.035,.97) {Mean validation score};
\draw[casegrid] (0.13000,0) -- (0.97500,0);
\node[anchor=center,text=black] at (.095,0) {49};
\draw[casegrid] (0.13000,0.97) -- (0.97500,0.97);
\node[anchor=center,text=black] at (.095,0.97) {52.5};
\draw[casegrid] (0.13000,1.94) -- (0.97500,1.94);
\node[anchor=center,text=black] at (.095,1.94) {56};
\draw[casecurve,line width=1pt] (0.13000,0.07243) -- (0.17694,0.41292);
\draw[casecurve,line width=1pt] (0.17694,0.41292) -- (0.22389,0.76367);
\draw[casecurve,line width=1pt] (0.22389,0.76367) -- (0.27083,0.71675);
\draw[casecurve,line width=1pt] (0.27083,0.71675) -- (0.31778,0.75830);
\draw[casecurve,line width=1pt] (0.31778,0.75830) -- (0.36472,0.76927);
\draw[casecurve,line width=1pt] (0.36472,0.76927) -- (0.41167,0.77996);
\draw[casecurve,line width=1pt] (0.41167,0.77996) -- (0.45861,0.29356);
\draw[casecurve,line width=1pt] (0.45861,0.29356) -- (0.50556,1.11817);
\draw[casecurve,line width=1pt] (0.50556,1.11817) -- (0.55250,0.88264);
\draw[casecurve,line width=1pt] (0.55250,0.88264) -- (0.59944,0.62810);
\draw[casecurve,line width=1pt] (0.59944,0.62810) -- (0.64639,1.23557);
\draw[casecurve,line width=1pt] (0.64639,1.23557) -- (0.69333,1.24628);
\draw[casecurve,line width=1pt] (0.69333,1.24628) -- (0.74028,1.20833);
\draw[casecurve,line width=1pt] (0.74028,1.20833) -- (0.78722,1.00624);
\draw[casecurve,line width=1pt] (0.78722,1.00624) -- (0.83417,1.71306);
\draw[casecurve,line width=1pt] (0.83417,1.71306) -- (0.88111,0.79940);
\draw[casecurve,line width=1pt] (0.88111,0.79940) -- (0.92806,0.62281);
\draw[casecurve,line width=1pt] (0.92806,0.62281) -- (0.97500,1.52578);
\draw[casecurve,fill=white,line width=.8pt] (0.13000,0.07243) circle (.85mm);
\fill[casecurve] (0.17694,0.41292) circle (.85mm);
\fill[casecurve] (0.22389,0.76367) circle (.85mm);
\fill[casecurve] (0.27083,0.71675) circle (.85mm);
\fill[casecurve] (0.31778,0.75830) circle (.85mm);
\fill[casecurve] (0.36472,0.76927) circle (.85mm);
\fill[casecurve] (0.41167,0.77996) circle (.85mm);
\fill[casecurve] (0.45861,0.29356) circle (.85mm);
\fill[casecurve] (0.50556,1.11817) circle (.85mm);
\fill[casecurve] (0.55250,0.88264) circle (.85mm);
\fill[casecurve] (0.59944,0.62810) circle (.85mm);
\fill[casecurve] (0.64639,1.23557) circle (.85mm);
\fill[casecurve] (0.69333,1.24628) circle (.85mm);
\fill[casecurve] (0.74028,1.20833) circle (.85mm);
\fill[casecurve] (0.78722,1.00624) circle (.85mm);
\fill[casecurve] (0.83417,1.71306) circle (.85mm);
\fill[casecurve] (0.88111,0.79940) circle (.85mm);
\fill[casecurve] (0.92806,0.62281) circle (.85mm);
\fill[casecurve] (0.97500,1.52578) circle (.85mm);
\node[star,star points=5,star point ratio=2.2,fill=selectedGold,draw=caseink,minimum size=3.8mm,inner sep=0pt] at (0.83417,1.71306) {};
\node[anchor=center] at (.055,-0.24) {\bfseries Iteration};
\node[anchor=center] at (.055,-0.59) {\bfseries Data (K)};
\node[anchor=center] at (.055,-0.98) {\bfseries Method};
\node at (0.13000,-.24) {0};
\node at (0.17694,-.24) {1};
\node at (0.17694,-0.59) {\adjustbox{max width=0.03990\linewidth}{40}};
\node at (0.22389,-.24) {2};
\node at (0.22389,-0.59) {\adjustbox{max width=0.03990\linewidth}{40}};
\node at (0.27083,-.24) {3};
\node at (0.27083,-0.59) {\adjustbox{max width=0.03990\linewidth}{40}};
\node at (0.31778,-.24) {4};
\node at (0.31778,-0.59) {\adjustbox{max width=0.03990\linewidth}{6}};
\node at (0.36472,-.24) {5};
\node at (0.36472,-0.59) {\adjustbox{max width=0.03990\linewidth}{24}};
\node at (0.41167,-.24) {6};
\node at (0.41167,-0.59) {\adjustbox{max width=0.03990\linewidth}{24}};
\node at (0.45861,-.24) {7};
\node at (0.45861,-0.59) {\adjustbox{max width=0.03990\linewidth}{108.9}};
\node at (0.50556,-.24) {8};
\node at (0.50556,-0.59) {\adjustbox{max width=0.03990\linewidth}{17.3}};
\node at (0.55250,-.24) {9};
\node at (0.55250,-0.59) {\adjustbox{max width=0.03990\linewidth}{24}};
\node at (0.59944,-.24) {10};
\node at (0.59944,-0.59) {\adjustbox{max width=0.03990\linewidth}{24}};
\node at (0.64639,-.24) {11};
\node at (0.64639,-0.59) {\adjustbox{max width=0.03990\linewidth}{13.5}};
\node at (0.69333,-.24) {12};
\node at (0.69333,-0.59) {\adjustbox{max width=0.03990\linewidth}{13.5}};
\node at (0.74028,-.24) {13};
\node at (0.74028,-0.59) {\adjustbox{max width=0.03990\linewidth}{13.5}};
\node at (0.78722,-.24) {14};
\node at (0.78722,-0.59) {\adjustbox{max width=0.03990\linewidth}{13.5}};
\node at (0.83417,-.24) {15};
\node at (0.83417,-0.59) {\adjustbox{max width=0.03990\linewidth}{12}};
\node at (0.88111,-.24) {16};
\node at (0.88111,-0.59) {\adjustbox{max width=0.03990\linewidth}{21}};
\node at (0.92806,-.24) {17};
\node at (0.92806,-0.59) {\adjustbox{max width=0.03990\linewidth}{21}};
\node at (0.97500,-.24) {18};
\node at (0.97500,-0.59) {\adjustbox{max width=0.03990\linewidth}{21}};
\fill[caseband] (0.15911,-1.09) rectangle (0.28867,-.86);
\node at (0.22389,-.975) {\adjustbox{max width=0.12957\linewidth}{SFT}};
\fill[caseband] (0.29994,-1.09) rectangle (0.33562,-.86);
\node at (0.31778,-.975) {\adjustbox{max width=0.03568\linewidth}{GRPO}};
\fill[caseband] (0.34688,-1.09) rectangle (0.42951,-.86);
\node at (0.38819,-.975) {\adjustbox{max width=0.08262\linewidth}{RFT}};
\fill[caseband] (0.44077,-1.09) rectangle (0.47645,-.86);
\node at (0.45861,-.975) {\adjustbox{max width=0.03568\linewidth}{SFT}};
\fill[caseband] (0.48772,-1.09) rectangle (0.80506,-.86);
\node at (0.64639,-.975) {\adjustbox{max width=0.31734\linewidth}{DPO}};
\fill[caseband] (0.81633,-1.09) rectangle (0.99284,-.86);
\node at (0.90458,-.975) {\adjustbox{max width=0.17651\linewidth}{GRPO}};
\end{tikzpicture}\par\medskip
{\small\bfseries\textcolor{casecurve}{Iterations 1--7}\enspace Compare supervision sources\par}
{\small Try worked examples, verified self-solutions, and GRPO. Expanding external reasoning traces to 109K examples lowers validation to 50.06.\par}\medskip
{\small\bfseries\textcolor{casecurve}{Iterations 8--14}\enspace Construct preference pairs\par}
{\small Switch to DPO and vary whose errors provide the rejected answers. Validation reaches 53.50 in Iteration 12.\par}\medskip
{\small\bfseries\textcolor{casecurve}{Iterations 15--18}\enspace Reward verified answers\par}
{\small Use GRPO on 12K problems with verifiable answers. Iteration 15 scores 55.18. Three further trials on a larger pool fall short.\par}\medskip
\end{minipage}%
\par\medskip
\subsection{Medicine}
\par\bigskip\noindent
\begin{minipage}[t]{\linewidth}\vspace{0pt}\raggedright\sffamily
\textbf{\href{https://console.zevoai.dev/runs/44675e06-1750-4588-8766-9a181e33f949?from=public}{\underline{Medicine L1}}}\hfill\caseSelected{Iteration 16: 57.91\%}\par\medskip
\begin{tikzpicture}[x=\linewidth,y=1.4cm,inner sep=.4pt,font=\sffamily\fontsize{7.6}{8.6}\selectfont]
\path[use as bounding box] (0,-1.15) rectangle (1,2.10);
\node[rotate=90,align=center,text=black] at (.035,.97) {Mean validation score};
\draw[casegrid] (0.13000,0) -- (0.97500,0);
\node[anchor=center,text=black] at (.095,0) {39};
\draw[casegrid] (0.13000,0.97) -- (0.97500,0.97);
\node[anchor=center,text=black] at (.095,0.97) {48.5};
\draw[casegrid] (0.13000,1.94) -- (0.97500,1.94);
\node[anchor=center,text=black] at (.095,1.94) {58};
\draw[casecurve,line width=1pt] (0.13000,0.00727) -- (0.18281,1.58984);
\draw[casecurve,line width=1pt] (0.18281,1.58984) -- (0.23563,1.58853);
\draw[casecurve,line width=1pt] (0.23563,1.58853) -- (0.28844,1.62277);
\draw[casecurve,line width=1pt] (0.28844,1.62277) -- (0.34125,1.65927);
\draw[casecurve,line width=1pt] (0.34125,1.65927) -- (0.39406,1.72305);
\draw[casecurve,line width=1pt] (0.39406,1.72305) -- (0.44688,1.64990);
\draw[casecurve,line width=1pt] (0.44688,1.64990) -- (0.49969,1.77901);
\draw[casecurve,line width=1pt] (0.49969,1.77901) -- (0.55250,1.81919);
\draw[casecurve,line width=1pt] (0.55250,1.81919) -- (0.60531,1.77256);
\draw[casecurve,line width=1pt] (0.60531,1.77256) -- (0.65812,1.77477);
\draw[casecurve,line width=1pt] (0.65812,1.77477) -- (0.71094,1.86708);
\draw[casecurve,line width=1pt] (0.71094,1.86708) -- (0.76375,1.85002);
\draw[casecurve,line width=1pt] (0.76375,1.85002) -- (0.81656,1.89983);
\draw[casecurve,line width=1pt] (0.81656,1.89983) -- (0.86938,1.92447);
\draw[casecurve,line width=1pt] (0.86938,1.92447) -- (0.92219,1.86881);
\draw[casecurve,line width=1pt] (0.92219,1.86881) -- (0.97500,1.93083);
\draw[casecurve,fill=white,line width=.8pt] (0.13000,0.00727) circle (.85mm);
\fill[casecurve] (0.18281,1.58984) circle (.85mm);
\fill[casecurve] (0.23563,1.58853) circle (.85mm);
\fill[casecurve] (0.28844,1.62277) circle (.85mm);
\fill[casecurve] (0.34125,1.65927) circle (.85mm);
\fill[casecurve] (0.39406,1.72305) circle (.85mm);
\fill[casecurve] (0.44688,1.64990) circle (.85mm);
\fill[casecurve] (0.49969,1.77901) circle (.85mm);
\fill[casecurve] (0.55250,1.81919) circle (.85mm);
\fill[casecurve] (0.60531,1.77256) circle (.85mm);
\fill[casecurve] (0.65812,1.77477) circle (.85mm);
\fill[casecurve] (0.71094,1.86708) circle (.85mm);
\fill[casecurve] (0.76375,1.85002) circle (.85mm);
\fill[casecurve] (0.81656,1.89983) circle (.85mm);
\fill[casecurve] (0.86938,1.92447) circle (.85mm);
\fill[casecurve] (0.92219,1.86881) circle (.85mm);
\fill[casecurve] (0.97500,1.93083) circle (.85mm);
\node[star,star points=5,star point ratio=2.2,fill=selectedGold,draw=caseink,minimum size=3.8mm,inner sep=0pt] at (0.97500,1.93083) {};
\node[anchor=center] at (.055,-0.24) {\bfseries Iteration};
\node[anchor=center] at (.055,-0.59) {\bfseries Data (K)};
\node[anchor=center] at (.055,-0.98) {\bfseries Method};
\node at (0.13000,-.24) {0};
\node at (0.18281,-.24) {1};
\node at (0.18281,-0.59) {\adjustbox{max width=0.04489\linewidth}{20}};
\node at (0.23563,-.24) {2};
\node at (0.23563,-0.59) {\adjustbox{max width=0.04489\linewidth}{60}};
\node at (0.28844,-.24) {3};
\node at (0.28844,-0.59) {\adjustbox{max width=0.04489\linewidth}{20}};
\node at (0.34125,-.24) {4};
\node at (0.34125,-0.59) {\adjustbox{max width=0.04489\linewidth}{60}};
\node at (0.39406,-.24) {5};
\node at (0.39406,-0.59) {\adjustbox{max width=0.04489\linewidth}{60}};
\node at (0.44688,-.24) {6};
\node at (0.44688,-0.59) {\adjustbox{max width=0.04489\linewidth}{60}};
\node at (0.49969,-.24) {7};
\node at (0.49969,-0.59) {\adjustbox{max width=0.04489\linewidth}{100}};
\node at (0.55250,-.24) {8};
\node at (0.55250,-0.59) {\adjustbox{max width=0.04489\linewidth}{100}};
\node at (0.60531,-.24) {9};
\node at (0.60531,-0.59) {\adjustbox{max width=0.04489\linewidth}{154.1}};
\node at (0.65812,-.24) {10};
\node at (0.65812,-0.59) {\adjustbox{max width=0.04489\linewidth}{100}};
\node at (0.71094,-.24) {11};
\node at (0.71094,-0.59) {\adjustbox{max width=0.04489\linewidth}{100}};
\node at (0.76375,-.24) {12};
\node at (0.76375,-0.59) {\adjustbox{max width=0.04489\linewidth}{100}};
\node at (0.81656,-.24) {13};
\node at (0.81656,-0.59) {\adjustbox{max width=0.04489\linewidth}{100}};
\node at (0.86938,-.24) {14};
\node at (0.86938,-0.59) {\adjustbox{max width=0.04489\linewidth}{100}};
\node at (0.92219,-.24) {15};
\node at (0.92219,-0.59) {\adjustbox{max width=0.04489\linewidth}{100}};
\node at (0.97500,-.24) {16};
\node at (0.97500,-0.59) {\adjustbox{max width=0.04489\linewidth}{100}};
\fill[caseband] (0.16481,-1.09) rectangle (0.99300,-.86);
\node at (0.57891,-.975) {\adjustbox{max width=0.82819\linewidth}{SFT}};
\end{tikzpicture}\par\medskip
{\small\bfseries\textcolor{casecurve}{Iterations 1--6}\enspace Vary rationale depth\par}
{\small Keep ReasonMed and SFT fixed. Vary rationale length, question coverage, and training exposure; an extra pass in Iteration 6 lowers validation.\par}\medskip
{\small\bfseries\textcolor{casecurve}{Iterations 7--12}\enspace Test breadth and intensity\par}
{\small Moving from 100K to 154K examples lowers validation. Return to 100K and vary rationale depth and optimizer settings.\par}\medskip
{\small\bfseries\textcolor{casecurve}{Iterations 13--16}\enspace Mix breadth and depth\par}
{\small Tune the learning-rate schedule, then combine two rationale-length groups at fixed volume. The final mixture reaches 57.91.\par}\medskip
\end{minipage}%
\par\medskip
\caseDivider\medskip\noindent
\begin{minipage}[t]{\linewidth}\vspace{0pt}\raggedright\sffamily
\textbf{\href{https://console.zevoai.dev/runs/9ab7df31-cdb9-4b23-96e0-a35a523c0282?from=public}{\underline{Medicine L2}}}\hfill\caseSelected{Iteration 2: 57.94\%}\par\medskip
\begin{tikzpicture}[x=\linewidth,y=1.4cm,inner sep=.4pt,font=\sffamily\fontsize{7.6}{8.6}\selectfont]
\path[use as bounding box] (0,-1.15) rectangle (1,2.10);
\node[rotate=90,align=center,text=black] at (.035,.97) {Mean validation score};
\draw[casegrid] (0.13000,0) -- (0.97500,0);
\node[anchor=center,text=black] at (.095,0) {31};
\draw[casegrid] (0.13000,0.97) -- (0.97500,0.97);
\node[anchor=center,text=black] at (.095,0.97) {44.5};
\draw[casegrid] (0.13000,1.94) -- (0.97500,1.94);
\node[anchor=center,text=black] at (.095,1.94) {58};
\draw[casecurve,line width=1pt] (0.13000,0.05972) -- (0.25071,1.75776);
\draw[casecurve,line width=1pt] (0.25071,1.75776) -- (0.37143,1.93564);
\draw[casecurve,line width=1pt] (0.37143,1.93564) -- (0.49214,1.83452);
\draw[casecurve,line width=1pt] (0.49214,1.83452) -- (0.61286,1.92378);
\draw[casecurve,line width=1pt] (0.61286,1.92378) -- (0.73357,1.86070);
\draw[casecurve,line width=1pt] (0.73357,1.86070) -- (0.85429,1.92002);
\draw[casecurve,line width=1pt] (0.85429,1.92002) -- (0.97500,1.90471);
\draw[casecurve,fill=white,line width=.8pt] (0.13000,0.05972) circle (.85mm);
\fill[casecurve] (0.25071,1.75776) circle (.85mm);
\fill[casecurve] (0.37143,1.93564) circle (.85mm);
\fill[casecurve] (0.49214,1.83452) circle (.85mm);
\fill[casecurve] (0.61286,1.92378) circle (.85mm);
\fill[casecurve] (0.73357,1.86070) circle (.85mm);
\fill[casecurve] (0.85429,1.92002) circle (.85mm);
\fill[casecurve] (0.97500,1.90471) circle (.85mm);
\node[star,star points=5,star point ratio=2.2,fill=selectedGold,draw=caseink,minimum size=3.8mm,inner sep=0pt] at (0.37143,1.93564) {};
\node[anchor=center] at (.055,-0.24) {\bfseries Iteration};
\node[anchor=center] at (.055,-0.59) {\bfseries Data (K)};
\node[anchor=center] at (.055,-0.98) {\bfseries Method};
\node at (0.13000,-.24) {0};
\node at (0.25071,-.24) {1};
\node at (0.25071,-0.59) {\adjustbox{max width=0.10261\linewidth}{21}};
\node at (0.37143,-.24) {2};
\node at (0.37143,-0.59) {\adjustbox{max width=0.10261\linewidth}{63}};
\node at (0.49214,-.24) {3};
\node at (0.49214,-0.59) {\adjustbox{max width=0.10261\linewidth}{45.9}};
\node at (0.61286,-.24) {4};
\node at (0.61286,-0.59) {\adjustbox{max width=0.10261\linewidth}{80}};
\node at (0.73357,-.24) {5};
\node at (0.73357,-0.59) {\adjustbox{max width=0.10261\linewidth}{80}};
\node at (0.85429,-.24) {6};
\node at (0.85429,-0.59) {\adjustbox{max width=0.10261\linewidth}{80}};
\node at (0.97500,-.24) {7};
\node at (0.97500,-0.59) {\adjustbox{max width=0.10261\linewidth}{80}};
\fill[caseband] (0.23271,-1.09) rectangle (0.87229,-.86);
\node at (0.55250,-.975) {\adjustbox{max width=0.63957\linewidth}{SFT}};
\fill[caseband] (0.95700,-1.09) rectangle (0.99300,-.86);
\node at (0.97500,-.975) {\adjustbox{max width=0.03600\linewidth}{RFT}};
\end{tikzpicture}\par\medskip
{\small\bfseries\textcolor{casecurve}{Iterations 1--2}\enspace Broaden clinical coverage\par}
{\small Expand 21K examples to 63K, emphasizing harder clinical vignettes. Validation rises from 55.46 to 57.94.\par}\medskip
{\small\bfseries\textcolor{casecurve}{Iterations 3--5}\enspace Test depth and volume\par}
{\small Try deeper reasoning targets, a broader 80K-question pool, and lower training intensity. None surpasses Iteration 2.\par}\medskip
{\small\bfseries\textcolor{casecurve}{Iterations 6--7}\enspace Change questions and targets\par}
{\small Expand the answer choices in Iteration 6 and try verified self-generated reasoning in Iteration 7. Keep the Iteration 2 model.\par}\medskip
\end{minipage}%
\par\medskip
\par\bigskip\noindent
\begin{minipage}[t]{\linewidth}\vspace{0pt}\raggedright\sffamily
\textbf{\href{https://console.zevoai.dev/runs/42922e27-6f42-46bd-acbe-450902d603d7?from=public}{\underline{Medicine L4}}}\hfill\caseSelected{Iteration 9: 60.07\%}\par\medskip
\begin{tikzpicture}[x=\linewidth,y=1.4cm,inner sep=.4pt,font=\sffamily\fontsize{7.6}{8.6}\selectfont]
\path[use as bounding box] (0,-1.15) rectangle (1,2.10);
\node[rotate=90,align=center,text=black] at (.035,.97) {Mean validation score};
\draw[casegrid] (0.13000,0) -- (0.97500,0);
\node[anchor=center,text=black] at (.095,0) {46};
\draw[casegrid] (0.13000,0.97) -- (0.97500,0.97);
\node[anchor=center,text=black] at (.095,0.97) {53.5};
\draw[casegrid] (0.13000,1.94) -- (0.97500,1.94);
\node[anchor=center,text=black] at (.095,1.94) {61};
\draw[casecurve,line width=1pt] (0.13000,1.64637) -- (0.21450,1.18460);
\draw[casecurve,line width=1pt] (0.21450,1.18460) -- (0.29900,1.67210);
\draw[casecurve,line width=1pt] (0.29900,1.67210) -- (0.38350,1.40955);
\draw[casecurve,line width=1pt] (0.38350,1.40955) -- (0.46800,1.72087);
\draw[casecurve,line width=1pt] (0.46800,1.72087) -- (0.55250,1.72784);
\draw[casecurve,line width=1pt] (0.55250,1.72784) -- (0.63700,1.81766);
\draw[casecurve,line width=1pt] (0.63700,1.81766) -- (0.72150,1.58408);
\draw[casecurve,line width=1pt] (0.80600,0.11306) -- (0.89050,1.81946);
\draw[casecurve,line width=1pt] (0.89050,1.81946) -- (0.97500,1.81043);
\draw[casecurve,fill=white,line width=.8pt] (0.13000,1.64637) circle (.85mm);
\fill[casecurve] (0.21450,1.18460) circle (.85mm);
\fill[casecurve] (0.29900,1.67210) circle (.85mm);
\fill[casecurve] (0.38350,1.40955) circle (.85mm);
\fill[casecurve] (0.46800,1.72087) circle (.85mm);
\fill[casecurve] (0.55250,1.72784) circle (.85mm);
\fill[casecurve] (0.63700,1.81766) circle (.85mm);
\fill[casecurve] (0.72150,1.58408) circle (.85mm);
\draw[casecurve,fill=white,line width=.8pt] (0.80600,0.11306) circle (.85mm);
\fill[casecurve] (0.89050,1.81946) circle (.85mm);
\fill[casecurve] (0.97500,1.81043) circle (.85mm);
\node[star,star points=5,star point ratio=2.2,fill=selectedGold,draw=caseink,minimum size=3.8mm,inner sep=0pt] at (0.89050,1.81946) {};
\node[anchor=center] at (.055,-0.24) {\bfseries Iteration};
\node[anchor=center] at (.055,-0.59) {\bfseries Data (K)};
\node[anchor=center] at (.055,-0.98) {\bfseries Method};
\node at (0.13000,-.24) {0};
\node at (0.21450,-.24) {1};
\node at (0.21450,-0.59) {\adjustbox{max width=0.07182\linewidth}{21}};
\node at (0.29900,-.24) {2};
\node at (0.29900,-0.59) {\adjustbox{max width=0.07182\linewidth}{21}};
\node at (0.38350,-.24) {3};
\node at (0.38350,-0.59) {\adjustbox{max width=0.07182\linewidth}{18.9}};
\node at (0.46800,-.24) {4};
\node at (0.46800,-0.59) {\adjustbox{max width=0.07182\linewidth}{18.5}};
\node at (0.55250,-.24) {5};
\node at (0.55250,-0.59) {\adjustbox{max width=0.07182\linewidth}{55}};
\node at (0.63700,-.24) {6};
\node at (0.63700,-0.59) {\adjustbox{max width=0.07182\linewidth}{34}};
\node at (0.72150,-.24) {7};
\node at (0.72150,-0.59) {\adjustbox{max width=0.07182\linewidth}{64}};
\node at (0.80600,-.24) {8};
\node at (0.89050,-.24) {9};
\node at (0.89050,-0.59) {\adjustbox{max width=0.07182\linewidth}{66.2}};
\node at (0.97500,-.24) {10};
\node at (0.97500,-0.59) {\adjustbox{max width=0.07182\linewidth}{66.2}};
\fill[caseband] (0.19650,-1.09) rectangle (0.23250,-.86);
\node at (0.21450,-.975) {\adjustbox{max width=0.03600\linewidth}{LoRA}};
\fill[caseband] (0.28100,-1.09) rectangle (0.57050,-.86);
\node at (0.42575,-.975) {\adjustbox{max width=0.28950\linewidth}{RFT}};
\fill[caseband] (0.61900,-1.09) rectangle (0.73950,-.86);
\node at (0.67925,-.975) {\adjustbox{max width=0.12050\linewidth}{DPO}};
\fill[caseband] (0.87250,-1.09) rectangle (0.99300,-.86);
\node at (0.93275,-.975) {\adjustbox{max width=0.12050\linewidth}{DPO}};
\end{tikzpicture}\par\medskip
{\small\bfseries\textcolor{casecurve}{Iterations 1--5}\enspace Target inconsistent answers\par}
{\small Standardize answer format, then focus supervision on questions with mixed sampled answers. Validation reaches 59.36.\par}\medskip
{\small\bfseries\textcolor{casecurve}{Iterations 6--8}\enspace Compare preference pairs and starting models\par}
{\small Contrast verified answers with the model's own errors. Harder questions reduce validation; an alternative starting model in Iteration 8 scores lower still.\par}\medskip
{\small\bfseries\textcolor{casecurve}{Iterations 9--10}\enspace Increase contrasts per question\par}
{\small Use more verified wrong answers per question. Iteration 9 reaches 60.07; substituting teacher reasoning on the preferred side scores 60.00.\par}\medskip
\end{minipage}%
\par\medskip
\subsection{Law}
\caseDivider\medskip\noindent
\begin{minipage}[t]{\linewidth}\vspace{0pt}\raggedright\sffamily
\textbf{\href{https://console.zevoai.dev/runs/95bff91d-5d65-4b04-8e60-fa79bae5c5fc?from=public}{\underline{Law L1}}}\hfill\caseSelected{Iteration 3: 50.80\%}\par\medskip
\begin{tikzpicture}[x=\linewidth,y=1.4cm,inner sep=.4pt,font=\sffamily\fontsize{7.6}{8.6}\selectfont]
\path[use as bounding box] (0,-1.15) rectangle (1,2.10);
\node[rotate=90,align=center,text=black] at (.035,.97) {Mean validation score};
\draw[casegrid] (0.13000,0) -- (0.97500,0);
\node[anchor=center,text=black] at (.095,0) {46};
\draw[casegrid] (0.13000,0.97) -- (0.97500,0.97);
\node[anchor=center,text=black] at (.095,0.97) {48.5};
\draw[casegrid] (0.13000,1.94) -- (0.97500,1.94);
\node[anchor=center,text=black] at (.095,1.94) {51};
\draw[casecurve,line width=1pt] (0.13000,1.23394) -- (0.25071,1.29633);
\draw[casecurve,line width=1pt] (0.25071,1.29633) -- (0.37143,0.15479);
\draw[casecurve,line width=1pt] (0.37143,0.15479) -- (0.49214,1.86338);
\draw[casecurve,line width=1pt] (0.49214,1.86338) -- (0.61286,1.18468);
\draw[casecurve,line width=1pt] (0.61286,1.18468) -- (0.73357,1.74484);
\draw[casecurve,line width=1pt] (0.73357,1.74484) -- (0.85429,0.70937);
\draw[casecurve,line width=1pt] (0.85429,0.70937) -- (0.97500,0.54630);
\draw[casecurve,fill=white,line width=.8pt] (0.13000,1.23394) circle (.85mm);
\fill[casecurve] (0.25071,1.29633) circle (.85mm);
\fill[casecurve] (0.37143,0.15479) circle (.85mm);
\fill[casecurve] (0.49214,1.86338) circle (.85mm);
\fill[casecurve] (0.61286,1.18468) circle (.85mm);
\fill[casecurve] (0.73357,1.74484) circle (.85mm);
\fill[casecurve] (0.85429,0.70937) circle (.85mm);
\fill[casecurve] (0.97500,0.54630) circle (.85mm);
\node[star,star points=5,star point ratio=2.2,fill=selectedGold,draw=caseink,minimum size=3.8mm,inner sep=0pt] at (0.49214,1.86338) {};
\node[anchor=center] at (.055,-0.24) {\bfseries Iteration};
\node[anchor=center] at (.055,-0.59) {\bfseries Data (K)};
\node[anchor=center] at (.055,-0.98) {\bfseries Method};
\node at (0.13000,-.24) {0};
\node at (0.25071,-.24) {1};
\node at (0.25071,-0.59) {\adjustbox{max width=0.10261\linewidth}{1.5}};
\node at (0.37143,-.24) {2};
\node at (0.37143,-0.59) {\adjustbox{max width=0.10261\linewidth}{1.5}};
\node at (0.49214,-.24) {3};
\node at (0.49214,-0.59) {\adjustbox{max width=0.10261\linewidth}{1.5}};
\node at (0.61286,-.24) {4};
\node at (0.61286,-0.59) {\adjustbox{max width=0.10261\linewidth}{4.5}};
\node at (0.73357,-.24) {5};
\node at (0.73357,-0.59) {\adjustbox{max width=0.10261\linewidth}{4.5}};
\node at (0.85429,-.24) {6};
\node at (0.85429,-0.59) {\adjustbox{max width=0.10261\linewidth}{1.5}};
\node at (0.97500,-.24) {7};
\node at (0.97500,-0.59) {\adjustbox{max width=0.10261\linewidth}{1}};
\fill[caseband] (0.23271,-1.09) rectangle (0.38943,-.86);
\node at (0.31107,-.975) {\adjustbox{max width=0.15671\linewidth}{LoRA}};
\fill[caseband] (0.47414,-1.09) rectangle (0.99300,-.86);
\node at (0.73357,-.975) {\adjustbox{max width=0.51886\linewidth}{RFT}};
\end{tikzpicture}\par\medskip
{\small\bfseries\textcolor{casecurve}{Iterations 1--2}\enspace Test adaptation strength\par}
{\small Use the supplied legal corpus and LoRA. Weaker adaptation on the same examples lowers validation from 49.34 to 46.40.\par}\medskip
{\small\bfseries\textcolor{casecurve}{Iteration 3}\enspace Change the reasoning target\par}
{\small Restore the original strength and require the model to explain why competing options are weaker. Validation reaches 50.80.\par}\medskip
{\small\bfseries\textcolor{casecurve}{Iterations 4--7}\enspace Vary the same supervision\par}
{\small Try multiple verified reasoning paths, shorter explanations, and a wider answer space. No later model exceeds Iteration 3.\par}\medskip
\end{minipage}%
\par\medskip
\par\bigskip\noindent
\begin{minipage}[t]{\linewidth}\vspace{0pt}\raggedright\sffamily
\textbf{\href{https://console.zevoai.dev/runs/9bc84820-7f7f-4b41-a349-685e834b2992?from=public}{\underline{Law L3}}}\hfill\caseSelected{Iteration 8: 52.52\%}\par\medskip
\begin{tikzpicture}[x=\linewidth,y=1.4cm,inner sep=.4pt,font=\sffamily\fontsize{7.6}{8.6}\selectfont]
\path[use as bounding box] (0,-1.15) rectangle (1,2.10);
\node[rotate=90,align=center,text=black] at (.035,.97) {Mean validation score};
\draw[casegrid] (0.13000,0) -- (0.97500,0);
\node[anchor=center,text=black] at (.095,0) {43};
\draw[casegrid] (0.13000,0.97) -- (0.97500,0.97);
\node[anchor=center,text=black] at (.095,0.97) {48};
\draw[casegrid] (0.13000,1.94) -- (0.97500,1.94);
\node[anchor=center,text=black] at (.095,1.94) {53};
\draw[casecurve,line width=1pt] (0.13000,0.91298) -- (0.22389,1.09565);
\draw[casecurve,line width=1pt] (0.22389,1.09565) -- (0.31778,0.85386);
\draw[casecurve,line width=1pt] (0.31778,0.85386) -- (0.41167,0.83766);
\draw[casecurve,line width=1pt] (0.41167,0.83766) -- (0.50556,0.53309);
\draw[casecurve,line width=1pt] (0.50556,0.53309) -- (0.59944,0.06833);
\draw[casecurve,line width=1pt] (0.59944,0.06833) -- (0.69333,0.96168);
\draw[casecurve,line width=1pt] (0.69333,0.96168) -- (0.78722,1.25268);
\draw[casecurve,line width=1pt] (0.78722,1.25268) -- (0.88111,1.84740);
\draw[casecurve,line width=1pt] (0.88111,1.84740) -- (0.97500,1.42450);
\draw[casecurve,fill=white,line width=.8pt] (0.13000,0.91298) circle (.85mm);
\fill[casecurve] (0.22389,1.09565) circle (.85mm);
\fill[casecurve] (0.31778,0.85386) circle (.85mm);
\fill[casecurve] (0.41167,0.83766) circle (.85mm);
\fill[casecurve] (0.50556,0.53309) circle (.85mm);
\fill[casecurve] (0.59944,0.06833) circle (.85mm);
\fill[casecurve] (0.69333,0.96168) circle (.85mm);
\fill[casecurve] (0.78722,1.25268) circle (.85mm);
\fill[casecurve] (0.88111,1.84740) circle (.85mm);
\fill[casecurve] (0.97500,1.42450) circle (.85mm);
\node[star,star points=5,star point ratio=2.2,fill=selectedGold,draw=caseink,minimum size=3.8mm,inner sep=0pt] at (0.88111,1.84740) {};
\node[anchor=center] at (.055,-0.24) {\bfseries Iteration};
\node[anchor=center] at (.055,-0.59) {\bfseries Data (K)};
\node[anchor=center] at (.055,-0.98) {\bfseries Method};
\node at (0.13000,-.24) {0};
\node at (0.22389,-.24) {1};
\node at (0.22389,-0.59) {\adjustbox{max width=0.07981\linewidth}{12.6}};
\node at (0.31778,-.24) {2};
\node at (0.31778,-0.59) {\adjustbox{max width=0.07981\linewidth}{12}};
\node at (0.41167,-.24) {3};
\node at (0.41167,-0.59) {\adjustbox{max width=0.07981\linewidth}{12}};
\node at (0.50556,-.24) {4};
\node at (0.50556,-0.59) {\adjustbox{max width=0.07981\linewidth}{12}};
\node at (0.59944,-.24) {5};
\node at (0.59944,-0.59) {\adjustbox{max width=0.07981\linewidth}{12.6}};
\node at (0.69333,-.24) {6};
\node at (0.69333,-0.59) {\adjustbox{max width=0.07981\linewidth}{12}};
\node at (0.78722,-.24) {7};
\node at (0.78722,-0.59) {\adjustbox{max width=0.07981\linewidth}{12}};
\node at (0.88111,-.24) {8};
\node at (0.88111,-0.59) {\adjustbox{max width=0.07981\linewidth}{12}};
\node at (0.97500,-.24) {9};
\node at (0.97500,-0.59) {\adjustbox{max width=0.07981\linewidth}{17}};
\fill[caseband] (0.20589,-1.09) rectangle (0.33578,-.86);
\node at (0.27083,-.975) {\adjustbox{max width=0.12989\linewidth}{LoRA}};
\fill[caseband] (0.39367,-1.09) rectangle (0.52356,-.86);
\node at (0.45861,-.975) {\adjustbox{max width=0.12989\linewidth}{RFT}};
\fill[caseband] (0.58144,-1.09) rectangle (0.61744,-.86);
\node at (0.59944,-.975) {\adjustbox{max width=0.03600\linewidth}{LoRA}};
\fill[caseband] (0.67533,-1.09) rectangle (0.99300,-.86);
\node at (0.83417,-.975) {\adjustbox{max width=0.31767\linewidth}{RFT}};
\end{tikzpicture}\par\medskip
{\small\bfseries\textcolor{casecurve}{Iterations 1--5}\enspace Vary sources and explanations\par}
{\small Rebalance legal sources, adjust explanation depth, and change update strength. Validation falls as low as 43.35.\par}\medskip
{\small\bfseries\textcolor{casecurve}{Iterations 6--8}\enspace Match answer depth to task\par}
{\small Increase case-holding supervision and condition answer depth on the question type. More direct holding answers lift validation to 52.52.\par}\medskip
{\small\bfseries\textcolor{casecurve}{Iteration 9}\enspace Test greater reasoning volume\par}
{\small Expand the reasoning corpus to 17K examples. Validation falls to 50.34, so retain the Iteration 8 checkpoint.\par}\medskip
\end{minipage}%
\par\medskip
\caseDivider\medskip\noindent
\begin{minipage}[t]{\linewidth}\vspace{0pt}\raggedright\sffamily
\textbf{\href{https://console.zevoai.dev/runs/33aa2626-ec50-4e1b-b6c3-271966861ae1?from=public}{\underline{Law L4}}}\hfill\caseSelected{Iteration 15: 56.93\%}\par\medskip
\begin{tikzpicture}[x=\linewidth,y=1.4cm,inner sep=.4pt,font=\sffamily\fontsize{7.6}{8.6}\selectfont]
\path[use as bounding box] (0,-1.15) rectangle (1,2.10);
\node[rotate=90,align=center,text=black] at (.035,.97) {Mean validation score};
\draw[casegrid] (0.13000,0) -- (0.97500,0);
\node[anchor=center,text=black] at (.095,0) {49};
\draw[casegrid] (0.13000,0.97) -- (0.97500,0.97);
\node[anchor=center,text=black] at (.095,0.97) {53};
\draw[casegrid] (0.13000,1.94) -- (0.97500,1.94);
\node[anchor=center,text=black] at (.095,1.94) {57};
\draw[casecurve,line width=1pt] (0.13000,0.56576) -- (0.23563,0.74044);
\draw[casecurve,line width=1pt] (0.23563,0.74044) -- (0.28844,0.79164);
\draw[casecurve,line width=1pt] (0.28844,0.79164) -- (0.34125,0.65865);
\draw[casecurve,line width=1pt] (0.34125,0.65865) -- (0.39406,0.17895);
\draw[casecurve,line width=1pt] (0.44688,0.45969) -- (0.49969,0.92783);
\draw[casecurve,line width=1pt] (0.49969,0.92783) -- (0.55250,1.11137);
\draw[casecurve,line width=1pt] (0.55250,1.11137) -- (0.60531,1.45110);
\draw[casecurve,line width=1pt] (0.60531,1.45110) -- (0.65812,1.19613);
\draw[casecurve,line width=1pt] (0.65812,1.19613) -- (0.76375,1.82095);
\draw[casecurve,line width=1pt] (0.76375,1.82095) -- (0.81656,1.76773);
\draw[casecurve,line width=1pt] (0.81656,1.76773) -- (0.86938,1.90649);
\draw[casecurve,line width=1pt] (0.86938,1.90649) -- (0.92219,1.92348);
\draw[casecurve,line width=1pt] (0.92219,1.92348) -- (0.97500,1.68882);
\draw[casecurve,fill=white,line width=.8pt] (0.13000,0.56576) circle (.85mm);
\fill[casecurve] (0.23563,0.74044) circle (.85mm);
\fill[casecurve] (0.28844,0.79164) circle (.85mm);
\fill[casecurve] (0.34125,0.65865) circle (.85mm);
\fill[casecurve] (0.39406,0.17895) circle (.85mm);
\draw[casecurve,fill=white,line width=.8pt] (0.44688,0.45969) circle (.85mm);
\fill[casecurve] (0.49969,0.92783) circle (.85mm);
\fill[casecurve] (0.55250,1.11137) circle (.85mm);
\fill[casecurve] (0.60531,1.45110) circle (.85mm);
\fill[casecurve] (0.65812,1.19613) circle (.85mm);
\fill[casecurve] (0.76375,1.82095) circle (.85mm);
\fill[casecurve] (0.81656,1.76773) circle (.85mm);
\fill[casecurve] (0.86938,1.90649) circle (.85mm);
\fill[casecurve] (0.92219,1.92348) circle (.85mm);
\fill[casecurve] (0.97500,1.68882) circle (.85mm);
\node[star,star points=5,star point ratio=2.2,fill=selectedGold,draw=caseink,minimum size=3.8mm,inner sep=0pt] at (0.92219,1.92348) {};
\node[anchor=center] at (.055,-0.24) {\bfseries Iteration};
\node[anchor=center] at (.055,-0.59) {\bfseries Data (K)};
\node[anchor=center] at (.055,-0.98) {\bfseries Method};
\node at (0.13000,-.24) {0};
\node at (0.23563,-.24) {2};
\node at (0.23563,-0.59) {\adjustbox{max width=0.04489\linewidth}{14}};
\node at (0.28844,-.24) {3};
\node at (0.28844,-0.59) {\adjustbox{max width=0.04489\linewidth}{14}};
\node at (0.34125,-.24) {4};
\node at (0.34125,-0.59) {\adjustbox{max width=0.04489\linewidth}{7.2}};
\node at (0.39406,-.24) {5};
\node at (0.39406,-0.59) {\adjustbox{max width=0.04489\linewidth}{7.2}};
\node at (0.44688,-.24) {6};
\node at (0.49969,-.24) {7};
\node at (0.49969,-0.59) {\adjustbox{max width=0.04489\linewidth}{14}};
\node at (0.55250,-.24) {8};
\node at (0.55250,-0.59) {\adjustbox{max width=0.04489\linewidth}{14}};
\node at (0.60531,-.24) {9};
\node at (0.60531,-0.59) {\adjustbox{max width=0.04489\linewidth}{5.2}};
\node at (0.65812,-.24) {10};
\node at (0.65812,-0.59) {\adjustbox{max width=0.04489\linewidth}{9.7}};
\node at (0.71094,-.24) {11};
\node at (0.76375,-.24) {12};
\node at (0.76375,-0.59) {\adjustbox{max width=0.04489\linewidth}{1.5}};
\node at (0.81656,-.24) {13};
\node at (0.81656,-0.59) {\adjustbox{max width=0.04489\linewidth}{3}};
\node at (0.86938,-.24) {14};
\node at (0.86938,-0.59) {\adjustbox{max width=0.04489\linewidth}{3.9}};
\node at (0.92219,-.24) {15};
\node at (0.92219,-0.59) {\adjustbox{max width=0.04489\linewidth}{4.2}};
\node at (0.97500,-.24) {16};
\node at (0.97500,-0.59) {\adjustbox{max width=0.04489\linewidth}{3.5}};
\fill[caseband] (0.21763,-1.09) rectangle (0.25362,-.86);
\node at (0.23563,-.975) {\adjustbox{max width=0.03600\linewidth}{RFT}};
\fill[caseband] (0.27044,-1.09) rectangle (0.30644,-.86);
\node at (0.28844,-.975) {\adjustbox{max width=0.03600\linewidth}{KD}};
\fill[caseband] (0.32325,-1.09) rectangle (0.35925,-.86);
\node at (0.34125,-.975) {\adjustbox{max width=0.03600\linewidth}{DPO}};
\fill[caseband] (0.37606,-1.09) rectangle (0.41206,-.86);
\node at (0.39406,-.975) {\adjustbox{max width=0.03600\linewidth}{DPO+SFT}};
\fill[caseband] (0.48169,-1.09) rectangle (0.57050,-.86);
\node at (0.52609,-.975) {\adjustbox{max width=0.08881\linewidth}{KD}};
\fill[caseband] (0.58731,-1.09) rectangle (0.67612,-.86);
\node at (0.63172,-.975) {\adjustbox{max width=0.08881\linewidth}{DPO+SFT}};
\fill[caseband] (0.74575,-1.09) rectangle (0.99300,-.86);
\node at (0.86938,-.975) {\adjustbox{max width=0.24725\linewidth}{GRPO}};
\end{tikzpicture}\par\medskip
{\small\textit{Note.} The plot omits Iteration~1 because the evaluator could not extract answers from the formatted predictions. In Iteration~2, Zevo identified and corrected the prediction format, allowing the evaluator to extract the answers.\par}\medskip
{\small\bfseries\textcolor{casecurve}{Iterations 2--6}\enspace Compare supervision and starting models\par}
{\small Use legal rationales and try preference pairs. Measure an alternative starting model before further training.\par}\medskip
{\small\bfseries\textcolor{casecurve}{Iterations 7--10}\enspace Build legal preference data\par}
{\small Transfer teacher supervision, increase doctrinal exam coverage, then train on verified preferences. Iteration 9 reaches 54.98.\par}\medskip
{\small\bfseries\textcolor{casecurve}{Iterations 12--16}\enspace Focus the reward on holdings\par}
{\small Use GRPO, then concentrate the reward on case-holding selection. Iteration 15 reaches 56.93; another pass scores 55.96.\par}\medskip
\end{minipage}%
\par\medskip
\endgroup

\end{document}